\documentclass{article} 
\usepackage{chronosync_arxiv} 

\usepackage{amsmath,amsfonts,bm}

\def\eqref#1{equation~\ref{#1}}

\def\1{\bm{1}}

\DeclareMathAlphabet{\mathsfit}{\encodingdefault}{\sfdefault}{m}{sl}
\SetMathAlphabet{\mathsfit}{bold}{\encodingdefault}{\sfdefault}{bx}{n}

\usepackage{hyperref}
\usepackage{url}
\usepackage{booktabs}
\usepackage{multirow}
\usepackage{graphicx}
\usepackage{algorithm}
\usepackage{algpseudocode}
\usepackage{amssymb} 
\usepackage{xcolor}   
\usepackage{amsthm}
\usepackage{titletoc}
\usepackage[usestackEOL]{stackengine}
\usepackage{wrapfig}
\usepackage{caption}
\usepackage{tabularx}
\usepackage{array}
\usepackage{capt-of}
\newtheorem{theorem}{Theorem}
\newtheorem{lemma}{Lemma}
\newtheorem{proposition}{Proposition}
\newtheorem{corollary}{Corollary}
\newtheorem{remark}{Remark}
\newtheorem{assumption}{Assumption}

\title{ChronoSync: Recovering Long-Horizon Coupled Dynamics via Cross-Field Synchronization of Decoupled Diffusion Models}
\shorttitle{ChronoSync: Recovering Long-Horizon Coupled Dynamics}
\paperdate{December 2026}

\authors{\mbox{Somayajulu L.N. Dhulipala\textsuperscript{1,*}}, \mbox{Nicholas J. Forman\textsuperscript{2,$\dagger$}}, \mbox{Purna Vindhya Kota\textsuperscript{3,$\dagger$}}, \mbox{Himanshu Sharma\textsuperscript{1}},  \mbox{Deep Ray\textsuperscript{2}}}

\affiliations{\textsuperscript{1}Idaho National Laboratory, Idaho Falls, ID, USA \quad
\textsuperscript{2}Department of Applied Mathematics, University of Maryland, College Park, MD, USA \quad
\textsuperscript{3}Department of Civil and Systems Engineering, Johns Hopkins University, Baltimore, MD, USA}

\metadata{%
\metaitem{Venue}{ICLR 2027 (main track)}\hspace{1.2em}
\metaitem{Date}{December 2026}\\[2pt]
\metaitem{Correspondence}{\texttt{som.dhulipala@inl.gov}}\\[2pt]
\metaitem{Code}{\href{https://github.com/idaholab/omniDiffusion-PDE}{\texttt{https://github.com/idaholab/omniDiffusion-PDE}}}\\[2pt]
{\color{inlgray}$^{*}$Corresponding author.\ \ $^{\dagger}$Work performed while interning at Idaho National Laboratory.}}

\iclrfinalcopy 
\begin{document}

\maketitle

\begin{abstract}
Long-horizon prediction of coupled multiphysics PDEs is challenging even when fully coupled trajectories are available for training. We study a harder setting in which the target joint dynamics are unavailable during training and only decoupled conditional trajectories for individual physical fields are observed. We introduce ChronoSync, an inference algorithm that recovers coupled dynamics by synchronizing independently trained conditional Elucidated Rolling Diffusion Models. ChronoSync sequentially composes field-wise probability flows within each denoising step using operator splitting, while a rolling temporal window propagates the synchronized state over long PDE time horizons. We characterize the local composition perturbation through Lie brackets and derive a recursive bound for
its propagation across rollouts. Under a mixed regime which allows for varying degrees of local rollout stability in the perturbations, we show that the long-horizon splitting error can remain bounded. We evaluate ChronoSync on FitzHugh–Nagumo, viscous Burgers, Darcy transport, and Rayleigh–B\'enard convection, spanning increasingly complex multiphysics interactions from bidirectional linear coupling to nonlinear transport, density-driven flow, and buoyancy–advection feedback under incompressibility. Across these case studies, ChronoSync recovers close to 90\% of the conditional to joint oracle error gap on average and is generally the best decoupled data method, substantially approaching models trained directly on coupled trajectories. ChronoSync additionally recovers physically meaningful coupled observables, closely tracking solute transport in Darcy flow and convective heat transport in Rayleigh-B\'enard convection. These results demonstrate that long-horizon coupled dynamics can be recovered from decoupled generative models by synchronizing their probability flows across diffusion time and propagating that synchronization coherently across PDE time.
\end{abstract}

\section{Introduction}

Developing surrogate models for multiphysics (i.e., multi-field) coupled partial differential equations (PDEs) over long time horizons is challenging due to the complex spatial and temporal interactions between the physics variables \citep{zhang2025m2pde, gao2026gencp}. Localized dynamics in one field can influence not only its own future evolution, but also the evolution of other coupled fields at different spatial locations and later times. Consequently, surrogates need to resolve two kinds of dependencies simultaneously: cross-field and long-horizon temporal evolution \citep{lippe2023pderefiner}. While deterministic and generative surrogates have demonstrated strong performance for long-horizon prediction of single-physics systems \citep{brandstetter2022message,lippe2023pderefiner,cachay2025elucidated,kohl2026diff}, coupled multiphysics PDEs remain more challenging because nonlinear interactions can arise through multiple, system-dependent coupling mechanisms \citep{keyes2013multiphysics}.

Generally, learning coupled dynamics assumes access to training trajectories from the fully coupled system, which can be computationally expensive. Whereas, in many settings, the available information may instead be fragmented across decoupled or conditional simulations and observations \citep{majid2026ambientphysics}. Recovering a coherent coupled solution from such partial information is interesting beyond computational considerations: it asks whether independently learned physics knowledge can be composed to reconstruct dynamics that were never observed jointly during training \citep{neary2023phnn}. Moreover, even when coupled trajectories are available, directly learning the full joint dynamics need not be the only effective strategy. Decomposing the problem into specialized conditional models can reduce the complexity of the individual learning tasks, at the cost of introducing an additional approximation when these models are composed. 


Composing separately trained conditional models introduces a further challenge. Even if the conditional models can be combined accurately within a local prediction window, their composition generally incurs a splitting error. For example, prior work has shown that composing deterministic surrogates trained on decoupled physics can deteriorate substantially \citep{zhang2025m2pde}. Critically, in a rolling forecast, this error is not isolated. It perturbs the state supplied to subsequent windows and can therefore accumulate over PDE time. Thus, long-horizon composition requires controlling not only local synchronization error, but also its repeated propagation through the rollout.

\begin{figure}[ht]
    \centering
    \includegraphics[width=\linewidth]{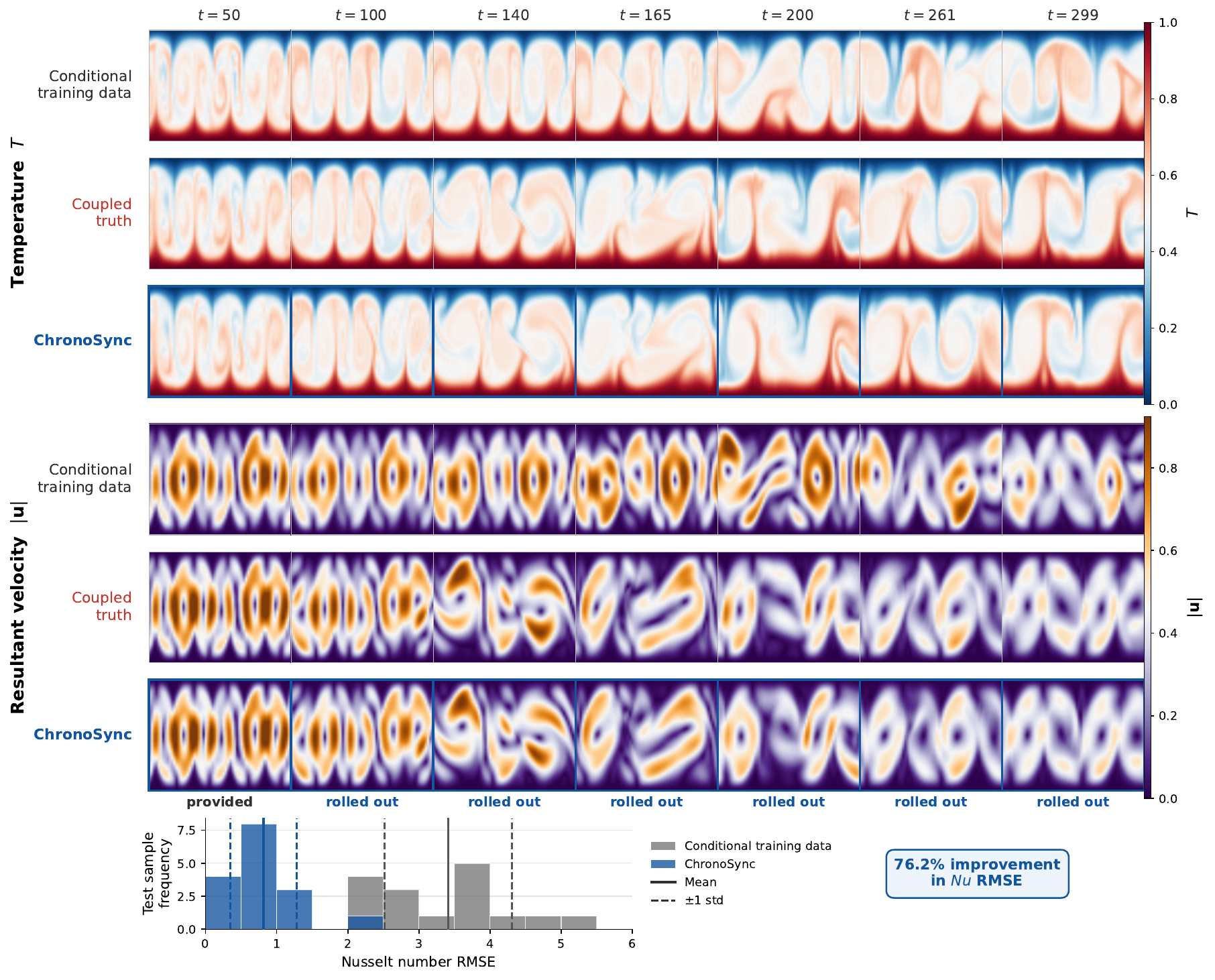}
    \caption{
    \textbf{ChronoSync's autoregressive $T \leftrightarrow (u_x,u_y)$ synchronization tracks coupled Rayleigh–B\'enard convection beyond initially aligned conditional training data.}
    The states upto $t=54$ are provided, while subsequent states are rolled
    out autoregressively. For temperature $T$ and resultant velocity $|\mathbf{u}|$, the rows compare conditional training data, coupled reference solution, and ChronoSync composition. ChronoSync closely tracks the $T$ plume dynamics and the $|\mathbf{u}|$ spatial structures over the rollout despite substantial drift between the conditional and coupled trajectories. The bottom histogram compares Nusselt number $Nu$ (a nondimensional measure of convective heat transport) RMSE over 16-sample stress-test subset selected solely by poor conditional performance, without reference to ChronoSync. ChronoSync reduces mean $Nu$ RMSE by 76.2\% relative to the conditional training data and exhibits lower variability. 
    }
    \label{fig:chronosync_rbc}
\end{figure}

We propose \emph{ChronoSync}, which recovers coupled long-horizon dynamics by synchronizing independently trained conditional Elucidated Rolling Diffusion Models (ERDMs) at inference. ERDMs generate PDE evolution given a window length and recursively roll these windows forward in physical time \citep{cachay2025elucidated}. Each conditional ERDM can be viewed as a probability flow ODE and defines a vector field over diffusion time for each PDE field. ChronoSync sequentially composes these probability flow operators within each denoising step and then advances the resulting synchronized state through the next PDE time window. As shown in Figure \ref{fig:chronosync_rbc}, this procedure can recover dynamics substantially closer to the coupled reference despite never training on coupled trajectories.



Operator splitting provides a natural route to analyzing ChronoSync. The local discrepancy introduced by composing the conditional probability flow ODEs is characterized by their Lie brackets. This local splitting defect enters each rollout as a perturbation. By recursively propagating these perturbations across rolling windows, we obtain a long-horizon error recurrence. Further, we show that under a mixed regime stability condition, the accumulated splitting perturbation error can remain bounded.

We evaluate ChronoSync on four increasingly challenging coupled PDE systems spanning reaction-diffusion (PDEBench \cite{takamoto2022pdebench}), nonlinear transport, Darcy flow (MultiPhysicsBench \cite{yang2025multiphysicsbench}), and Rayleigh-B\'enard convection \citep{kontolati2024latentNO}. Across these problems, ChronoSync substantially reduces the gap between decoupled conditional trajectories and coupled data reference models, while also recovering physically meaningful coupled observables. As such, the main contributions of our paper include: (1) ChronoSync introduces a coupled rolling inference procedure that synchronizes independently trained conditional probability flow fields within each diffusion step using operator splitting, enabling long‑horizon coupled PDE generation from decoupled models; (2) We characterize the local composition error through Lie brackets and derive a recursive perturbation bound describing how splitting error propagates across rolling PDE time windows; and (3) Our empirical evaluations show that ChronoSync substantially approaches models trained directly on coupled PDE data despite its training regime being weaker than the coupled/joint data models.

\section{Related Works}

\textbf{Long-horizon forecasting} Long-horizon PDE forecasting has been studied extensively using both deterministic autoregressive surrogates and generative models. Deterministic approaches can accurately propagate learned dynamics. However, repeated autoregressive rollout can amplify local prediction errors and induce distribution shift over long rollouts \citep{lippe2023pderefiner,liao2026vamo}. Generative approaches have consequently explored diffusion-based and flow-based formulations for modeling temporal evolution and uncertainty, including DYffusion \citep{cachay2023dydiffusion}, Dynamical Diffusion \citep{guo2025dynmdiff}, autoregressive conditional diffusion models \citep{kohl2026diff}, Recursive Flow Matching \citep{huang2026recfm}, and autoregressive models \citep{yang2026arone}. In particular, ERDMs generate fixed temporal windows and recursively advance them through PDE time \citep{cachay2025elucidated}. This potentially provides a stable mechanism for long-horizon generative prediction over PDE time. Despite these advances, maintaining accurate dynamics under repeated rollout remains challenging, as these surrogates condition future predictions on their own outputs \citep{brandstetter2022message}.

\textbf{Compositional modeling} A complementary direction decomposes the complex problem of learning coupled PDE systems into reusable components that are composed at inference time. Neural operator approaches such as Origo \citep{sun2026origo} and Learnable Composition \citep{chen2026learnable} use operator or spatial decomposition to construct coupled physical models. More closely related to this study is M2PDE \citep{zhang2025m2pde} which learns conditional denoising diffusion probabilistic models \citep{ho2020ddpm} from decoupled physics and iteratively composes them to recover coupled solutions. More recently, GenCP \citep{gao2026gencp} formulates the problem of conditional training to joint/coupled generation through the composition of flow matching models \citep{lipman2023flow}. However, when such composition is repeatedly embedded within a long-horizon rolling forecast, local composition errors become perturbations of the state supplied to subsequent windows. This creates an additional error propagation mechanism that existing compositional frameworks do not explicitly address. In contrast, ChronoSync explicitly addresses this and synchronizes conditional models via local composition over both diffusion time and overlapping PDE time rollouts.


\section{Methods}


\subsection{Preliminaries}\label{sec:prelims}

\textbf{Setup and notation} Consider a time-dependent system of PDEs (see Appendix \ref{app:PDEs} for canonical examples) which has been discretized in space using a finite difference or finite element approach, leading to a semi-discrete representation of the PDE solution. Let $y(t) \in \mathcal{Y}$ denote the \emph{coupled} PDE state, with field components $y(t) = \big(y^1(t), \dots, y^K(t)\big)$ evaluated at time $t$ on a structured spatial grid. We consider discrete times $t_n = n\,\Delta t$ and write $y^k_n := y^k(t_n)$ for field component $k$. $y^k_n|y^{\neg k}_n~\forall~k \in \{1 \dots K\}$ denotes the field $k$ at time $t_n$ with all the other fields $y^{\neg k}_n:=\{y^j_n\}_{j\neq k}$ frozen at $t_n$. These frozen fields are the conditional fields. $y^k_{n+1:n+W}|y^{\neg k}_{n+1:n+W}$ denotes a window of time frames of length $W$  for field $y^{k}$ given the conditional fields $y^{\neg k}$ for the same window. We write $\mathbf{y}^k_n:=y^k_{n+1:n+W}$ and $\mathbf{y}^{\neg k}_n:=y^{\neg k}_{n+1:n+W}$ for a window of W frames.

\textbf{Problem formulation} We will consider a window of $W$ frames autoregressively and consider one field at a time by conditioning on the other fields: $p^W_{\theta^k}(\mathbf{y}^k_n|\mathbf{y}^{\neg k}_n,\mathbf{s}) := p_{\theta^k} (y^k_{n+1:n+W}|y^{\neg k}_{n+1:n+W},\mathbf{s})$. Additionally, the conditional models $p^W_{\theta^k}(\mathbf{y}^k_n|\mathbf{y}^{\neg k}_n,\mathbf{s})~\forall~k\in\{1,\dots,K\}$ need not be trained on the joint PDE data; they can be trained on decoupled PDE data obtained by solving for one PDE field at a time while fixing the other PDE fields. The goal is to approximate $p(y_{1:T}|\mathbf{s})$ by composing the conditional diffusion models $p^W_{\theta^k}(\mathbf{y}^k_n|\mathbf{y}^{\neg k}_n,\mathbf{s})$ autoregressively along the PDE time.

\subsection{Elucidated Rolling Diffusion Models}\label{sec:erdms}

\textbf{Training} Conditional ERDMs model $p^W_{\theta^k}(\mathbf{y}^k_n|\mathbf{y}^{\neg k}_n,\mathbf{s})$ by learning a denoiser network $\mathcal{D}^W_{\theta^k}(\bar{\mathbf{x}}^k_n|\mathbf{y}^{\neg k}_n,\mathbf{s}; \bar{\pmb{\sigma}}^W(\tau))$, where $\tau$ represent the diffusion time, $\bar{\pmb{\sigma}}^W(\tau):=(\bar{\sigma}_1(\tau),\dots,\bar{\sigma}_W(\tau))$, and $\bar{\mathbf{x}}^k_n \sim \mathcal{N}(\mathbf{y}^k_n,\textrm{diag}(\bar{\sigma}^2_1(\tau)\mathbf{I}_d,\dots,\bar{\sigma}^2_W(\tau)\mathbf{I}_d))$ \citep{cachay2025elucidated}. Here, $d$ denotes the number of spatial degrees of freedom in a single frame of field $k$, and $\mathbf{I}_d$ is the corresponding identity matrix. Furthermore, $\bar{\sigma}_w(\tau)=(\sigma_{\textrm{max}}^{1/\rho}+\tau_w(\sigma_{\textrm{min}}^{1/\rho}-\sigma_{\textrm{max}}^{1/\rho}))^{\rho}$, where $\tau_w=1-\frac{w-\tau}{W}$. The denoiser network comprises a raw neural network $F_\theta$ and preconditioning to account for frame-dependent noise levels (see \citet{karras2022elucidated} for more details). The denoiser is trained to predict the clean window $\mathbf{y}^k_n$ from the noisy version $\bar{\mathbf{x}}^k_n$ given the conditioning other fields $\mathbf{y}^{\neg k}_n$ and $\mathbf{s}$. During training, $\tau \sim \mathbb{U}[0,1)$ is randomized so the model sees the full diffusion time horizon. 

\textbf{Inference} ERDM training teaches the model to predict the window $\mathbf{y}^k_n$ given the noisy window $\bar{\mathbf{x}}^k_n$ with the weighting factors skewing the model capacity towards frames with lower noise. Inference denoises a state under a decreasing noise schedule via the score-SDE formalism by \cite{song2021score}. Extending this to a window $W$ of frames with increasing noise levels is possible so long as the covariance $\pmb{\Sigma}$ is block-diagonal \citep{karras2022elucidated}. The rate of change of $\bar{\mathbf{x}}^k_n$ with the noise levels is 
$\frac{d\bar{\mathbf{x}}^k_n}{d\tau}=\frac{d\bar{\pmb{\sigma}}^W}{d \tau} \odot \left[(\bar{\mathbf{x}}^k_n-\mathbf{\hat{y}}^k_n)\oslash\bar{\pmb{\sigma}}^W\right],~\mathbf{\hat{y}}^k_n:=\mathcal{D}^W_{\theta^k}(\bar{\mathbf{x}}^k_n|\mathbf{c}^k_n; \bar{\pmb{\sigma}}^W)$, where $\mathbf{c}^k_n$ is the conditioning data while $\odot$ and $\oslash$ respectively denote component-wise product and division.
This formulation provides a means to apply an Euler scheme to denoise the frame. A $2^{\textrm{nd}}$ order Heun corrector is further applied to improve this frame's denoising accuracy. Appendix \ref{app:erdm} provides the full details.

\subsection{Operator Splitting in Elucidated Rolling Diffusion Models}\label{sec:splitting_erdms}

\textbf{Scope of the analysis} We analyze the error from sequentially composing learned conditional probability-flow fields relative to the unsplit flow induced by their sum. We do not assume that learned conditionals are exactly compatible with a common joint distribution, nor that their summed flow equals the unavailable ideal coupled-data flow. Discrepancies from the ideal flow are treated separately; Appendix \ref{sec:denoiser_error} incorporates bounded model perturbations into the rollout recurrence, while the overall practical consequences are evaluated empirically.


\textbf{Commutativity} Consider a PDE with two coupled physics states $y^1(t)$ and $y^2(t)$. We assume the states to be scalar-valued variables, but the discussion can be easily extended multiple vector-valued states. Assuming the PDE time is discretized using $N_t$ time points, we define the coupled state vector $\mathbf{x}=\left(\mathbf{x}^{(1)},\cdots,\mathbf{x}^{(N_t)}\right)$ where $\mathbf{x}^{(n)} = \left(\mathbf{x}^{1,(n)},\mathbf{x}^{2,(n)}\right)$ is the noisy estimate of $(y^1_n,y^2_n)$. The probability flow ODE for inference can be generally written as
\begin{equation}
    \label{eqn:math1}
    \dot{\mathbf{x}}(\tau) =\mathcal{V}(\mathbf{x},\tau)=\frac{1}{2} \dot{C}(\tau) C(\tau)^{-1} \Big(\mathbf{x}-\mathcal{D}(\mathbf{x};C(\tau))\Big) 
\end{equation}
where, $C(\tau)$ is the covariance depending on diffusion time $\tau$, while $\mathcal{D}(.)$ is the denoiser (the conditioning information is suppressed for brevity). The flow field $\mathcal{V} = (\mathcal{V}_1,\mathcal{V}_2)$ can be split as $\mathcal{V}(\mathbf{x},\tau)= \mathcal{F}(\mathbf{x},\tau)+\mathcal{G}(\mathbf{x},\tau)$
where $\mathcal{F}=\big(\mathcal{V}_1,0\big)$ and $\mathcal{G}=\big(0,\mathcal{V}_2\big)$ are the flow fields for variables $\mathbf{x}^1$ and $\mathbf{x}^2$, respectively. We can introduce an additional level of splitting based on the PDE time frames as $\mathcal{F} = \sum_{n=1}^{N_t}\mathcal{F}^{(n)}, \ \mathcal{G} = \sum_{n=1}^{N_t}\mathcal{G}^{(n)}$, where $\mathcal{F}^{(n)}$ and $\mathcal{G}^{(m)}$ have block supports only on $\mathbf{x}^{1,(n)}$ and $\mathbf{x}^{2,(m)}$, respectively. Note that the flow field in \eqref{eqn:math1} is exact in that it operates on the coupled physics variables jointly. We define a flow map associated with the exact flow field in \eqref{eqn:math1}, which we remark is a non-autonomous ODE. Thus, the flow map is not diffusion time translation invariant, and needs to be explicitly represented both the start and end times \citep{blanes2024splitting}. We subdivide the diffusion time interval $[0,1]$ into $S$ sub-intervals with the ordering $\tau_S  < \cdots < \tau_0$ and set $h_k := |\tau_{k+1}-\tau_k|$. Denoting $\mathbf{x}_{k} = \mathbf{x}(\tau_k)$, the one step flow map is $\mathbf{x}_{k+1}\equiv \Phi^{\tau_{k+1},\tau_k}_{\mathcal{F}+\mathcal{G}}(\mathbf{x}_k)$.

Now consider the probability flow ODE where the flow field is $\mathcal{F}(\mathbf{x},\tau)$. This corresponds to training a denoiser for $\mathbf{x}^1$ conditioned on $\mathbf{x}^2$. Similary, the ODE with flow field $\mathcal{G}(\mathbf{x},\tau)$ corresponds to training a denoiser for $\mathbf{x}^2$ conditioned on $\mathbf{x}^1$. This leads to a decoupled physics solve for the two variables.
In this setting, we introduce a Heun-type Lie-Trotter-type splitting scheme (see Appendix \ref{sec:lt_na} for details) defined as $\mathbf{x}_{k+1}^{\mathrm{LT}} =  H^{\tau_{k+1},\tau_k}_{\mathcal{F}} \circ H^{\tau_{k+1},\tau_k}_{\mathcal{G}}(\mathbf{x}^{LT}_k)$, where $\mathbf{x}^{LT}_k$ approximates $\mathbf{x}_k$. Here $H^{\tau_{k+1},\tau_k}_{\mathcal{F}}$ and $H^{\tau_{k+1},\tau_k}_{\mathcal{G}}$ are respectively the Heun update operators for the $\mathcal{F}$-subproblem and $\mathcal{G}$-subproblem. In general, non-commutativity of the one step flow maps results in the total accumulated error $\varepsilon$ at final ODE time, which can be estimated as
\begin{equation}\label{eqn:math3}
     \varepsilon \leq C\sum_{k=0}^{S-1} \left( \frac{h_k^2}{2} \| [\mathcal{F},\mathcal{G}](\mathbf{x}_k,\tau_k)\|  \right) + \mathcal{O}(h^2)
\end{equation}
under sufficient regularity of the flow fields, where $h = \max_k h_k$ while $C$ is a constant that depends on the Lipschitz constants of the flow fields and the final ODE time.
In \eqref{eqn:math3} the non-commutativity is characterized by the Lie bracket $[\mathcal{F},\mathcal{G}](\mathbf{x}_k,\tau_k)$, with the higher order error terms also depending on it.


\textbf{Splitting perturbation in a single window} ERDMs maintain a rolling window of $W$ frames which advances along the PDE time axis. During rollout $r$, we denote the coupled variable after $k$ denoising steps within the Heun loop as $\mathbf{x}_{r,k} = \left(\mathbf{x}_{r,k}^{(1)},...,\mathbf{x}_{r,k}^{(W)}\right)$. At the end of the $S$ denoising steps, ERDM commits the first frame after a rollout, while retaining the remaining partially denoised time frames for the next rollout after shifting by $n_{\mathrm{cln}}=1$ frames.
The state for the next rollout is initialized as $\mathbf{x}_{r+1,0} = \left(\mathbf{x}_{r,S}^{(2)},...,\mathbf{x}_{r,S}^{(W)}, \mathbf{x}_{r+1,0}^{(W)} \right)$, where $\mathbf{x}_{r+1,0}^{(W)}$ is a newly initialized noise frame. Introducing the shorthand notation $[\mathcal{F},\mathcal{G}]_{r,k} := [\mathcal{F},\mathcal{G}]\left(\mathbf{x}_{r,k}, \tau_k\right)~\mathrm{,}~[\mathcal{F}^{(n)},\mathcal{G}^{(m)}]_{r,k} := [\mathcal{F}^{(n)},\mathcal{G}^{(m)}]\left(\mathbf{x}_{r,k}, \tau_k\right)$, the accumulated Lie-Trotter perturbation $\eta_r$ generated over $W$ frames at rollout $r$ can be estimate as
\begin{align}
    \label{eqn:math4}
    \|\eta_r\| \leq \underbrace{C\sum_{k=0}^{S-1} \frac{h_k^2}{2}\sum_{n=1}^{W}\|[\mathcal{F}^{(n)},\mathcal{G}^{(n)}]_{r,k}\|}_{\rm{I}}+\underbrace{C\sum_{k=0}^{S-1}\frac{h_k^2}{2}\sum_{\substack{n,m=1\\n\neq m}}^{W}\|[\mathcal{F}^{(n)},\mathcal{G}^{(m)}]_{r,k}\|}_{\rm{II}} + \mathcal{O}(h^2).
\end{align}
In \eqref{eqn:math4}, $\rm{I}$ captures non-commutativity between the two physics flows at the same PDE time, while $\rm{II}$ captures non-commutativity across different PDE times $t_n$ and $t_m$.

\textbf{Accumulated splitting errors with the rolling state} After committing the first frame of the window, ERDM shifts the overlapping window forward by one frame. Hence, the perturbation propagated between rollouts must be defined over the entire $W$-frame rolling state. Let $\delta_r=(\delta_r^{(1)},\ldots,\delta_r^{(W)})$ denote the perturbation of the rolling state entering rollout $r$ due to splitting errors accumulated during previous rollouts, with $\delta_r$ having a form similar to $\eta_r$ and satisfying an estimate similar to \eqref{eqn:math4}. For brevity, we write $\mathbf{x}_r := \mathbf{x}_{r,0}$. At rollout $r$, let $\Psi_r$ denote the differentiable reference (i.e., unsplit) denoising map over a completed Heun loop, with $\Psi_r(\mathbf{x}_r) = \mathbf{x}_{r,S}$. Applying the reference map to the perturbed window and performing a local linearization gives $\Psi_r(X_r+\delta_r) = \Psi_r(X_r) + J_r \delta_r + \mathcal{O}(\|\delta_r\|^2)$, where $J_r \equiv \nabla_\mathbf{x} \Psi_r(\mathbf{x})$.

During rollout $r$, ERDM performs Heun integration and introduces operator splitting perturbation $\eta_r$. After rollout $r$ and before shifting, the perturbation is $\tilde{\delta}_r:=J_r \delta_r+\eta_r$, where we have ignored higher order terms.
The first term linearly approximates the inherited accumulated perturbation from the previous rollout into $r$. The second term represents new perturbation from operator splitting. In the inherited perturbation term $J_r \delta_r$, all components of $\delta_r$ contribute. However, after shifting the window, the first component of the perturbation which represents the committed frame from the previous rollout does not propagate to the next rollout. To formalize this, we define a window (linear) shift operator $\mathcal{S}_W(z^{(1)},z^{(2)},\dots,z^{(W)}) \equiv (z^{(2)},\dots,z^{(W)},0)$. Therefore, the perturbation entering the new rollout is $\delta_{r+1} = \mathcal{S}_W(\tilde{\delta}_r)$. We define the sensitivity coefficient $L_r \equiv \|\mathcal{S}_W J_r\|$ measuring the local sensitivity of the shifted rolling state to perturbations accumulated from the previous rollout. Then the magnitude of the new rollout can be estimated as
\begin{equation}
\label{eqn:math7}
    \|\delta_{r+1}\| \leq L_r \|\delta_{r}\|+\|\mathcal{S}_W \eta_r\|.
\end{equation}

Considering \eqref{eqn:math7} and under standard regularity assumptions stated precisely in Appendix \ref{app:CSError}, we can show the following rollout error bound resulting from operator splitting in ERDMs.

\begin{theorem}[Informal error bound]
\label{thm:chronosyncErrorMain}
Given the one rollout error bound in \eqref{eqn:math7}, the perturbation error after $R$ rollouts is bounded by the propagated initial full window splitting perturbation error plus the sum of all splitting perturbations weighted by the sensitivities of subsequent rollouts,
\begin{equation}
    \label{eqn:math8}
    \|\delta_{R+1}\| \leq \left(\prod_{q=1}^{R}L_q\right) \|\delta_1\| + \sum_{r=1}^{R} \left(\prod_{q=r+1}^{R}L_q\right)  \|\mathcal{S}_W\eta_r\|
\end{equation}
\end{theorem}
If the first window is exactly provided, then $\|\delta_1\| \approx 0$. Furthermore, the denoiser error in modeling the decoupled physics variables $y^1$ and $y^2$ introduce additional perturbations $\zeta_r$ over $\eta_r$ during the rollout. A detailed derivation and discussion on Theorem \ref{thm:chronosyncErrorMain} is provided in Appendix \ref{app:CSError}.

Using \eqref{eqn:math8}, we can perform a regime analysis of the rollout splitting error growth based on whether the sensitivity coefficient is non-expansive ($L_r<1 ~\forall~r$), neutral ($L_r \approx 1 ~\forall~r$), or expansive ($L_r>1 ~\forall~r$). For practical coupled PDEs, we consider the following mixed regime. 
\begin{corollary}[Mixed regime]
\label{corr:regime5Main}
If $\prod_{q=r+1}^R L_q \leq C_L \rho^{R-r}$ for some $0<\rho<1$ and a constant $C_L$, and the per-rollout splitting error is bounded $\|\mathcal{S}_W\eta_r\|\leq \epsilon$, then
\begin{equation}
    \label{eqn:math9}
    \lim_{R \to \infty} \sup \|\delta_R\| \leq C_L\epsilon/(1-\rho)
\end{equation}
\end{corollary}
Under the regularity assumptions of Appendix \ref{app:CSError}, bounded aggregate Lie brackets and higher-order remainders imply $\|\mathcal{S}_W\eta_r\|
\leq \epsilon$, providing a uniform bound on the splitting perturbation injected by each rollout. Note that the mixed regime condition does not require every rollout to be locally
non-expansive. Individual rollouts may have $L_r>1$, provided that their cumulative sensitivity products decay geometrically. 
Thus, $\prod_{q=r+1}^{R} L_q
\leq C_L \rho^{R-r}$ with $
0<\rho<1$ is a sufficient condition analogous to uniform exponential stability in non-autonomous dynamical systems \citep{potzsche2010geodyn}.


\subsection{ChronoSync Algorithm}

From Section \ref{sec:splitting_erdms}, the splitting scheme advances the coupled state flow map via the composition $\mathbf{x}_{i+1}^{\mathrm{LT}}= \Phi^{\tau_{i+1},\tau_i}_{\mathcal{F}} \circ \Phi^{\tau_{i+1},\tau_i}_{\mathcal{G}}(\mathbf{x}_i)$ with $i$ denoting the discrete diffusion time index. 
Restricting the noisy states to a window $W$ of PDE time frames and maintaining a rolling window where the first frame is committed after each rollout, as in ERDMs, ChronoSync composes decoupled flow fields to recover the coupled state $\mathbf{x}=(\mathbf{x}^1,\mathbf{x}^2)$. In the context of Theorem \ref{thm:chronosyncErrorMain} and the discussion leading up to it, provided that the per-rollout perturbation error is bounded and that expansive rollouts ($L_r>1$) are sufficiently offset by non-expansive ones ($L_r<1$), the PDE time long-horizon composition error due to operator splitting stays bounded (Corollary \ref{corr:regime5Main}).


Mapping this discussion to the conditional models introduced in
Section~\ref{sec:prelims},
$p^W_{\theta^k}(\mathbf{y}^k_n\mid
\mathbf{y}^{\neg k}_n,\mathbf{s})$ for
$k\in\{1,\dots,K\}$, we construct the coupled probability flow by
sequentially evaluating the conditional field models within each Heun
step. \textcolor{black}{At diffusion step $i$, each conditional model denoises its noisy window
$\bar{\mathbf{x}}^k_n$ conditioned on $\mathbf{y}^{\neg k,\mathrm{new}}$, and its own unrelaxed
estimate is then immediately available to the subsequent fields in the sweep. The relaxation
$\tilde{\mathbf{y}}^k_n \leftarrow \kappa\,\mathbf{y}^{k,\mathrm{new}}_n
+(1-\kappa)\tilde{\mathbf{y}}^{k,\mathrm{old}}_n$ is applied once after the sweep. With
$\kappa=1$ this is exactly the sequential Lie--Trotter composition.}


\begin{wrapfigure}{r}{0.52\textwidth}
\vspace{-0.8\baselineskip}
\begin{minipage}{\linewidth}

\noindent\rule{\linewidth}{0.8pt}

\captionsetup{
    labelfont=bf,
    textfont=normalfont,
    labelsep=space,
    justification=raggedright,
    singlelinecheck=false,
    aboveskip=2pt,
    belowskip=2pt
}
\captionof{algorithm}{ChronoSync Heun loop (descriptive)}
\label{alg:chronosync_heun}

\noindent\rule{\linewidth}{0.4pt}

\begin{algorithmic}[1]
\Require noisy windows $\{\bar{\mathbf{x}}^k_n\}_{k=1}^K$,
cross-field estimates $\{\tilde{\mathbf{y}}^k_n\}_{k=1}^K$,
static conditioning $\mathbf{s}$,
$n_{\mathrm{cln}}=1$, steps $S$,
relaxation $\kappa\in[0,1]$
\State $\Delta\tau \gets 1/S$

\For{$i=0,\dots,S-1$}
    \State $\tau_i\gets i/S$, \quad
    $\tau_{i+1}\gets(i+1)/S$
    \State $\pmb{\sigma}_i\gets\bar{\pmb{\sigma}}^W(\tau_i)$,
    \quad
    $\pmb{\sigma}_{i+1}\gets\bar{\pmb{\sigma}}^W(\tau_{i+1})$
    \State $\dot{\pmb{\sigma}}_i\gets
    \partial_\tau\bar{\pmb{\sigma}}^W(\tau_i)$
    \State \textcolor{black}{$\tilde{\mathbf{y}}_n^{k,\mathrm{old}} \gets \tilde{\mathbf{y}}_n^{k}, \quad
        \mathbf{y}^{k,\mathrm{new}} \gets \tilde{\mathbf{y}}_n^{k} \quad \forall k$}

    \For{$k=1,\dots,K$}

    \State \textcolor{black}{$\mathbf{c}_n^{k} \gets (\mathbf{y}^{\neg k,\mathrm{new}}, \mathbf{s})$}

    \State $\hat{\mathbf{y}}^k\gets
    \mathcal{D}^W_{\theta^k}
    \left(
    \bar{\mathbf{x}}^k_n
    \mid\mathbf{c}^k_n;
    \pmb{\sigma}_i
    \right)$
    \State $\mathbf{d}^k\gets
    \dot{\pmb{\sigma}}_i\odot
    (\bar{\mathbf{x}}^k_n-\hat{\mathbf{y}}^k)/
    \pmb{\sigma}_i$
    \State $\bar{\mathbf{z}}^k\gets
    \bar{\mathbf{x}}^k_n+\Delta\tau\,\mathbf{d}^k$

    \If{$\tau_{i+1}<1$}
        \State $\dot{\pmb{\sigma}}_{i+1}\gets
        \partial_\tau\bar{\pmb{\sigma}}^W(\tau_{i+1})$
        \State $\hat{\mathbf{y}}^{\prime k}\gets
        \mathcal{D}^W_{\theta^k}
        \left(
        \bar{\mathbf{z}}^k
        \mid\mathbf{c}^k_n;
        \pmb{\sigma}_{i+1}
        \right)$
        \State $\mathbf{d}^{\prime k}\gets
        \dot{\pmb{\sigma}}_{i+1}\odot
        (\bar{\mathbf{z}}^k-\hat{\mathbf{y}}^{\prime k})/
        \pmb{\sigma}_{i+1}$
        \State $\bar{\mathbf{x}}^k_n\gets
        \bar{\mathbf{x}}^k_n+
        \tfrac{\Delta\tau}{2}
        (\mathbf{d}^k+\mathbf{d}^{\prime k})$
        \State $\mathbf{y}^{k,\mathrm{new}}\gets
        \hat{\mathbf{y}}^{\prime k}$
    \Else
        \State $\bar{\mathbf{x}}^k_n\gets\bar{\mathbf{z}}^k$
        \State $\mathbf{y}^{k,\mathrm{new}}\gets
        \hat{\mathbf{y}}^k$
    \EndIf
    \EndFor
    \State \textcolor{black}{$\tilde{\mathbf{y}}^k_n\gets
        \kappa\,\mathbf{y}^{k,\mathrm{new}}
        +(1-\kappa)\tilde{\mathbf{y}}^{k,\mathrm{old}}_n\quad\forall k$ }
    \State $[\bar{\mathbf{x}}^k_n]_{1:n_{\mathrm{cln}}}
    \gets[\mathbf{y}^k_n]_{1:n_{\mathrm{cln}}}
    \quad\forall k$
\EndFor

\State \Return
$\{\bar{\mathbf{x}}^k_n\}_{k=1}^K,
 \{\tilde{\mathbf{y}}^k_n\}_{k=1}^K$

\end{algorithmic}


\hrule

\end{minipage}
\vspace{-0.6\baselineskip}
\end{wrapfigure}


Algorithm \ref{alg:chronosync_heun} summarizes the resulting ChronoSync Heun loop. Across PDE time, Algorithm~\ref{alg:chronosync_heun} is applied for $R$ rolling window rollouts. After completing rollout $r$, the window is
shifted forward by one PDE time frame and its first newly generated frame
is committed to the coupled trajectory. When entering rollout $r+1$, the
cross-field conditioning window therefore contains $W-1$ available frames
from the current coupled trajectory. ChronoSync pads the missing terminal frame independently for each field $k$ by repeating its last valid frame. The target windows are shifted in the same manner, except that their newly exposed terminal frame is initialized at the corresponding ERDM noise level and subsequently denoised through the coupled Heun loop. Consequently, synchronization is performed repeatedly both along diffusion
time within each rollout and along PDE time as the window advances.

ChronoSync optionally performs $n_{\mathrm{boot}}^{\mathrm{roll}}$ additional bootstrap refinements before committing the newly generated frame of each rollout. Each bootstrap therefore re-solves the same PDE time window using the most recently synchronized coupled estimate as its prescribed state. After $n_{\mathrm{boot}}^{\mathrm{roll}}$ such refinements, the resulting window is written back to the rolling trajectory and the algorithm proceeds to rollout $r+1$.


\section{Experiments}

\subsection{Case Studies and Baselines}

We evaluate ChronoSync on 4 coupled PDE systems with increasing complexity of the interactions between physical fields: FitzHugh-Nagumo (PDEBench \cite{takamoto2022pdebench}), viscous Burgers, Darcy flow (MultiPhysicsBench \cite{yang2025multiphysicsbench}), and Rayleigh-B\'enard convection \citep{kontolati2024latentNO}. The coupled variables of interest are $u\leftrightarrow v$ for FitzHugh-Nagumo, $v \rightarrow c$ for Burgers, $c\leftrightarrow q$ for Darcy and $T\leftrightarrow (u_x,u_y)$ for Rayleigh-B\'enard. The corresponding spatio-temporal resolutions are $128X~\times~101T$, $256X~\times~512T$, $64X~\times~64Y~\times~300T$, and $64X~\times~64Y~\times~300T$. We evaluate ChronoSync against the original M2PDE \citep{zhang2025m2pde} and an autoregressive extension of it, M2PDE-AR, to handle long time horizons. We also evaluate against the GenCP \citep{gao2026gencp} extension GenCP-AR. These form our decoupled baselines since these models are trained on decoupled physics (i.e., conditional) data. For generating the conditional training data for Darcy and Rayleigh-B\'enard systems, we adopt a windowed pre-iteration strategy similar to that adopted in \cite{zhang2025m2pde,gao2026gencp}. For reference, we additionally train ERDM-Joint \citep{cachay2025elucidated} and FNO-AR-Joint \citep{brandstetter2022message} directly on coupled trajectories as coupled data oracles. Across all methods, we use broadly comparable model complexity and representational power for the backbones. ChronoSync uses $\kappa=0.25$ and $n_{\mathrm{boot}}^{\mathrm{roll}}=1$.






\subsection{Scalar Error Metrics}


Table \ref{tab:main_rell2} presents the long-horizon relative ($\ell_2$) errors. All compositional methods perform well on the relatively simple FitzHugh-Nagumo system, whereas their differences become pronounced as coupling complexity increases. Across Burgers, Darcy transport, and Rayleigh-B\'enard convection, ChronoSync reduces error by 53\%-74\% relative to the strongest decoupled compositional baseline for each field. M2PDE-AR diverges for Darcy transport, while applying the original M2PDE to the complete 300 frames trajectory exceeds the available GPU memory. Overall, ChronoSync is the strongest method trained exclusively on decoupled trajectories.

\begin{table*}[ht]
\centering
\caption{
\textbf{Long-horizon rollout accuracy measured by relative $\ell_2$ error
(lower is better).} ERDM-Joint and FNO-AR-Joint are trained directly on coupled trajectories with the same amount of data as the decoupled models and serve as oracles. Bold indicates the best method trained without coupled trajectories and italic indicates the second best. All decoupled models and the coupled data oracles use the same window length and the same amount of training data for a given case study.
}
\label{tab:main_rell2}
\footnotesize
\setlength{\tabcolsep}{2.8pt}
\renewcommand{\arraystretch}{1.15}

\begin{tabularx}{\textwidth}{
@{}
l
>{\raggedright\arraybackslash}X
ccccccc
@{}
}
\toprule

& &
\multicolumn{7}{c}{\textit{Increasing complexity} $\longrightarrow$}
\\[5pt]

& &
\multicolumn{2}{c}{FitzHugh-Nagumo}
& \multicolumn{1}{c}{Burgers}
& \multicolumn{2}{c}{Darcy transport}
& \multicolumn{2}{c}{Rayleigh-B\'enard}
\\

\cmidrule(lr){3-4}
\cmidrule(lr){5-5}
\cmidrule(lr){6-7}
\cmidrule(lr){8-9}

Training data
& Method
& $u$
& $v$
& $c$
& $c$
& $q$
& $T$
& $(u_x,u_y)$
\\
\midrule

\multirow{5}{*}{Decoupled}
& Conditional trajectories
& 0.745
& 0.922
& 0.504
& 0.165
& 0.358
& 0.219
& 0.977
\\

& M2PDE
& 0.013
& 0.01
& 0.131
& OOM$^\dagger$
& OOM$^\dagger$
& OOM$^\dagger$
& OOM$^\dagger$
\\

& M2PDE-AR$^*$
& $\mathbf{0.007}$
& $\mathit{0.006}$
& 0.1
& --
& --
& 0.189
& 0.758
\\

& GenCP-AR$^*$
& 0.027
& 0.055
& $\mathit{0.067}$
& $\mathit{0.159}$
& $\mathit{0.141}$
& $\mathit{0.162}$
& $\mathit{0.663}$
\\

& \textbf{ChronoSync (Ours)}
& $\mathit{0.009}$
& $\mathbf{0.005}$
& $\mathbf{0.025}$
& $\mathbf{0.075}$
& $\mathbf{0.036}$
& $\mathbf{0.074}$
& $\mathbf{0.217}$
\\

\midrule

\multirow{2}{*}{Coupled}
& ERDM-Joint
& 0.007
& 0.007
& 0.008
& 0.104
& 0.122
& 0.127
& 0.45
\\

& FNO-AR-Joint
& 0.003
& 0.003
& 0.008
& 0.038
& 0.018
& 0.06
& 0.138
\\
\bottomrule
\end{tabularx}

\vspace{2pt}
\parbox{\textwidth}{\footnotesize
$*$: Autoregressive extensions of M2PDE and GenCP to handle long time horizons. $\dagger$: OOM when processing the full 300 time frames jointly.
}
\end{table*}



Considering the coupled data oracles, we define the conditional to oracle gap recovered as the percentage ratio of the difference between conditional and decoupled method errors to the difference between conditional and FNO-AR-Joint errors. For the different case studies, ChronoSync recovers conditional to oracle gaps of $99.1\%$ and $99.7\%$ for FitzHugh-Nagumo, $96.5\%$ for Burgers, $70.8\%$ and $94.7\%$ for Darcy, and $91.9\%$ and $90.5\%$ for Rayleigh-B\'enard convection. Thus, ChronoSync, on an average, recovers about $90\%$ of the conditional to joint data oracle gap across all the case studies. \textcolor{black}{Even relative to a hypothetical zero error oracle, ChronoSync recovers about 83\% of the conditional to oracle gap on average. For Rayleigh-B\'enard, we used the 16 test trajectories with the largest conditional data error from Figure~\ref{fig:chronosync_rbc}, a selection that uses no method output. On 20 randomly selected test trajectories, ChronoSync still recovers $93\%$/$82\%$ of the gap (see Appendix \ref{app:rbc_random}).} We provide ablation studies in Appendix \ref{app:ablations}.





\subsection{Time Rollout Errors}



\begin{figure}[ht]
    \centering
    \includegraphics[width=\linewidth]{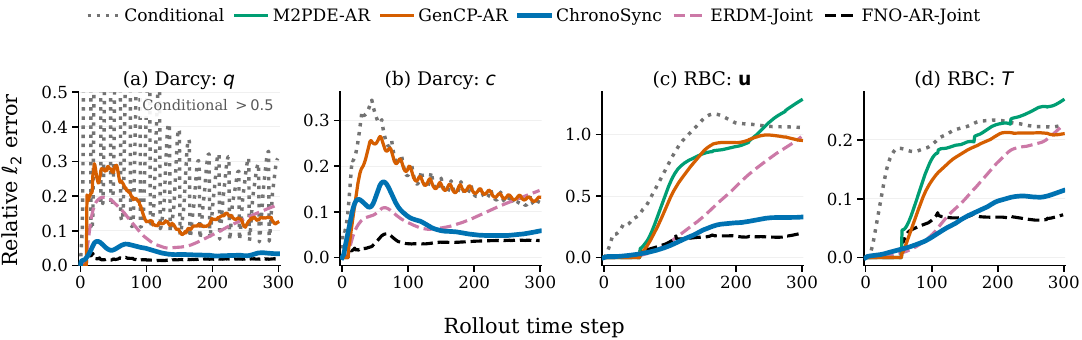}
    \caption{\textbf{Long-horizon rollout errors for Darcy and Rayleigh–B\'enard systems} as a function of PDE time for (a) Darcy pressure anomaly q, (b) Darcy concentration c, (c) Rayleigh–B\'enard velocity $\mathbf{u}$, and (d) Rayleigh–B\'enard temperature $T$. }
    \label{fig:timeErr}
\end{figure}

We evaluate relative $\ell_2$ error as a function of PDE time for the more complex 2D systems: Darcy and Rayleigh-B\'enard. Figure \ref{fig:timeErr} presents the time rollout relative $\ell_2$ error. The conditional training data remain substantially separated from the coupled reference throughout the PDE time steps. ChronoSync continuously synchronizes the decoupled field dynamics toward the coupled trajectory, maintaining substantially lower errors over long PDE time horizons. The effect is particularly pronounced for Darcy transport, where the $q$ exhibits large errors throughout the rollout and ChronoSync maintains low error for both $q$ and $c$. In Rayleigh-B\'enard, the conditional $\mathbf{u}$ and $T$ trajectories progressively diverge from the coupled reference, while ChronoSync substantially suppresses this growth and remains closer to the coupled data oracles.


\subsection{Physical Consistency}     

\begin{figure}[ht]
    \centering
    \includegraphics[width=\linewidth]{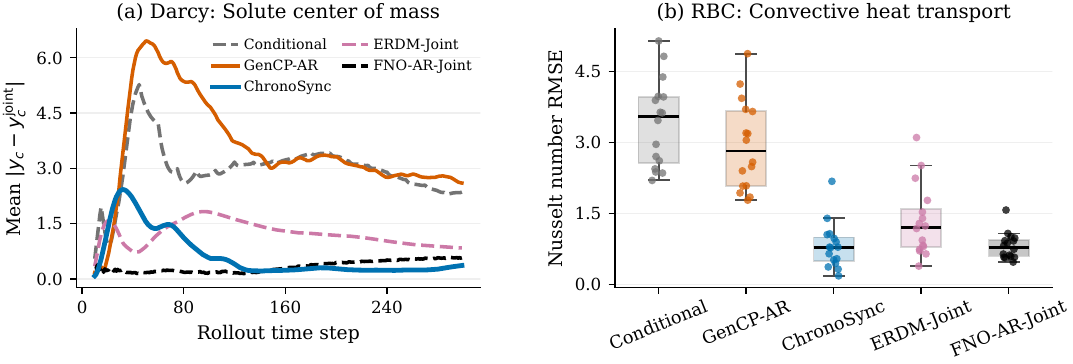}
    \caption{\textbf{Physical consistency of long-horizon predictions.} (a) Mean absolute error in the vertical solute center of mass trajectory $y_c = \int_\omega y c d\omega/\int_\omega c d\omega$ relative to the coupled Darcy reference solution. (b) Nusselt-number RMSE for Rayleigh–B\'enard, measuring error in convective heat transport.}
    \label{fig:rbcPhysicsDiag}
\end{figure}

For Darcy, we measure the vertical center of mass of the solute concentration $y_c = \int_\omega y c d\omega/\int_\omega c d\omega$, where $\omega$ is the spatial domain, against the coupled reference data. $y_c$ tracks the bulk vertical migration of the solute and integrates the effect of the coupled pressure and concentration dynamics. Figure \ref{fig:rbcPhysicsDiag}(a) shows that the conditional training data and GenCP-AR develop persistent deviation of the $y_c$ relative to the coupled data. ChronoSync strongly suppresses these deviations after the initial transition and maintains a small deviation over the rest of the rollout, approaching the coupled data oracles. For Rayleigh-B\'enard, we evaluate the Nusselt number which measures convective heat transport and report its RMSE compared to the coupled reference data. Figure \ref{fig:rbcPhysicsDiag}(b) shows that ChronoSync substantially reduces the Nusselt number RMSE compared to its conditional training data and also GenCP-AR and produces a distribution that is comparable to the coupled data oracles. 


\subsection{OOD Testing: Time Extrapolation}\label{subsec:ood}

We also test whether the recovered coupled dynamics remain coherent outside the PDE time range used for training. For the Rayleigh-B\'enard, we extend the inference from the 300 to 399 frames and compare ChronoSync with FNO-AR-Joint, the best coupled data oracle. FNO-AR-Joint obtains temperature and velocity relative $\ell_2$ errors of 0.089 and 0.345, respectively, whereas, ChronoSync obtains 0.113 and 0.322. The median Nusselt number RMSE is 0.64 for FNO-AR-Joint and 0.72 for ChronoSync, showing that it remains consistent with the best coupled data oracle.



\section{Measured Propagation of Splitting Defects}

We measure the propagation of splitting defects by perturbing a nominal ChronoSync rollout and tracking the response. The terminal noise frame is the same between the nominal and perturbed rollouts so that the ChronoSync map $\Psi_r^{\text{CS}}$ is deterministic. 


At injection rollout $r_0$, we perturb the rolling state along the splitting defect measured at $r_0$, rather than along a random direction, with a magnitude small enough to remain in the linear regime (Appendix~\ref{app:empTheory}). We roll the nominal and perturbed states forward with the same noise and record the committed frame response $c_{r_0}(\ell) = \| y^{\delta}_{r_0+\ell} - y_{r_0+\ell} \|/\|\delta\|$, where $\ell = r - r_0$. To first order, $c_{r_0}(\ell)$ is the loss/gain of the rollout propagator along the defect direction, so $c_{r_0}(\ell) \leq \prod_{q=r_0+1}^{r_0+\ell} L_q$. It is therefore a measured proxy for the sensitivity weight in the second term of \eqref{eqn:math8}.

\begin{figure}[ht]
    \centering
    \includegraphics[width=\linewidth]{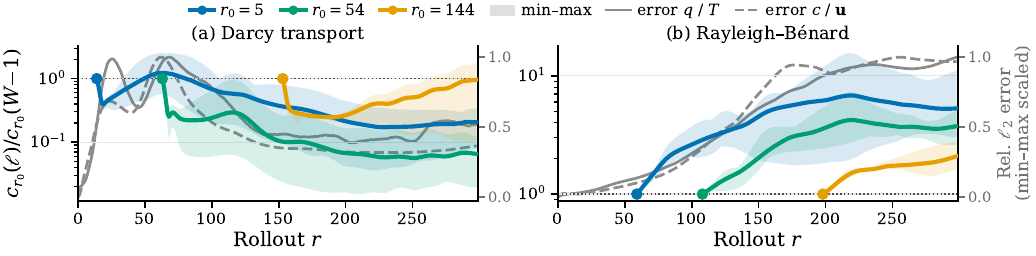}
    \caption{\textcolor{black}{\textbf{Measured propagation of splitting defects.} Normalized committed frame response $c_{r_0}(\ell)/c_{r_0}(W-1)$ for three injection rollouts $r_0$ (markers are at the boundary of the initial window; shading is min-max over 4 test trajectories). Grey right axis is relative $\ell_2$ errors from Figure \ref{fig:timeErr}. Both systems amplify the defect transiently and then contract it, demonstrating the mixed regime.}}
    \label{fig:measured_propagator_darcy_rbc}
\end{figure}

\begin{wraptable}[14]{r}{0.35\textwidth}
\vspace{-10pt}
\centering
\caption{\textcolor{black}{\textbf{Fitted $\hat\rho$ (Corollary~\ref{corr:regime5Main}) for
Figure \ref{fig:measured_propagator_darcy_rbc}.}}}
\label{tab:propagatorFitsMain}
\footnotesize
\setlength{\tabcolsep}{3.5pt}
\renewcommand{\arraystretch}{1.1}
\begin{tabular}{@{}llcc@{}}
\toprule
& & \multicolumn{2}{c}{$\hat\rho$ (per rollout)} \\
\cmidrule(lr){3-4}
System & $r_0$ & $r \le 220$ & $r > 220$ \\
\midrule
\multirow{3}{*}{\shortstack[l]{Darcy\\($W\!=\!10$)}}
& 5   & \multicolumn{2}{c}{0.993} \\
& 54  & \multicolumn{2}{c}{0.992} \\
& 144 & \multicolumn{2}{c}{1.009} \\
\midrule
\multirow{3}{*}{\shortstack[l]{Rayleigh--\\B\'enard\\($W\!=\!55$)}}
& 5   & 1.011 & 0.997 \\
& 54  & 1.013 & 0.998 \\
& 144 & 1.020 & 1.003 \\
\bottomrule
\end{tabular}
\vspace{-10pt}
\end{wraptable}
{
Figure \ref{fig:measured_propagator_darcy_rbc} shows the normalized response for three injection rollouts. For Darcy, the defect is amplified while the finger-like plume develops and peaks near $r \approx 65$, where the $q$ and $c$ errors also peak (Figure \ref{fig:timeErr}). It then contracts and ends at $7$-$21\%$ of its starting value for injections at $r_0 \leq 54$. For Rayleigh-B\'enard, the defect is amplified as the convection develops and then contracts after $r \approx 220$. As such, both systems are in the mixed regime of Corollary \ref{corr:regime5Main}. While the overlain relative $\ell_2$ errors in Figure \ref{fig:measured_propagator_darcy_rbc} require the true coupled solutions, the perturbation responses $c_{r_0}(\ell)/c_{r_0}(W-1)$ do not and tend to follow the trends of these relative $\ell_2$ errors. Table \ref{tab:propagatorFitsMain} confirms the trends seen in Figure \ref{fig:measured_propagator_darcy_rbc}. Darcy contracts at $\hat{\rho} \approx 0.992$-$0.993$ per rollout for injections at $r_0 \leq 54$. Rayleigh-B\'enard grows at $\hat{\rho} \approx 1.01-1.02$ until $r \approx 220$ and then contracts at $\hat\rho \approx 0.997$-$0.998$. The last injection ($r_0 = 144$) remains near neutral in both systems over its shorter remaining horizon. The accumulated
un-normalized amplification $\Sigma c$ for Rayleigh-B\'enard is also about ten times smaller than that for
Darcy (Appendix \ref{app:empTheory}).\par}


\section{Conclusions and Limitations}

ChronoSync is an inference-time method for recovering long-horizon coupled PDE dynamics from independently trained conditional field diffusion models. Across four increasingly challenging systems, it recovers about 90\% of the conditional to joint oracle gap on average. A limitation is inference cost. Each field model is evaluated repeatedly throughout the Heun reverse process, with optional bootstrap refinements. \textcolor{black}{We found that reducing the Heun steps from 32 to just 5 did not substantially affect the accuracy and reduced the inference cost by 7 times (see Appendix \ref{app:inference_cost}).} Alternatively, One-step generative forecasting \citep{yang2026arone} and recursive composition of learned flow maps \citep{huang2026recfm} offer promising routes to reducing this cost. \textcolor{black}{Future work should also study systems with more coupled fields and settings where the available conditional data are very weakly informative or even mutually incompatible.}



\newpage 

\section*{Acknowledgments}

This work is supported through the INL Laboratory Directed Research \& Development (LDRD) Program under DOE Idaho Operations Office Contract DE-AC07-05ID14517 with Somayajulu L. N. Dhulipala as the project lead. This research made use of Idaho National Laboratory Computing Facility's systems located at the Collaborative Computing Center and supported by the U.S. Department of Energy, Office of Nuclear Energy Nuclear Science User Facilities program under Contract No. DE-AC07-05ID14517. This research also used resources of the Argonne Leadership Computing Facility (ALCF), which is a U.S. Department of Energy Office of Science User Facility operated under contract DE-AC02-06CH11357.

\bibliography{iclr2027_conference}
\bibliographystyle{iclr2027_conference}

\newpage
\clearpage
\appendix

\startcontents[appendix]

\section*{Appendix Contents}

\printcontents[appendix]{}{1}{
    \setcounter{tocdepth}{2}
}

\clearpage

\section{Traditional ERDM Training and Inference}\label{app:erdm}

Conditional ERDMs model the conditional probability density $p^W_{\theta^k}(\mathbf{y}^k_n|\mathbf{y}^{\neg k}_n,\mathbf{s})$ by learning a denoiser network $\mathcal{D}^W_{\theta^k}\left(\bar{\mathbf{x}}^k_n|\mathbf{y}^{\neg k}_n,\mathbf{s}; \bar{\pmb{\sigma}}^W(\tau)\right)$, where $\bar{\pmb{\sigma}}^W(\tau):=(\bar{\sigma}_1(\tau),\dots,\bar{\sigma}_W(\tau))$ and $\bar{\mathbf{x}}^k_n \sim \mathcal{N}\left(\mathbf{y}^k_n,\textrm{diag}(\bar{\sigma}^2_1(\tau)\mathbf{I}_d,\dots,\bar{\sigma}^2_W(\tau)\mathbf{I}_d)\right)$ \citep{cachay2025elucidated}. Here, $d$ denotes the number of spatial degrees of freedom in a single frame of field $k$, and $\mathbf{I}_d$ is the corresponding identity matrix. The sigma component $\bar{\sigma}_w(\tau)=(\sigma_{\textrm{max}}^{1/\rho}+\tau_w(\sigma_{\textrm{min}}^{1/\rho}-\sigma_{\textrm{max}}^{1/\rho}))^{\rho}$, where $\tau_w=1-\frac{w-\tau}{W}$. The denoiser network $\mathcal{D}^W_{\theta^k}\left(\bar{\mathbf{x}}^k_n|\mathbf{y}^{\neg k}_n,\mathbf{s}; \bar{\pmb{\sigma}}^W(\tau)\right)$ is comprised of a raw neural network $F_{\theta^k}$ and preconditioning to account for frame-dependent noise levels (see \citet{karras2022elucidated} for more details). The denoiser network is trained to predict the clean window $\mathbf{y}^k_n$ from the noisy version $\bar{\mathbf{x}}^k_n$ conditioned on the other fields $\mathbf{y}^{\neg k}_n$ and $\mathbf{s}$. During training, $\tau \sim \mathbb{U}[0,1)$ is randomized so the model sees the full diffusion time horizon. 

ERDM weights the loss function with a frame-dependent $\lambda(\bar{\sigma}_w)$ so that the network sees targets with a unit variance. Moreover, considering that ERDM always covers the full noise range, \cite{cachay2025elucidated} propose another weighting factor $f(\bar{\sigma}_w; P_{\textrm{mean}},P_{\textrm{std}})$ derived from the log-normal noise level weighting used in EDM so that the training up-weights the most informative frames; $P_{\textrm{mean}}$ and $P_{\textrm{std}}$ are the mean and standard deviation of this distribution. Let $\mathbf{c}^k_n := (\mathbf{y}^{\neg k}_n, \mathbf{s})$ denote the conditioning fields, and
$\omega(\bar\sigma_w(\tau)) := \lambda(\bar\sigma_w(\tau))\, f(\bar\sigma_w(\tau); P_{\textrm{mean}}, P_{\textrm{std}})$
the combined per-frame loss weight. Thus, the training loss function is:
\begin{equation}
    \label{eqn:erdm_loss}
    \begin{aligned}
        \min_{\theta^k} \, \mathbb{E}_{
(\mathbf{y}^k_n,\mathbf{c}^k_n)\sim p_{\mathrm{data}},
\,\tau\sim\mathbb{U}[0,1),
\,\bar{\mathbf{x}}^k_n|\mathbf{y}^k_n,\tau
}\, \\
\frac{1}{W}\sum_{w=1}^{W} \omega\big(\bar\sigma_w(\tau)\big) \, \Big\| \big[\mathcal{D}^W_{\theta^k}(\bar{\mathbf{x}}^k_n|\mathbf{c}^k_n; \bar{\pmb{\sigma}}^W(\tau))\big]_w - \big[\mathbf{y}^k_n\big]_w \Big\|^2_2\\
    \end{aligned}
\end{equation}
where 
$[\cdot]_w$ denotes the $w$-th frame slice.

The frame-wise noise schedule enables rolling inference because \(\bar{\sigma}_{w+1}(1)=\bar{\sigma}_w(0)\). Consequently, after the first frame becomes approximately clean and is committed, the remaining \(W-1\) frames can be shifted forward while preserving their appropriate noise levels, and only the newly appended final frame must be initialized from noise. Algorithm \ref{alg:erdmFull} summarizes the conventional inference for a single trained conditional ERDM.
\begin{algorithm}[H]
\caption{ERDM inference with Heun predictor-corrector scheme (deterministic Heun with $S_{\mathrm{churn}}=0$)}
\label{alg:erdmFull}
\begin{algorithmic}[1]
\Require initial noisy window $\bar{\mathbf{x}}^k_0$, trained denoiser $\mathcal{D}^W_{\theta_k}$, noise schedule $\bar{\pmb{\sigma}}^W(\cdot)$,
conditioning trajectory $\mathbf{y}^{\neg k}$, static conditioning $\mathbf{s}$,
window $W$, $n_{\mathrm{cln}}=1$, denoising steps $S$, rollouts $R$
\State $\Delta\tau \gets 1/S$, \quad $\widehat{\mathbf{y}}^k \gets \emptyset$
\For{$r=0,\dots,R-1$}
    \State $n_r\gets r$, \quad
    $\mathbf{c}^k_r\gets
    (\mathbf{y}^{\neg k}_{n_r+1:n_r+W},\mathbf{s})$
    \For{$i=0,\dots,S-1$}
        \State $\tau_i\gets i/S$, \quad
        $\tau_{i+1}\gets(i+1)/S$
        \State $\pmb{\sigma}_i\gets\bar{\pmb{\sigma}}^W(\tau_i)$,
        \quad
        $\pmb{\sigma}_{i+1}\gets\bar{\pmb{\sigma}}^W(\tau_{i+1})$
        \State $\dot{\pmb{\sigma}}_i\gets
        \partial_\tau\bar{\pmb{\sigma}}^W(\tau_i)$
        \State $\hat{\mathbf{y}}\gets
        \mathcal{D}^W_{\theta_k}
        (\bar{\mathbf{x}}^k_r\mid\mathbf{c}^k_r;\pmb{\sigma}_i)$
        \State $\mathbf{d}\gets
        \dot{\pmb{\sigma}}_i\odot
        (\bar{\mathbf{x}}^k_r-\hat{\mathbf{y}})/\pmb{\sigma}_i$
        \State $\bar{\mathbf{z}}\gets
        \bar{\mathbf{x}}^k_r+\Delta\tau\,\mathbf{d}$
        \If{$\tau_{i+1}<1$}
            \State $\hat{\mathbf{y}}'\gets
            \mathcal{D}^W_{\theta_k}
            (\bar{\mathbf{z}}\mid\mathbf{c}^k_r;\pmb{\sigma}_{i+1})$
            \State $\dot{\pmb{\sigma}}_{i+1}\gets
            \partial_\tau\bar{\pmb{\sigma}}^W(\tau_{i+1})$
            \State $\mathbf{d}'\gets
            \dot{\pmb{\sigma}}_{i+1}\odot
            (\bar{\mathbf{z}}-\hat{\mathbf{y}}')/
            \pmb{\sigma}_{i+1}$
            \State $\bar{\mathbf{x}}^k_r\gets
            \bar{\mathbf{x}}^k_r+
            \tfrac{\Delta\tau}{2}(\mathbf{d}+\mathbf{d}')$
        \Else
            \State $\bar{\mathbf{x}}^k_r\gets\bar{\mathbf{z}}$
        \EndIf
    \EndFor
    \State $\hat{\mathbf{y}}^k_{n_r+1}
    \gets[\bar{\mathbf{x}}^k_r]_1$ \Comment{commit first frame}
    \State Append $\hat{\mathbf{y}}^k_{n_r+1}$ to
    $\widehat{\mathbf{y}}^k$
    \If{$r<R-1$}
        \State $\boldsymbol{\xi}_r
        \sim\mathcal{N}
        (0,\bar{\sigma}_W^2(0)\mathbf{I}_d)$
        \State $\bar{\mathbf{x}}^k_{r+1}
        \gets
        \big([\bar{\mathbf{x}}^k_r]_{2:W},
        \boldsymbol{\xi}_r\big)$
    \EndIf
\EndFor
\State \Return $\widehat{\mathbf{y}}^k$
\end{algorithmic}
\end{algorithm}

\section{ChronoSync Algorithm}



\textcolor{black}{Algorithm \ref{alg:chronosync_heunApp} summarizes the resulting ChronoSync Heun loop. At diffusion
step $i$, each conditional model denoises its noisy window $\bar{\mathbf{x}}^k_n$. In the
\textsc{fresh} synchronization mode, field $k$ is conditioned on the unrelaxed estimates
$\mathbf{y}^{\neg k,\mathrm{new}}$, so the predictor-corrector estimate of each field is
immediately available to the subsequent field models in the ordered sweep $k=1,\dots,K$. In the
\textsc{stale} mode, all fields are conditioned on the estimates
$\tilde{\mathbf{y}}^{\neg k,\mathrm{old}}_n$ available at the beginning of step $i$, so their
new estimates enter the conditioning only at step $i+1$. In both modes, the relaxation
$\tilde{\mathbf{y}}^k_n \leftarrow \kappa\,\mathbf{y}^{k,\mathrm{new}}_n
+(1-\kappa)\tilde{\mathbf{y}}^{k,\mathrm{old}}_n$ is applied once after the sweep. With
$\kappa=1$, \textsc{fresh} is exactly the sequential Lie-Trotter composition.}

Across PDE time, Algorithm~\ref{alg:chronosync_heunApp} is applied for $R$ rolling-window rollouts. After completing rollout $r$, the window is
shifted forward by one PDE time frame and its first newly generated frame
is committed to the coupled trajectory. When entering rollout $r+1$, the
cross-field conditioning window therefore contains $W-1$ available frames
from the current coupled trajectory. ChronoSync pads this missing frame independently for each field
$k$ by repeating the $W-1$ frame. The target windows are shifted in the same manner, except that their newly exposed terminal frame is initialized at the corresponding ERDM noise level and subsequently denoised through the coupled Heun loop. Consequently, synchronization is performed repeatedly both along diffusion
time within each rollout and along PDE time as the window advances. Algorithm \ref{alg:chronosync_rolling} presents the rolling composition loop of ChronoSync.

\begin{algorithm}[H]
\caption{\textsc{ChronoSyncHeun} loop}
\label{alg:chronosync_heunApp}
\begin{algorithmic}[1]
\Require noisy windows $\{\bar{\mathbf{x}}^k_n\}_{k=1}^K$,
cross-field estimates $\{\tilde{\mathbf{y}}^k_n\}_{k=1}^K$,
static conditioning $\mathbf{s}$,
$n_{\mathrm{cln}}=1$, steps $S$,
relaxation $\kappa\in[0,1]$,
mode $m\in\{\textsc{stale},\textsc{fresh}\}$
\State $\Delta\tau \gets 1/S$

\For{$i=0,\dots,S-1$}
    \State $\tau_i\gets i/S$, \quad
    $\tau_{i+1}\gets(i+1)/S$
    \State $\pmb{\sigma}_i\gets\bar{\pmb{\sigma}}^W(\tau_i)$,
    \quad
    $\pmb{\sigma}_{i+1}\gets\bar{\pmb{\sigma}}^W(\tau_{i+1})$
    \State $\dot{\pmb{\sigma}}_i\gets
    \partial_\tau\bar{\pmb{\sigma}}^W(\tau_i)$
    \State \textcolor{black}{$\tilde{\mathbf{y}}_n^{k,\mathrm{old}} \gets \tilde{\mathbf{y}}_n^{k}, \quad
        \mathbf{y}^{k,\mathrm{new}} \gets \tilde{\mathbf{y}}_n^{k} \quad \forall k$}

    \For{$k=1,\dots,K$}

    \If{$m=\textsc{fresh}$}
        \State \textcolor{black}{$\mathbf{c}_n^{k} \gets (\mathbf{y}^{\neg k,\mathrm{new}}, \mathbf{s})$ }
    \Else
        \State $\mathbf{c}^k_n
        \gets(\tilde{\mathbf{y}}^{\neg k,\mathrm{old}}_n,\mathbf{s})$
    \EndIf

    \State $\hat{\mathbf{y}}^k\gets
    \mathcal{D}^W_{\theta^k}
    \left(
    \bar{\mathbf{x}}^k_n
    \mid\mathbf{c}^k_n;
    \pmb{\sigma}_i
    \right)$
    \State $\mathbf{d}^k\gets
    \dot{\pmb{\sigma}}_i\odot
    (\bar{\mathbf{x}}^k_n-\hat{\mathbf{y}}^k)/
    \pmb{\sigma}_i$
    \State $\bar{\mathbf{z}}^k\gets
    \bar{\mathbf{x}}^k_n+\Delta\tau\,\mathbf{d}^k$

    \If{$\tau_{i+1}<1$}
        \State $\dot{\pmb{\sigma}}_{i+1}\gets
        \partial_\tau\bar{\pmb{\sigma}}^W(\tau_{i+1})$
        \State $\hat{\mathbf{y}}^{\prime k}\gets
        \mathcal{D}^W_{\theta^k}
        \left(
        \bar{\mathbf{z}}^k
        \mid\mathbf{c}^k_n;
        \pmb{\sigma}_{i+1}
        \right)$
        \State $\mathbf{d}^{\prime k}\gets
        \dot{\pmb{\sigma}}_{i+1}\odot
        (\bar{\mathbf{z}}^k-\hat{\mathbf{y}}^{\prime k})/
        \pmb{\sigma}_{i+1}$
        \State $\bar{\mathbf{x}}^k_n\gets
        \bar{\mathbf{x}}^k_n+
        \tfrac{\Delta\tau}{2}
        (\mathbf{d}^k+\mathbf{d}^{\prime k})$
        \State $\mathbf{y}^{k,\mathrm{new}}\gets
        \hat{\mathbf{y}}^{\prime k}$
    \Else
        \State $\bar{\mathbf{x}}^k_n\gets\bar{\mathbf{z}}^k$
        \State $\mathbf{y}^{k,\mathrm{new}}\gets
        \hat{\mathbf{y}}^k$
    \EndIf

\EndFor

    \State \textcolor{black}{$\tilde{\mathbf{y}}^k_n\gets
    \kappa\,\mathbf{y}^{k,\mathrm{new}}
    +(1-\kappa)\tilde{\mathbf{y}}^{k,\mathrm{old}}_n
    \quad\forall k$}

    \State $[\bar{\mathbf{x}}^k_n]_{1:n_{\mathrm{cln}}}
    \gets[\mathbf{y}^k_n]_{1:n_{\mathrm{cln}}}
    \quad\forall k$
\EndFor
\State \Return
$\{\bar{\mathbf{x}}^k_n\}_{k=1}^K,
 \{\tilde{\mathbf{y}}^k_n\}_{k=1}^K$
\end{algorithmic}
\end{algorithm}

ChronoSync optionally performs $n_{\mathrm{boot}}^{\mathrm{roll}}$ additional bootstrap refinements before committing the newly generated frame of each rollout. After the first coupled reverse process, the current denoised
windows are treated as updated cross-field estimates, re-noised according
to the initial rolling-window noise schedule while preserving the clean
prefix, and passed again through the ChronoSync Heun loop. Each bootstrap
therefore re-solves the same PDE time window using the most recently
synchronized coupled estimate as its prescribed state. After
$n_{\mathrm{boot}}^{\mathrm{roll}}$ such refinements, the resulting window
is written back to the rolling trajectory and the algorithm proceeds to
rollout $r+1$.

\begin{algorithm}[H]
\caption{ChronoSync rolling composition}
\label{alg:chronosync_rolling}
\begin{algorithmic}[1]
\Require initialized rolling windows
$\{\bar{\mathbf{x}}^k_0\}_{k=1}^K$,
initialized coupled trajectory buffers
$\{\mathbf{Y}^k\}_{k=1}^K$ with $W$ valid frames,
static conditioning $\mathbf{s}$,
window length $W$,
$n_{\mathrm{cln}}=1$,
Heun steps $S$,
rollouts $R$,
rolling bootstraps $n_{\mathrm{boot}}^{\mathrm{roll}}$,
relaxation $\kappa\in[0,1]$,
mode $m\in\{\textsc{stale},\textsc{fresh}\}$ 


\State $N_{\mathrm{valid}}\gets W$
\State $\mathbf{x}^k_{\mathrm{win}}\gets
\bar{\mathbf{x}}^k_0\quad\forall k$
\State initialize output trajectories
$\{\hat{\mathbf{Y}}^k\}_{k=1}^K$
with the provided $n_{\mathrm{cln}}$ frames

\For{$r=1,\dots,R$}

    \Statex \hspace{1em}\textit{// Construct cross-field windows from the current coupled trajectory}
    \For{$k=1,\dots,K$}
        \State
        $[\tilde{\mathbf{y}}^k_r]_{1:W-1}
        \gets$ latest $W-1$ valid frames of $\mathbf{Y}^k$
        \State
        $[\tilde{\mathbf{y}}^k_r]_{W}
        \gets
        [\tilde{\mathbf{y}}^k_r]_{W-1}$
        \Comment{pad missing terminal frame}
    \EndFor


    \Statex \hspace{1em}\textit{// Shift the target windows by one PDE time frame}
\For{$k=1,\dots,K$}
    \State
    $[\bar{\mathbf{x}}^k_r]_{1:W-1}
    \gets
    [\mathbf{x}^k_{\mathrm{win}}]_{2:W}$
    \State
    $[\bar{\mathbf{x}}^k_r]_{W}
    \gets
    [\bar{\pmb{\sigma}}^W(0)]_{W}
    \odot\boldsymbol{\epsilon}^k_r$,
    \quad
    $\boldsymbol{\epsilon}^k_r\sim\mathcal{N}(0,I)$
\EndFor

    \Statex \hspace{1em}\textit{// Coupled reverse process}
    \State
    $\big(
    \{\mathbf{x}^k_{\mathrm{win}}\}_{k=1}^K,
    \{\tilde{\mathbf{y}}^k_r\}_{k=1}^K
    \big)
    \gets
    \textsc{ChronoSyncHeun}
    \left(
    \{\bar{\mathbf{x}}^k_r\}_{k=1}^K,
    \{\tilde{\mathbf{y}}^k_r\}_{k=1}^K,
    \mathbf{s},
    n_{\mathrm{cln}},
    S,\kappa,m
    \right)$ from Algorithm \ref{alg:chronosync_heunApp}
    \Statex \hspace{1em}\textit{// Optional rolling bootstrap refinement}
    \For{$b=1,\dots,n_{\mathrm{boot}}^{\mathrm{roll}}$}

        \For{$k=1,\dots,K$}
            \State
            $\bar{\mathbf{x}}^{k,(b)}_r
            \gets
            \tilde{\mathbf{y}}^k_r
            +
            \bar{\pmb{\sigma}}^W(0)
            \odot
            \boldsymbol{\epsilon}^{k,(b)}_r$,
            \quad
            $\boldsymbol{\epsilon}^{k,(b)}_r
            \sim\mathcal{N}(0,I)$
            \State
            $[\bar{\mathbf{x}}^{k,(b)}_r]_{1:n_{\mathrm{cln}}}
            \gets
            [\mathbf{x}^k_{\mathrm{win}}]_{1:n_{\mathrm{cln}}}$
        \EndFor

        \State
        $\big(
        \{\mathbf{x}^k_{\mathrm{win}}\}_{k=1}^K,
        \{\tilde{\mathbf{y}}^k_r\}_{k=1}^K
        \big)
        \gets
        \textsc{ChronoSyncHeun}
        \left(
        \{\bar{\mathbf{x}}^{k,(b)}_r\}_{k=1}^K,
        \{\tilde{\mathbf{y}}^k_r\}_{k=1}^K,
        \mathbf{s},
        n_{\mathrm{cln}},
        S,\kappa,m
        \right)$ from Algorithm \ref{alg:chronosync_heunApp}
    \EndFor

    \Statex \hspace{1em}\textit{// Commit one PDE time frame and update the rolling buffers}
\For{$k=1,\dots,K$}

    \State
$\mathbf{y}^{k,\mathrm{new}}_r
\gets
[\mathbf{x}^k_{\mathrm{win}}]_{n_{\mathrm{cln}}}$
\Comment{single committed PDE time frame}
\State
append $\mathbf{y}^{k,\mathrm{new}}_r$ to $\hat{\mathbf{Y}}^k$

    \State
    $[\tilde{\mathbf{y}}^k_r]_{1:n_{\mathrm{cln}}}
    \gets
    [\mathbf{x}^k_{\mathrm{win}}]_{1:n_{\mathrm{cln}}}$

    \State
    $[\mathbf{Y}^k]_{N_{\mathrm{valid}}-W+2:N_{\mathrm{valid}}+1}
    \gets
    [\tilde{\mathbf{y}}^k_r]_{1:W}$
\EndFor





    \State $N_{\mathrm{valid}}\gets N_{\mathrm{valid}}+1$
\EndFor

\State \Return
$\{\hat{\mathbf{Y}}^k\}_{k=1}^K$
\end{algorithmic}
\end{algorithm}

\section{ChronoSync Error Analysis}\label{app:CSError}

\subsection{Lie-Trotter operator splitting scheme for nonlinear ODEs}

\subsubsection{Autonomous systems}\label{sec:lt_a}
Let $\Omega \in \mathbb{R}^d$ and $\mathcal{F}:\Omega \rightarrow \mathbb{R}^d$, $\mathcal{G}:\Omega \rightarrow \mathbb{R}^d$ be smooth nonlinear vector fields. We consider the following autonomous system of nonlinear ODEs
\begin{equation}\label{eqn:lt1}
    \partial_tX=\mathcal{F}(X)+\mathcal{G}(X),
\end{equation}
on some time interval $t \in [0,T]$, with $X(0) = X_0$. The solution can be defined in terms of the flow map $\Phi_{\mathcal{F}+\mathcal{G}}^t$ with $\Phi_{\mathcal{F}+\mathcal{G}}^t(X_0) = X(t;X_0)$. We remark that the flow map satisfies $\Phi_{\mathcal{F}+\mathcal{G}}^{t+s} = \Phi_{\mathcal{F}+\mathcal{G}}^{t} \circ \Phi_{\mathcal{F}+\mathcal{G}}^{s}$.

Motivated by the fact that the flow $\Phi_{\mathcal{F}+\mathcal{G}}^{t}$ may be challenging to compute directly, we split the vector field and consider the two subproblems
\begin{equation}\label{eqn:lt2}
    \partial_tV=\mathcal{F}(V) \quad \text{and} \quad \partial_tW=\mathcal{G}(W),
\end{equation}
which may be substantially easier to solve for. We denote the flow maps associated with the subproblems \eqref{eqn:lt2} by $\Phi_{\mathcal{F}}^{t}$ and $\Phi_{\mathcal{G}}^{t}$.

To approximate the solution at final time $T$, we subdivide $[0,T]$ into smaller $N$ intervals of length $h$ with $t_n = nh$ for $1\leq n \leq N$. For the development in the present Section \ref{sec:lt_a} and the next Section \ref{sec:lt_na}, we introduce the notation $X_n = X(t_n)$. Thus, the exact one-step update by the flow map associated with is given by
\begin{equation}
    \label{eqn:lt3}
X_{n+1}=\Phi_{\mathcal{F}+\mathcal{G}}^{h}(X_n).
\end{equation}
We approximate the solution by using the split form described by the subproblems in \eqref{eqn:lt2} and evaluate 
\begin{equation}
    \label{eqn:lt4}
X^{LT}_{n+1}=\Phi^h_{\mathcal{F}} \circ \Phi^h_\mathcal{G}(X^{LT}_n),
\end{equation}
which is known as the Lie-Trotter scheme \citep{blanes2024splitting,gao2026gencp}, with $X^{LT}_n$ denoting the approximation to $X_n$. This scheme results in a splitting error which is locally second-order

\begin{equation}
    \label{eqn:lt5}
    \left\|\Phi^h_{\mathcal{F}+\mathcal{G}}(X_n) -\Phi^h_\mathcal{F} \circ \Phi^h_\mathcal{G}(X_n) \right\|=\left\|\frac{h^2}{2}[\mathcal{F},\mathcal{G}](X_n)+\mathcal{O}(h^3)\right\|,
\end{equation}

where $[\mathcal{F},\mathcal{G}](X) = \nabla_X \mathcal{G}(X) \mathcal{F}(X) -  \nabla_X \mathcal{F}(X) \mathcal{G}(X)$ is the Lie bracket capturing the non commutativity of the flow maps. In particular, if the flow maps commute, i.e., 
\begin{equation}
    \label{eqn:lt6}
    \Phi^t_\mathcal{F} \circ \Phi^s_\mathcal{G} = \Phi^s_\mathcal{G} \circ \Phi^t_\mathcal{F},
\end{equation}
then, under sufficient smoothness assumptions, the Lie bracket vanishes $\left([\mathcal{F},\mathcal{G}](X)=0\right)$, which in turn guarantees that $\Phi^t_{\mathcal{F}+\mathcal{G}} = \Phi^t_\mathcal{F} \circ \Phi^t_\mathcal{G}$.

\subsubsection{Heun-based Lie-Trotter splitting for non-autonomous systems}\label{sec:lt_na}
Let us consider the non-autonomous system
\begin{equation}\label{eqn:lt7}
    \partial_tX= \mathcal{F}(X,t)+\mathcal{G}(X,t),
\end{equation}
on the time interval $t \in [0,T]$, with $X(0) = X_0$. The nonlinear vector fields are defined as $\mathcal{F}:\Omega \times [0,T] \rightarrow \mathbb{R}^d$, $\mathcal{G}:\Omega \times [0,T] \rightarrow \mathbb{R}^d$ be smooth nonlinear vector fields. The solution can be defined in terms of the evolution map $\Phi_{\mathcal{F}+\mathcal{G}}^{t,s}$ where $\Phi_{\mathcal{F}+\mathcal{G}}^{t,s}(\tilde{X}) = X(t;s,\tilde{X})$, which is the solution at time $t$ given the state $\tilde{X}$ at time $s$. For an autonomous system, the solution operator defines a one-parameter family of flow maps $\{\Phi_{\mathcal{F}+\mathcal{G}}^t\}_t$. For a non-autonomous system, the explicit dependence on time requires a two-parameter family of evolution maps \(\{\Phi_{\mathcal{F}+\mathcal{G}}^{t,s}\}_{t,s}\), where \(s\) and \(t\) denote the initial and final times, respectively.  We remark that the evolution maps satisfy $\Phi_{\mathcal{F}+\mathcal{G}}^{s,s} = I$ and $\Phi_{\mathcal{F}+\mathcal{G}}^{t,s} = \Phi_{\mathcal{F}+\mathcal{G}}^{t,r} \circ \Phi_{\mathcal{F}+\mathcal{G}}^{r,s}$. We also define the subproblems after splitting the operator
\begin{equation}\label{eqn:lt8}
    \partial_tV=\mathcal{F}(V,t) \quad \text{and} \quad \partial_tW=\mathcal{G}(W,t),
\end{equation}
with their evolution maps denoted by $\Phi_{\mathcal{F}}^{t,s}$ and $\Phi_{\mathcal{G}}^{t,s}$.

We consider a non-uniform partition $0=t_0 < t_1 < \cdots < t_S = T$ of $[0,T]$ with the step sizes $h_n = t_{n+1} - t_n$. The exact one-step update by the flow map associated with \eqref{eqn:lt7} is given by 
\begin{equation}
    \label{eqn:lt9}
X_{n+1}=\Phi_{\mathcal{F}+\mathcal{G}}^{t_{n+1},t_n}(X_n).
\end{equation}

We consider a Heun-based Lie-Trotter splitting scheme to approximate the solution of \eqref{eqn:lt7}. Let us define the numerical approximation $X^{LT}_n \approx X_n$, with $X^{LT}_0 = X_0$. Then, the one-step update by the Lie-Trotter scheme is
\begin{equation}
    \label{eqn:lt10}
X^{LT}_{n+1}=H^{t_{n+1},t_n}_{\mathcal{F}} \circ H^{t_{n+1},t_n}_\mathcal{G}(X^{LT}_n)
\end{equation}
where $H^{t_{n+1},t_n}_\mathcal{F}$ and $H^{t_{n+1},t_n}_\mathcal{G}$ are the Heun update operators associated with the non-autonomous subproblems \eqref{eqn:lt8}, over the interval $[t_n,t_{n+1}]$. More precisely, starting from state $X_n^{LT}$ at time $t_n$, we first apply Heun's method to the $\mathcal{G}$-subproblem to obtain an intermediate state
\begin{equation}\label{eqn:lt10a}
    \widehat{W} = H^{t_{n+1},t_n}_\mathcal{G}(X^{LT}_n) = X^{LT}_n + \frac{h_n}{2}\Big(d_1^{\mathcal{G}}(X_n^{LT},t_n) +   d_2^{\mathcal{G}}(X_n^{LT},t_n)\Big) 
\end{equation}
where
\begin{equation}\label{eqn:lt10b}
    d_1^{\mathcal{G}}(W,t_n) = \mathcal{G}(W,t_n), \quad d_2^{\mathcal{G}}(W,t_n) = \mathcal{G}\Big(W + h_n d_1^{\mathcal{G}}(W,t_n),t_{n+1}\Big).
\end{equation}
We then apply Heun's method to the $\mathcal{F}$-subproblem to obtain the required update:
\begin{equation}\label{eqn:lt10c}
    X^{LT}_{n+1} = H^{t_{n+1},t_n}_\mathcal{F}(\widehat{W}) = \widehat{W} + \frac{h_n}{2}\Big(d_1^{\mathcal{F}}(\widehat{W},t_n) + d_2^{\mathcal{F}}(\widehat{W},t_n)\Big) 
\end{equation}
where
\begin{equation}\label{eqn:lt10d}
    d_1^{\mathcal{F}}(V,t_n) = \mathcal{F}(V,t_n), \quad d_2^{\mathcal{F}}(V,t_n) = \mathcal{F}\Big(V + h_n d_1^{\mathcal{F}}(V,t_n),t_{n+1}\Big).
\end{equation}

\textbf{Local truncation error:} Let us estimate the error between the true one-step flow map and the above Lie-Trotter scheme when we propagate the exact state $X_n$ at time $t_n$ to the next time step $t_{n+1}$. We use the notation
\[
\widetilde{X}^{LT}_{n+1} = H^{t_{n+1},t_n}_{\mathcal{F}} \circ H^{t_{n+1},t_n}_\mathcal{G}(X_n)
\]
which we remark is different from \eqref{eqn:lt10}.

Firstly, using Taylor expansion about $t_n$ for the exact state $X_{n+1}$, and the fact that $X_n$ satisfies
\[
\partial_tX(t_n)= \mathcal{F}(X(t_n),t_n)+\mathcal{G}(X(t_n),t_n),
\]
we have
\begin{align}\label{eqn:lt11}
    X_{n+1} =& X_n + h_n(\mathcal{F}(X_n,t_n) + \mathcal{G}(X_n,t_n))+ \frac{h_n^2}{2}\left(\partial_t\mathcal{F}(X_n,t_n) + \partial_t\mathcal{G}(X_n,t_n) \right)\notag \\
    &+ \frac{h_n^2}{2}\left( \nabla_X\mathcal{F}(X_n,t_n)\mathcal{F}(X_n,t_n) +  \nabla_X\mathcal{G}(X_n,t_n)\mathcal{G}(X_n,t_n)\right) \notag \\
    &+ \frac{h_n^2}{2}\left( \nabla_X\mathcal{F}(X_n,t_n)\mathcal{G}(X_n,t_n) +  \nabla_X\mathcal{G}(X_n,t_n) \mathcal{F}(X_n,t_n)\right) + \mathcal{O}(h_n^3).
\end{align}    

Next, starting with the state $X_n$ at $t_n$, we denote intermediate state associated with \eqref{eqn:lt10a} as
\begin{align}\label{eqn:lt12}
    \widetilde{W} = X_n + \frac{h_n}{2}\Big(d_1^{\mathcal{G}}(X_n,t_n) + d_2^{\mathcal{G}}(X_n,t_n)\Big). 
\end{align}
A Taylor expansion about $(X_n,t_n)$ leads to
\begin{align}\label{eqn:lt13}
    d_2^{\mathcal{G}}(X_n,t_n) &= \mathcal{G}\Big(X_n + h_n d_1^{\mathcal{G}}(X_n,t_n),t_{n+1}\Big) \notag \\
    & = \mathcal{G}(X_n,t_n) + h_n \nabla_X \mathcal{G}(X_n,t_n) d_1^{\mathcal{G}}(X_n,t_n) + h_n \partial_t \mathcal{G}(X_n,t_n) + \mathcal{O}(h_n^2) \notag \\
    a& = \mathcal{G}(X_n,t_n) + h_n \nabla_X \mathcal{G}(X_n,t_n) \mathcal{G}(X_n,t_n) + h_n \partial_t \mathcal{G}(X_n,t_n) + \mathcal{O}(h_n^2)
\end{align}
Combining \eqref{eqn:lt10b}, \eqref{eqn:lt12} and \eqref{eqn:lt13} leads to following expression for the intermediate state
\begin{align}\label{eqn:lt14}
    \widetilde{W} = X_n + h_n\mathcal{G}(X_n,t_n) + \frac{h^2_n}{2} \nabla_X \mathcal{G}(X_n,t_n) \mathcal{G}(X_n,t_n) + \frac{h^2_n}{2} \partial_t \mathcal{G}(X_n,t_n) + \mathcal{O}(h_n^3).
\end{align}

Passing this intermediate state as the input to the Heun update associated with the $\mathcal{F}$-subproblem gives
\begin{equation}\label{eqn:lt15}
\widetilde{X}^{LT}_{n+1} = H^{t_{n+1},t_n}_{\mathcal{F}}(\widetilde{W}) = \widetilde{W} + \frac{h_n}{2}\Big(d_1^{\mathcal{F}}(\widetilde{W},t_n) + d_2^{\mathcal{F}}(\widetilde{W},t_n)\Big). 
\end{equation}
Using \eqref{eqn:lt10d}, \eqref{eqn:lt14} and a Taylor expansion about $X_n$, we have
\begin{align}\label{eqn:lt16}
    d_1^{\mathcal{F}}(\widetilde{W},t_n) &= \mathcal{F}\Big(X_n + h_n\mathcal{G}(X_n,t_n) + \mathcal{O}(h_n^2),t_n\Big) \notag \\
    & = \mathcal{F}(X_n,t_n) + h_n \nabla_X \mathcal{F}(X_n,t_n) \mathcal{G}(X_n,t_n) + \mathcal{O}(h_n^2).
\end{align}
Similarly, a Taylor expansion about $(X_n,t_n)$ leads to
\begin{align}\label{eqn:lt17}
    d_2^{\mathcal{F}}(\widetilde{W},t_n) =& \mathcal{F}\Big(\widetilde{W} + h_n d_1^{\mathcal{F}}(\widetilde{W},t_n),t_{n+1}\Big) \notag \\
    =& \mathcal{F}\Big(X_n + h_n\mathcal{G}(X_n,t_n) + h_n\mathcal{F}(X_n,t_n) + \mathcal{O}(h_n^2) ,t_{n+1} \Big) \notag \\
    =& \mathcal{F}(X_n,t_n) + h_n \nabla_X \mathcal{F}(X_n,t_n) \mathcal{F}(X_n,t_n) + h_n \nabla_X \mathcal{F}(X_n,t_n) \mathcal{G}(X_n,t_n)  \notag \\ 
    &  + h_n \partial_t \mathcal{F}(X_n,t_n) + \mathcal{O}(h_n^2).
\end{align}
Combining \eqref{eqn:lt14}, \eqref{eqn:lt15}, \eqref{eqn:lt16} and \eqref{eqn:lt17}, we have the estimate
\begin{align}\label{eqn:lt18}
    \widetilde{X}^{LT}_{n+1} =& X_n + h_n\mathcal{G}(X_n,t_n) + \frac{h^2_n}{2} \nabla_X \mathcal{G}(X_n,t_n) \mathcal{G}(X_n,t_n) + \frac{h^2_n}{2} \partial_t \mathcal{G}(X_n,t_n) + \mathcal{O}(h_n^3) \notag \\
    &+ \frac{h_n}{2}\Big( \mathcal{F}(X_n,t_n) + h_n \nabla_X \mathcal{F}(X_n,t_n) \mathcal{G}(X_n,t_n) + \mathcal{O}(h_n^2 \Big)\notag \\
    &+ \frac{h_n}{2}\Big( \mathcal{F}(X_n,t_n) + h_n \nabla_X \mathcal{F}(X_n,t_n) \mathcal{F}(X_n,t_n) + h_n \nabla_X \mathcal{F}(X_n,t_n) \mathcal{G}(X_n,t_n)  \notag \notag \\ 
    &  + h_n \partial_t \mathcal{F}(X_n,t_n) + \mathcal{O}(h_n^2) \big)\notag \\
    =& X_n + h_n\mathcal{F}(X_n,t_n) + h_n\mathcal{G}(X_n,t_n) + \frac{h^2_n}{2} \nabla_X \mathcal{F}(X_n,t_n) \mathcal{F}(X_n,t_n) \notag \\
    &+ \frac{h^2_n}{2} \nabla_X \mathcal{G}(X_n,t_n) \mathcal{G}(X_n,t_n) + h^2_n \nabla_X \mathcal{F}(X_n,t_n) \mathcal{G}(X_n,t_n) \notag \\
    & + \frac{h^2_n}{2} \partial_t \mathcal{F}(X_n,t_n) +\frac{h^2_n}{2} \partial_t \mathcal{G}(X_n,t_n) + \mathcal{O}(h_n^3).
\end{align} 
Thus, using \eqref{eqn:lt11} and \eqref{eqn:lt18}
\begin{equation}\label{eqn:lt19}
    X_{n+1} - \widetilde{X}_{n+1}^{LT}   = \frac{h_n^2}{2} \underbrace{\left(  \nabla_X\mathcal{G}(X_n,t_n) \mathcal{F}(X_n,t_n)-  \nabla_X\mathcal{F}(X_n,t_n)\mathcal{G}(X_n,t_n)\right)}_{\text{Lie Bracket} \ \ [\mathcal{F},\mathcal{G}](X_n,t_n)} + \mathcal{R}_n,
\end{equation}
where $\mathcal{R}_n = \mathcal{O}(h_n^3)$ is the accumulated remainder term from the above analysis. Note that \eqref{eqn:lt19} allows us to recover a local error estimate similar to \eqref{eqn:lt5} for the autonomous system.

Other splitting schemes have also been proposed by first extending the system to higher-dimensional autonomous system \citep{blanes2024splitting}. They also lead to second-order local approximations similar to \eqref{eqn:lt19} but may bring in a dependence on the temporal derivatives of the vector fields in the leading error term.

\textbf{Global error estimate:} We now estimate the accumulated error over $S$ steps of the Heun-type Lie-Trotter scheme. Let us denote the accumulated error at step $n$ as $\mathcal{E}_{n} := X_{n} - X_n^{LT}$. We use the compact notation $H_{LT}^{t_{n+1},t_n}: = H^{t_{n+1},t_n}_{\mathcal{F}} \circ H^{t_{n+1},t_n}_\mathcal{G}$ for the Lie-Trotter one-step updater. Thus, 
\begin{align}\label{eqn:lt20}
    \mathcal{E}_{n+1}  = X_{n+1} - X_{n+1}^{LT} & =  X_{n+1} - \widetilde{X}_{n+1}^{LT} + \widetilde{X}_{n+1}^{LT} - X_{n+1}^{LT} \notag \\
    &= \underbrace{X_{n+1} - \widetilde{X}_{n+1}^{LT}}_{\text{local truncation error}} +  \underbrace{H_{LT}^{t_{n+1},t_n}(X_n) -  H_{LT}^{t_{n+1},t_n}(X_{n}^{LT})}_{\text{error propagation term}}
\end{align}
where the second term characterizes how the error accumulated up to time $t_n$ is propagated by the Lie-Trotter scheme.
Assuming that the vector fields $\mathcal{F}$ and $\mathcal{G}$ are uniformly Lipschitz in the state variable, with respective Lipschitz constants $L_\mathcal{F}$ and $L_\mathcal{G}$, we obtain
\begin{align}\label{eqn:lt21}
    \|H_{LT}^{t_{n+1},t_n}(X) -  H_{LT}^{t_{n+1},t_n}(\widehat{X})\|  \leq e^{Lh_n} \|X -  \widehat{X}\|
\end{align}
where $L = L_\mathcal{F} + L_\mathcal{G}$. Thus, using \eqref{eqn:lt19}
\begin{align}\label{eqn:lt22}
    \|\mathcal{E}_{n+1}\|  &\leq e^{Lh_n} \|X_{n} - X_{n}^{LT}\| +  \frac{h_n^2}{2} \| [\mathcal{F},\mathcal{G}](X_n,t_n)\| + \|\mathcal{R}_n\| \notag \\
    & = e^{Lh_n} \|\mathcal{E}_{n}\| +  \frac{h_n^2}{2} \| [\mathcal{F},\mathcal{G}](X_n,t_n)\| + \|\mathcal{R}_n\|
\end{align}

Since $\mathcal{E}_{0} = 0$, applying \eqref{eqn:lt22} recursively yields the (norm of) global accumulated error at the final time
\begin{align}\label{eqn:lt23}
    \varepsilon = \|\mathcal{E}_{S}\|  &\leq \sum_{k=0}^{S-1} e^{L\sum_{j=k+1}^{S-1}h_j}\left( \frac{h_k^2}{2} \| [\mathcal{F},\mathcal{G}](X_k,t_k)\| + \|\mathcal{R}_k\| \right).
\end{align}

We assume that the remainder terms are uniformly bounded as $\|\mathcal{R}_n\| \leq C h_n^3$ where $C$ is independent of $n$. Furthermore, $\sum_{j=k+1}^{S-1}h_j \leq T$. Setting, $h = \max_k h_k$, we have the final estimate
\begin{align}\label{eqn:lt24}
     \varepsilon  &\leq e^{LT}\sum_{k=0}^{S-1} \left( \frac{h_k^2}{2} \| [\mathcal{F},\mathcal{G}](X_k,t_k)\|  \right) + \mathcal{O}(h^2).
\end{align}

\subsection{Lie-Trotter operator splitting for probability flows in EDMs}

\subsubsection{Probability flow operators} 
Let $f$ and $g$ be two coupled physics variables associated with a time-dependent PDE system. We restrict our discussions to two spatial dimensions and assuming that $f$ and $g$ are scalar-valued variables, but the formulation below can be easily extended to higher dimensional settings. We define a structured spatiotemporal grid 
\[
\mathcal{Q} = \{(x_i,y_j,t_n) \ : \ 1\le i \le N_x, \ 1\le j \le N_y, \ \ 1\le n \le N_t\}.
\]
Let the discrete coupled state vector be given by $X=(X_f , X_g )$ where $X_f, X_g \in \mathbb{R}^{N_x \times N_y \times N_t}$ are the noisy estimates of $f,g$ on $\mathcal{Q}$, respectively. 

For an additive Gaussian perturbation with covariance $C(\tau)$, which depends on the probalility flow time $\tau$, the ODE for the state evolution can be written as 
\begin{equation}
    \label{eqn:edm1}
    \frac{dX}{d\tau}=\mathcal{V}(X,\tau)=\frac{1}{2} \dot{C}(\tau) C(\tau)^{-1} \Big(X-D\left(X;C(\tau)\right)\Big), 
\end{equation}
where $D(.)$ is the denoiser and $\mathcal{V} = (\mathcal{V}_f,\mathcal{V}_g)$ is the coupled probability flow field over the coupled state $X$. For a standard EDM probability flow, the same scalar noise is applied to every component of $X$, i.e., $C(t) = \sigma(\tau)^2I$, with the ODE reducing to
\begin{equation}
    \label{eqn:edm1a}
    \frac{dX}{d\tau}=\frac{\dot{\sigma}(\tau)}{\sigma(\tau)} \Big(X-D(X;\sigma(\tau))\Big). 
\end{equation}
In the specific EDM formulation by \cite{karras2022elucidated}, the authors suggest choosing the noise level as $\sigma(\tau) = \tau$, which further simplifies the ODE to
\begin{equation}
    \label{eqn:edm1cb}
    \frac{dX}{d\sigma}=\frac{X-D(X;\sigma)}{\sigma}.
\end{equation}

Working with the more general form \eqref{eqn:edm1}, we split the vector field as $\mathcal{V}(X,\tau) = \mathcal{F}(X,\tau) + \mathcal{G}(X,\tau)$ where
\begin{equation}\label{eqn:edm2}
    \mathcal{F}(X,\tau) = ( \mathcal{V}_f(X,\tau) , 0 ), \quad \mathcal{G}(X,\tau) = ( 0,  \mathcal{V}_g(X,\tau)).
\end{equation}
We can now approximate the solution using the Heun-type Lie-Trotter scheme developed in Section \ref{sec:lt_na} for non-autonomous systems. We work with a non-uniform $\tau$ discretization associated with $S$ steps of a Heun integrator \citep{karras2022elucidated,cachay2025elucidated}, with the ordering $\tau_{S} < \tau_{S-1} < \cdots <\tau_1<\tau_0$. Note that this typically leads to a non-uniform noise schedule, even for the \cite{karras2022elucidated} model. By setting $h_k = |\tau_{k+1} - \tau_{k}|$ and assuming the fields $\mathcal{F}$ and $\mathcal{G}$ are uniformly Lipschitz in $X$, we can adapt \eqref{eqn:lt24} to 
estimate the total accumulated Lie-Trotter error at the end of step $S$
\begin{equation}\label{eqn:edm4}
     \varepsilon \leq C\sum_{k=0}^{S-1} \left( \frac{h_k^2}{2} \| [\mathcal{F},\mathcal{G}](X_k,\tau_k)\|  \right) + \mathcal{O}(h^2)
\end{equation}
where $X_k$ is the coupled state vector at $\tau_k$, $h = \max_k h_k$, while $C$ is a constant that depends on the Lipschitz constants of the fields and the final time of the ODE.

\subsubsection{Explicit PDE time representation} \label{sec:edm_ex}
For further analysis, we reformulate the probability flow problem so that the PDE time is treated explicitly. Let the state $X$ be expressed as $X=\left(X^{(1)},\cdots,X^{(N_t)}\right)$ where $X^{(n)} = \left(X_f^{(n)},X_g^{(n)}\right)$, and $X_f^{(n)},X_g^{(n)} \in \mathbb{R}^{N_x \times N_y}$ are the noisy estimates of $f,g$, respectively, on the $N_x \times N_y$ spatial grid at the PDE time $t_n$. The EDM model in \eqref{eqn:edm1} can be defined for this $X$, with the flow field split as
\[
\mathcal{V}(X,\tau) = \mathcal{F}(X,\tau) + \mathcal{G}(X,\tau) = \sum_{n=1}^{N_t} \mathcal{F}^{(n)}(X,\tau) + \sum_{m=1}^{N_t} \mathcal{G}^{(m)}(X,\tau),
\]
where $\mathcal{F}^{(n)}$ and $\mathcal{G}^{(m)}$ have block support only on $X_f^{(n)}$ and $X_g^{(m)}$, respectively. In other words, $\mathcal{F}^{(n)}$ is zero outside the $X_f^{(n)}$ block of $X$, while $\mathcal{G}^{(m)}$ is zero outside the $X_g^{(n)}$ block.

The bilinearity of the Lie bracket gives\footnote{Consider the operators $\mathcal{F}$, $\mathcal{G}$, and $\mathcal{H}$. Bilinearity of the Lie bracket implies $[\mathcal{F}+\mathcal{G},\mathcal{H}]=[\mathcal{F},\mathcal{H}]+[\mathcal{G},\mathcal{H}]$ and $[\mathcal{F},\mathcal{G}+\mathcal{H}]=[\mathcal{F},\mathcal{G}]+[\mathcal{F},\mathcal{H}]$.} 
\begin{equation}
    \label{eqn:edm5}
    \begin{aligned}
        \relax[\mathcal{F},\mathcal{G}] &= \Big[\sum_{n=1}^{N_t} \mathcal{F}^{(n)},\sum_{m=1}^{N_t} \mathcal{G}^{(m)} \Big](X,\tau)\\
        &= \sum_{n=1}^{N_t}\Big[ \mathcal{F}^{(n)}, \mathcal{G}^{(n)} \Big](X,\tau)+\sum_{\substack{n,m=1\\n\neq m}}^{N_t}\Big[ \mathcal{F}^{(n)}, \mathcal{G}^{(m)} \Big](X,\tau).
    \end{aligned}
\end{equation}
Using \eqref{eqn:edm5} in \eqref{eqn:edm4} gives us the bound

\begin{equation}
    \label{eqn:edm6}
    \begin{aligned}
         \varepsilon \leq  \underbrace{C\sum_{k=0}^{S-1} \frac{h_k^2}{2} \sum_{n=1}^{N_t} \Big\|[\mathcal{F}^{(n)},\mathcal{G}^{(n)}](X_k,\tau_k)\Big\|}_{\rm{I}a}+ \underbrace{C\sum_{k=0}^{S-1} \frac{h_k^2}{2} \sum_{\substack{n,m=1\\n\neq m}}^{N_t}\Big\|[\mathcal{F}^{(n)},\mathcal{G}^{(m)}](X_k,\tau_k)\Big\|}_{\rm{I}b}+\mathcal{O}(h^2).
    \end{aligned}
\end{equation}

We note that the splitting error can be separated into two components. One arising from the non-commutativity of the operators which is first order, i.e., Ia + Ib. Additionally, the non-commutativity error can be split into same PDE time (or diagonal) and cross PDE time (or non-diagonal) components. The diagonal terms represent the non-commutativeness of the two physics probability flows at the same physical time. The off-diagonal terms represent the non-commutativeness of updating the probability flow of one physics field at PDE time $t_n$ and the change in the probability flow of the other physics field at a different PDE time $t_m$.

\subsection{Operator splitting in ERDMs}
\subsubsection{A single committed PDE time frame}
ERDMs, unlike EDMs, operate over a window of $W$ frames where $W<N_t$. Let $r$ denote the rollout index and $k$ denote the denoising-step index. We write 
\begin{align}
    X_{r,k}= \left(X_{r,k}^{(1)},...,X_{r,k}^{(W)} \right), \quad X_{r,k}^{(n)}= \left([X_f]_{r,k}^{(n)},[X_g]_{r,k}^{(n)} \right) ,
\end{align}
where $[X_f]_{r,k}^{(n)}$ and $[X_g]_{r,k}^{(n)}$ are the noisy estimates of $f$ and $g$, respectively, on the $N_x \times N_y$ spatial grid at the PDE time $t_{r+n}$, and after $k$ denoising steps within rollout $r$. Furthermore, the noise levels are different for each frame of the window
\[
\bm{\sigma}(\tau) = \left(\sigma^{(1)}(\tau),\sigma^{(2)}(\tau), \cdots, \sigma^{(W)}(\tau) \right) , 
\]
with 
\[
C(\tau) = \text{diag}\left((\sigma^{(1)}(\tau))^2 I,(\sigma^{(2)}(\tau))^2I, \cdots, (\sigma^{(W)}(\tau))^2 I\right),
\]
where each block corresponds to one frame $X_{r,k}^{(n)}$. In \citep{cachay2025elucidated}, the authors choose the noise levels such that $\sigma^{(1)}(\tau) < \sigma^{(2)}(\tau) < \cdots < \sigma^{(W)}(\tau)$ to build in higher uncertainty in the prediction of future states.

During rollout $r$, the Heun loop jointly denoises all $W$ frames over $S$ denoising steps. Thus, each window advances from $X_{r,0}$ to $X_{r,S}$. We set $n_{\mathrm{cln}} =1$ throughout this paper and under this setting ERDM commits/accepts the first time frame after a rollout (i.e., one full Heun loop). The remaining time frames, which are partially denoised, will be retained for the next rollout after shifting by $n_{\mathrm{cln}}$ frames. With this setup in place, the windowed state for the next rollout is initialized as
\begin{align}
    X_{r+1,0} = \left(X_{r,S}^{(2)},...,X_{r,S}^{(W)}, X_{r+1,0}^{(W)} \right)
\end{align}
where $X_{r+1,0}^{(W)}$ is a newly initialized noise frame, while
\begin{align}
    X^{(n)}_{r+1,0} =X^{(n+1)}_{r,S} \quad \forall \ n= 1,...,W-1.
\end{align}

Since we are operating only on $W$ frames, we split the probability vector field as
\[
\mathcal{V}(X_{r,k},\tau_k) = \mathcal{F}(X_{r,k},\tau_k) + \mathcal{G}(X_{r,k},\tau_k),
\]
where
\[
\mathcal{F}(X_{r,k},\tau_k) = \sum_{n=1}^W \mathcal{F}^{(n)}(X_{r,k},\tau_k), \quad \mathcal{G}(X_{r,k},\tau_k) = \sum_{m=1}^W \mathcal{G}^{(m)}(X_{r,k},\tau_k).
\]
We introduce the shorthand notation for the Lie brackets
\begin{align}
    [\mathcal{F},\mathcal{G}]_{r,k} := [\mathcal{F},\mathcal{G}]\left(X_{r,k}, \tau_k\right), \quad [\mathcal{F}^{(n)},\mathcal{G}^{(m)}]_{r,k} := [\mathcal{F}^{(n)},\mathcal{G}^{(m)}]\left(X_{r,k}, \tau_k\right).
\end{align}
We denote the accumulated Lie-Trotter perturbation generated over the entire $W$-frame window at rollout $r$ as $\eta_r$. Adapting the discussion in Section \ref{sec:edm_ex}, we can estimate $\eta_r$ as
\begin{align}
    \label{eqn:erdm1}
    \|\eta_r\|& \leq C\sum_{k=0}^{S-1} \frac{h_k^2}{2}\sum_{n=1}^{W}\|[\mathcal{F}^{(n)},\mathcal{G}^{(n)}]_{r,k}\|+C\sum_{k=0}^{S-1}\frac{h_k^2}{2}\sum_{\substack{n,m=1\\n\neq m}}^{W}\|[\mathcal{F}^{(n)},\mathcal{G}^{(m)}]_{r,k}\| + \mathcal{O}(h^2)
\end{align}

\textcolor{black}{where $h=\max_k h_k$.}

\subsubsection{Multiple committed PDE time frames} 
The perturbation committed after rollout $r$ is not the perturbation inherited by the subsequent rollout. After committing the first frame of the window, ERDM shifts the overlapping window forward by one frame. Hence, the perturbation propagated between rollouts must be defined
over the entire $W$-frame rolling state. For brevity, we write $X_r := X_{r,0}$ for the window entering rollout $r$. Let $\delta_r=\left(\delta_r^{(1)},\ldots,\delta_r^{(W)}\right)$ denote the perturbation of the rolling state entering rollout $r$ due to splitting errors accumulated during previous rollouts, with $\delta_r$ having a form similar to $\eta_r$ and satisfying an estimate similar to \eqref{eqn:erdm1}.

At rollout $r$, let $\Psi_r$ denote the differentiable reference (unsplit) denoising map over a completed Heun loop, which advances the entire window from $X_r$ to $\Psi_r(X_r) = X_{r,S}$. This map represents one (nonlinear) ERDM denoising pass over all the frames in this window. To make the analysis tractable, we make a local linearization via a first order Taylor approximation and define the Jacobian $J_r \equiv \nabla_X \Psi_r(X_r)$, where $J_r$ is a $W \times W$ block matrix. Each block is over the entire spatial field. The Jacobian block $J_{r(i,j)}$ measures how perturbations in frame $j$ influence frame $i$. Applying the reference map to the perturbed window gives
\begin{equation}
    \label{eqn:erdm4}
    \Psi_r(X_r+\delta_r) = \Psi_r(X_r) + J_r \delta_r + \mathcal{O}(\|\delta_r\|^2).
\end{equation}
During rollout $r$, ERDM performs Heun integration and introduces operator splitting perturbation $\eta_r$. After rollout $r$ and before shifting, the perturbation is (ignoring higher order terms)
\begin{equation}
    \label{eqn:erdm5}
    \tilde{\delta}_r=J_r \delta_r+\eta_r.
\end{equation}

The first term linearly approximates the inherited accumulated perturbation from the previous rollout into $r$. The second term represents new perturbation from operator splitting. In the inherited perturbation term $J_r \delta_r$, all components of $\delta_r$ contribute. However, after shifting the window in ERDMs, the first component of the perturbation which represents the committed frame from the previous rollout does not propagate to the next rollout. 
To formalize this, we define a window shift operator
\begin{align}
    \mathcal{S}_W\left(z_r^{(1)},z_r^{(2)},\dots,z_r^{(W)}\right) \equiv \left(z_r^{(2)},\dots,z_r^{(W)},0\right),
\end{align} where $z_r^{(j)}$ represents the perturbation at frame position $j$ within rollout $r$. Therefore, the perturbation entering the new rollout is
\begin{equation}
\label{eqn:erdm6}
    \delta_{r+1} = \mathcal{S}_W\left(\tilde{\delta}_r\right).
\end{equation}

We define the sensitivity coefficient $L_r \equiv \|\mathcal{S}_W J_r\|$ which measures the local sensitivity of the shifted rolling state to perturbations inherited/accumulated from the previous rollout. Then, taking the norm of \eqref{eqn:erdm6} and applying a triangle inequality gives
\begin{equation}
\label{eqn:erdm7}
    \|\delta_{r+1}\| \leq L_r \|\delta_{r}\|+\|\mathcal{S}_W \eta_r\|.
\end{equation}

\subsection{Recursive rollout error bound}

We begin by summarizing the necessary assumptions that would allow us to use the mathematical machinery developed in the previous sections.
\begin{assumption}[Smooth vector fields]\label{assm:smooth}
    The probability vector fields $\mathcal{F}$ and $\mathcal{G}$ associated with the operator splitting are uniformly Lipschitz with respect to the state and have sufficient regularity, allowing us to estimate for the ERDM perturbation $\eta_r$ as done in \eqref{eqn:erdm1}.
\end{assumption}
\begin{assumption}[Perfect denoiser]
    We assume the denoiser $D$ used in the probability flow model is learned perfectly. Note that the consequences of relaxing this assumption are discussed in Section \ref{sec:denoiser_error}.
\end{assumption}
\begin{assumption}[Regularity of reference map]
    We assume the reference map $\Psi_r$ for each rollout index $r$ is locally regular (at least twice differentiable) to justify the Taylor series expansion \ref{eqn:erdm4}. Furthermore, noting that the shift operator $\mathcal{S}_W$ is a bounded linear operator, we assume that the sensitivity coefficient $L_r := \|\mathcal{S}_W J_r\|$ is finite for every rollout index $r$.
\end{assumption}
\begin{assumption}[Finite perturbation]
    We assume that the local splitting perturbation $\eta_r$ over the entire window $W$, and the accumulated perturbation $\delta_r$ from the previous rollout, are finite for every rollout index $r$.
\end{assumption}

We now state the various results quantifying the rollout error bounds.

\begin{theorem}[Recursive rollout error bound]
\label{thm:chronosyncError}
Given the one rollout error bound
\[
\|\delta_{r+1}\| \leq L_r \|\delta_{r}\|+\|\mathcal{S}_W \eta_r\|
\]
the perturbation error after $R$ rollouts is bounded by the propagated initial full window perturbation error plus the sum of all splitting perturbations weighted by the sensitivities of subsequent rollouts.
\begin{equation}
    \label{eqn:erdm8}
    \boxed{
    \|\delta_{R+1}\| \leq \left(\prod_{q=1}^{R}L_q\right) \|\delta_1\| + \sum_{r=1}^{R} \left(\prod_{q=r+1}^{R}L_q\right)  \|\mathcal{S}_W\eta_r\|
    }
\end{equation}
\end{theorem}

\begin{proof}
After the first rollout we get
\begin{equation}
    \|\delta_2\| \leq L_1 \|\delta_1\| + \|\mathcal{S}_W \eta_1\|\label{eq:first_rollout},
\end{equation} 
and after a subsequent rollout we get
\begin{equation}
    \|\delta_3\| \leq L_2 \|\delta_2\| + \|\mathcal{S}_W \eta_2\|\label{eq:second_rollout}
\end{equation}
Substituting \eqref{eq:first_rollout} into \eqref{eq:second_rollout} yields
\[
\|\delta_3\| \leq L_1L_2 \|\delta_1\| +L_2\|\mathcal{S}_W \eta_1\| +\|\mathcal{S}_W \eta_2\|.
\]
Repeating this $R$ times, the recursive nature of the operations gives the required result under the convention that an empty product equals 1.
\end{proof}

If the initial window is exactly provided, then,  $\|\delta_1\| \approx 0$ and the recursive rollout error bound in \eqref{eqn:erdm8} can be simplified to
\begin{equation}
    \label{eqn:erdm9}
    \|\delta_{R+1}\| \lesssim  \sum_{r=1}^{R} \left(\prod_{q=r+1}^{R}L_q\right)  \|\mathcal{S}_W\eta_r\|.
\end{equation}
using the estimate $\eta_r$ from \eqref{eqn:erdm1} results in
\begin{equation}
    \label{eqn:erdm100}
    \begin{aligned}
        \|\delta_{R+1}\| \lesssim  
        &\sum_{r=1}^{R} \left(\prod_{q=r+1}^{R}L_q\right)  \|\mathcal{S}_W\| \Bigg(\sum_{k=0}^{S-1} \Big[ \frac{h_k^2}{2} \sum_{j=1}^W \|[\mathcal{F}^{(j)},\mathcal{G}^{(j)}]_{r,k}\| \\&+ \frac{h_k^2}{2} \sum_{\substack{j,m=1 \\ j\neq m}}^W \|[\mathcal{F}^{(j)},\mathcal{G}^{(m)}]_{r,k}\|\Big]+\mathcal{O}(h^2) \Bigg).
    \end{aligned}
\end{equation}

\textcolor{black}{where $h=\max_k h_k$.} The commutator terms quantify the splitting perturbations introduced by the non-commutativity of $\mathcal{F}$ and $\mathcal{G}$ and the sensitivity factors $L_q$ control how these perturbations propagate through subsequent rollouts. Sensitivity factors below one contract perturbations, while factors above one allow perturbations to grow. Thus, small commutators may not guarantee a small error if the products of subsequent sensitivity factors are large.

\subsection{Regime analysis}\label{sec:regimes}

\begin{lemma}[Bounded per-rollout splitting perturbation]
\label{lem:boundedRollout}
Assume that the conditional probability flow fields are sufficiently smooth in a neighborhood of the rolling trajectory and that their aggregate Lie-bracket magnitude satisfies
\begin{equation}
    \label{eqn:lem1}
    \mathcal B_{r,k}
:=
\sum_{j=1}^{W}
\|[F^{(j)},G^{(j)}]_{r,k}\|
+
\sum_{\substack{j,m=1\\j\neq m}}^{W}
\|[F^{(j)},G^{(m)}]_{r,k}\|
\le B
\end{equation}
uniformly over rollouts $r$ and denoising steps $k$. Assume additionally that the local higher-order terms are \textcolor{black}{uniformly} bounded by
$C_3 h_k^3$ and that $\mathcal{S}_W$ is bounded. Then
\begin{equation}
    \label{eqn:lem2}
    \|\mathcal{S}_W\eta_r\|
\le
\|\mathcal{S}_W\|
\left(
\frac{\textcolor{black}{C}~B}{2}h
+
C_3h^2
\right)
=: \epsilon
\end{equation}
where $h=\max_k h_k$ and $C$ depends on the Lipschitz constants of the flow fields.
\end{lemma}
\begin{proof}
Taking norms of the expansion of $\eta_r$ and applying the triangle
inequality gives
\begin{equation}
    \label{eqn:lem3}
    \|S_W\eta_r\|
\le
\|S_W\|
\sum_{k=1}^{S}
\left(
\frac{h_k^2}{2}~\textcolor{black}{C}~\mathcal B_{r,k}
+
C_3h_k^3
\right).
\end{equation}
Using $\mathcal B_{r,k}\le B$ and
$\sum_k h_k=1$ gives
\begin{equation}
    \label{eqn:lem4}
    \sum_k h_k^2\le h,
\qquad
\sum_k h_k^3\le h^2,
\end{equation}
which results in \eqref{eqn:lem2}.
\end{proof}

\begin{remark}[Algorithmic scope]
The above analysis covers the sequential Lie-Trotter sweep at $\kappa = 1$. With
$n_{\mathrm{boot}}^{\mathrm{roll}} = 1$, the rollout map $\Psi_r$ is the composition of two
coupled Heun passes, so the recurrence of Theorem \ref{thm:chronosyncError} applies unchanged, with the per-rollout defect bounded by the sum of the two passes defects (Lemma \ref{lem:boundedRollout}). The relaxation $\kappa<1$ is covered in Appendix \ref{sec:denoiser_error}. Empirically, $\kappa\in\{0.25,0.5,1\}$ do not chnage the errors much on Darcy and Rayleigh-B\'enard systems (Figures \ref{fig:darcy_kappa} and \ref{fig:rbc_kappa}).
\end{remark}

\begin{corollary}[Non-expansive]
\label{corr:regime1}
If in \eqref{eqn:erdm8} $L_r<1~\forall~r$, then the previous splitting errors are not amplified by rolling and 
\begin{equation}
    \label{eqn:erdm10}
    \|\delta_{R+1}\| \leq \|\delta_1\| + \sum_{r=1}^{R} \|\mathcal{S}_W\eta_r\|.
\end{equation}
\end{corollary}
\begin{proof}
    If $L_r<1~\forall~r$, we can then write
    \[
    \prod_{q=r+1}^{R}L_q \leq 1
    \]
    Then, \eqref{eqn:erdm10} directly follows.
\end{proof}
The above does not say the error stays constant because new local errors are still injected each rollout. However, there is no multiplicative explosion.

\begin{corollary}[Non-expansive ($L_r \leq L < 1$) and bounded splitting error]
\label{corr:regime2}
If in \eqref{eqn:erdm8} $L_r \leq L < 1~\forall~r$ and also the splitting error is bounded $\|\mathcal{S}_W \eta_r\| \leq \epsilon~\forall~r$ following Lemma \ref{lem:boundedRollout}, we can then show that
\begin{equation}
    \label{eqn:erdm11}
    \lim_{R \to \infty} \sup \|\delta_R\| \leq \frac{\epsilon}{1-L}
\end{equation}
\end{corollary}
\begin{proof}
    If $L_r \leq L < 1~\forall~r$ and also $\|\mathcal{S}_W \eta_r\| \leq \epsilon~\forall~r$ then from \eqref{eqn:erdm8}
    \[
    \|\delta_{R+1}\| \leq L^R \|\delta_1\| + \epsilon \sum_{j=0}^{R-1} L^j
    \]
    The geometric series reduction of the summation gives ($L\neq 1$)
    \[
    \|\delta_{R+1}\| \leq L^R \|\delta_1\| + \epsilon \frac{1-L^R}{1-L}
    \]
    Taking the limit $R\to\infty$ results in \eqref{eqn:erdm11}.
\end{proof}
The above says if the rolling map is uniformly non-expansive and each rollout introduces a bounded amount of splitting error, then operator splitting perturbations do not grow without bound with rollout horizon.

\begin{corollary}[Neutral and bounded splitting error]
\label{corr:regime3}
If in \eqref{eqn:erdm8} $L_r \approx 1 ~\forall~r$ and also the splitting error is bounded $\|\mathcal{S}_W \eta_r\| \leq \epsilon~\forall~r$ following Lemma \ref{lem:boundedRollout}, we can then show that
\begin{equation}
    \label{eqn:erdm12}
    \|\delta_{R+1}\| \lesssim \|\delta_1\| + R  \epsilon
\end{equation}
\end{corollary}
\begin{proof}
    The proof directly follows from utilizing \eqref{eqn:erdm8}.
\end{proof}
The above says worst case growth is linear rather than exponential.

\begin{corollary}[Expansive and bounded splitting error]
\label{corr:regime4}
If in \eqref{eqn:erdm8} $L_r \approx L > 1 ~\forall~r$ and also the splitting error is bounded $\|\mathcal{S}_W \eta_r\| \leq \epsilon~\forall~r$ following Lemma \ref{lem:boundedRollout}, the error then grows as $\mathcal{O}(L^R)$.
\end{corollary}
\begin{proof}
    The proof directly follows from utilizing \eqref{eqn:erdm8} giving 
    \[
    \|\delta_{R+1}\| \lesssim L^R \|\delta_1\|+L^R \epsilon
    \]
    which is a $\mathcal{O}(L^R)$ error growth.
\end{proof}
The above is the absolute worst case, which could occur in dynamically sensitive systems like chaotic systems.

\begin{corollary}[Mixed regime]
\label{corr:regime5}
For a constant $C_L$, if 
\[
\prod_{q=r+1}^R L_q \leq C_L \rho^{R-r},~~~0<\rho<1
\]
and the splitting error is bounded $\|\mathcal{S}_W\eta_r\|\leq \epsilon$ following Lemma \ref{lem:boundedRollout}, then
\begin{equation}
    \label{eqn:erdm13}
    \lim_{R \to \infty} \sup \|\delta_R\| \leq \frac{C_L\epsilon}{1-\rho}
\end{equation}
\end{corollary}
\begin{proof}
    Substituting $C_L \rho^{R-r}$ in \eqref{eqn:erdm8} gives
\[
\|\delta_{R+1}\| \leq C_L \rho^{R-1} \|\delta_1\|+ C_L \epsilon\sum_{r=1}^R  \rho^{R-r}  
\] A geometric series reduction gives
\[
\|\delta_{R+1}\| \leq C_L \rho^{R-1} \|\delta_1\|+ C_L \epsilon \frac{1-\rho^R}{1-\rho}  
\] Taking the limit $R \to \infty$ gives the required \eqref{eqn:erdm13}.
\end{proof}
Not all $L_r$ need to be uniformly non-expansive. Some can be expansive. Provided that they are sufficiently offset by contractive rollouts, then perturbations decay cumulatively along the rolling trajectory.

\begin{remark}[Exponential stability]
\label{rem:prod1}
The product
\[
\prod_{q=r+1}^R L_q
\]
in Corollary \ref{corr:regime5} measures the amplification introduced due to perturbation at rollout $r$ through subsequent rollouts. The mixed regime condition is a scalar sufficient condition analogous to uniform exponential stability of a non-autonomous discrete-time dynamical systems \citep{potzsche2010geodyn}. Individual rollouts may be locally expansive ($L_r>1$). The product bound over long horizons requires only that their cumulative sensitivity products decay geometrically.
\end{remark}

\subsection{\textcolor{black}{Discussion: denoiser error and relaxation \texorpdfstring{$\kappa <1$}{kappa < 1}}}\label{sec:denoiser_error}

\textbf{Denoiser error} In \eqref{eqn:erdm8}, the denoiser $D(.)$ was assumed to be perfect. However, in practice, the denoiser is approximate
\begin{equation}
    \label{eqn:denoiser1}
    \hat{\mathcal{V}}(X,\sigma)=\frac{X-\hat{D}(X;\sigma)}{\sigma}
\end{equation}
This introduces the probability flow error $\|\hat{\mathcal{V}}(X,\sigma)-\mathcal{V}(X,\sigma)\|$ away from $\sigma=0$. We introduce the model perturbation due to denoiser error dependent on rollout $r$ as $\zeta_r$. Inserting this alongside the operator splitting perturbation $\eta_r$ in \eqref{eqn:erdm6} and then taking the norm and applying the Triangle inequality as in \eqref{eqn:erdm7} gives
\begin{equation}
\label{eqn:denoiser2}
    \|\delta_{R+1}\| \leq \left(\prod_{q=1}^{R}L_q\right) \|\delta_1\| + \sum_{r=1}^{R} \left(\prod_{q=r+1}^{R}L_q\right)  \Big[\|\mathcal{S}_W\eta_r\| + \|\mathcal{S}_W\zeta_r\|\Big]
\end{equation}
If the denoiser error remains bounded $\|\mathcal{S}_W\zeta_r\| \leq \xi$, then using Corollary \ref{corr:regime5}, we can similarly obtain the bound
\begin{equation}
\label{eqn:denoiser3}
    \lim_{R\to \infty} \sup \|\delta_R\| \leq \frac{C_L(\epsilon+\xi)}{1-\rho}
\end{equation}
The affect of the denoiser error is to introduce an additional perturbation over the perturbation introduced due to operator splitting at each rollout.

\textbf{Relaxation ($\kappa<1$)} The analysis so far covers the sequential Lie--Trotter sweep, i.e.\ $\kappa=1$. We now quantify the additional perturbation introduced by the relaxation step
of Algorithm \ref{alg:chronosync_heunApp}. For reference, we take $K=2$ in the FRESH mode. At Heun step $i$, the field 2 is always conditioned on the unrelaxed estimate of field 1 and therefore relaxation acts only on the conditioning of field 1. Let $y^2_i$ be the unrelaxed estimate of field 2 produced at Heun step $i$ and $\tilde y^2_i=\kappa\,y^2_i+(1-\kappa)\,\tilde y^2_{i-1}$ be the relaxed estimate. Let $\tilde{y}^2_0$ be the estimate at the start of the Heun loop. At Heun step $i=1$, field 1 is always conditioned on $\tilde{y}^2_0$ irrespective of the value of $\kappa$. At Heun step $i\geq 2$, field 1 is conditioned on $\tilde y^2_{i-1}$ when $\kappa < 1$, and on $y^2_{i-1}$ when $\kappa=1$. Let the conditioning lag be denoted by $e_i:=\tilde y^2_i-y^2_i$ and $\chi_r$ be the difference between the rolling states produced at rollout $r$ by the relaxed and the $\kappa=1$ Heun passes starting from the same state.

\begin{assumption}[Regularity with respect to cross-field conditioning]
\label{assm:conditioning}
As the rollout proceeds: (i) the conditional flow field of each field is Lipschitz in its cross-field conditioning with constant $L_c$; (ii) successive unrelaxed estimates satisfy $\|y^2_i-y^2_{i-1}\|\leq M_y h_i$; and (iii) the mismatch between the estimate entering a Heun pass and the first unrelaxed estimate is bounded uniformly over rollouts by $\|\tilde y^2_0-y^2_1\|\leq Y_0$.
\end{assumption}

\begin{proposition}[Relaxation perturbation]
\label{prop:relaxation}
Under Assumptions \ref{assm:smooth} and~\ref{assm:conditioning}, for $\kappa\in(0,1]$,
\begin{equation}
\|S_W\chi_r\|\;\le\;\|S_W\|\,C_\chi\,L_c\,\frac{1-\kappa}{\kappa}\,(M_y+Y_0)\,h
\;=:\;\epsilon_\kappa ,
\label{eq:relaxation_bound}
\end{equation}
where $h=\max_i h_i$ and $C_\chi$ depends only on the Lipschitz constants of
the flow fields and on $T$, and is independent of $\kappa$. Moreover, $\epsilon_1=0$.
\end{proposition}

\begin{proof}
\emph{Step 1 (conditioning lag)} The relaxation update gives $e_1=(1-\kappa)(\tilde y^2_0-y^2_1)$ and, for $i\ge 2$,
\begin{equation}
e_i=\kappa y^2_i+(1-\kappa)\tilde y^2_{i-1}-y^2_i
   =(1-\kappa)\big(e_{i-1}-(y^2_i-y^2_{i-1})\big).
\end{equation}
Taking norms and using Assumption \ref{assm:conditioning}(ii)-(iii) and upon unrolling gives,
\begin{equation}
\|e_i\|\;\le\;(1-\kappa)^i\,Y_0+M_y h\sum_{j=1}^{i-1}(1-\kappa)^j
\;\le\;(1-\kappa)^k\,Y_0+\frac{1-\kappa}{\kappa}\,M_y h .
\label{eq:lag_bound}
\end{equation}
where we used $\sum_{j=1}^{i-1}(1-\kappa)^j \leq \frac{1-\kappa}{\kappa}$ for $\kappa \in (0,1]$.

\emph{Step 2 (local defect)} Let $X^\kappa_i$ and $X^1_i$ denote the states of
the relaxed and the $\kappa=1$ passes after step $i$ that have started from the same
state. Let $H_\kappa^i$ and $H_{LT}^i$ be the corresponding one-step updates.
With $D_i:=X^\kappa_i-X^1_i$, we split as in \eqref{eqn:lt20},
\begin{equation}
\label{eq:relax_split}
D_i=\underbrace{H_\kappa^i(X^\kappa_{i-1})-H^i_{LT}(X^\kappa_{i-1})}_{d_i}
   +\underbrace{H_{LT}(X^\kappa_{i-1})-H_{LT}(X^1_{i-1})}_{\text{propagation}} .
\end{equation}

The two updates in $d_i$ differ only through the conditioning of field~1, by
$e_{i-1}$. Both Heun slopes of field 1 are evaluated with the same
conditioning, so by Assumption \ref{assm:conditioning}(i),
\begin{equation}
    \label{eq:relax_local}
    \|d_i\|\le h_i L_c\|e_{i-1}\|\,(1+O(h_i))\quad \text{for}~i\geq 2~\text{and}~d_1=0
\end{equation}
since both schemes use $\tilde y^2_0$ at the first step. The subsequent update of
field~2 amplifies $d_i$ by at most $1+O(h_i)$.

\emph{Step 3 (accumulation)} By the stability estimate \eqref{eqn:lt21}, the
propagation term in \eqref{eq:relax_split} is bounded by
$e^{Lh_k}\|D_{k-1}\|$, so
\begin{equation}
\|D_k\|\le e^{Lh_k}\|D_{k-1}\|+\|d_k\|,\qquad D_0=0 .
\end{equation}
Applying this recursively, as in \eqref{eqn:lt23}, and using
$\sum_{j}h_j\le T$ with $T=1$,
\begin{equation}
\|\chi_r\|=\|D_S\|
\le\sum_{k=1}^{S}e^{L\sum_{j=k+1}^{S}h_j}\,\|d_k\|
\le e^{LT}\sum_{k=2}^{S}\|d_k\| .
\end{equation}
Inserting \eqref{eq:relax_local} and bounding the $1+O(h)$ factors by a
constant, we obtain, with $C_\chi\ge e^{LT}$ depending only on $L$ and $T$,
\begin{equation}
\|\chi_r\|\;\le\;C_\chi\,L_c\sum_{k=2}^{S}h_k\,\|e_{k-1}\|.
\end{equation}
Inserting \eqref{eq:lag_bound} and bounding $h_k\le h$ in the first term,
\begin{equation}
\|\chi_r\|\;\le\;C_\chi\,L_c\Big[\,Y_0\,h\sum_{k=2}^{S}(1-\kappa)^{k-1}
+\frac{1-\kappa}{\kappa}\,M_y h\sum_{k=2}^{S}h_k\Big]
\;\le\;C_\chi\,L_c\,\frac{1-\kappa}{\kappa}\,(M_y+Y_0)\,h ,
\end{equation}
where we used $\sum_{k\ge 2}(1-\kappa)^{k-1}\le(1-\kappa)/\kappa$ and
$\sum_k h_k=1$. The boundedness of $S_W$ yields \eqref{eq:relaxation_bound}.
\end{proof}

\begin{corollary}[Mixed regime with relaxation]
\label{cor:mixed_relaxation}
Inserting $\chi_r$ alongside $\eta_r$ in the rollout recurrence, exactly as
done for $\zeta_r$ in \eqref{eqn:denoiser2}, gives
\begin{equation}
\|\delta_{R+1}\|\;\le\;\Big(\prod_{q=1}^{R}L_q\Big)\|\delta_1\|
+\sum_{r=1}^{R}\Big(\prod_{q=r+1}^{R}L_q\Big)
\big[\|S_W\eta_r\|+\|S_W\chi_r\|\big].
\end{equation}
Under the mixed regime condition of Corollary \ref{corr:regime5} and the bounds of
Lemma \ref{lem:boundedRollout} and Proposition \ref{prop:relaxation},
\begin{equation}
\limsup_{R\to\infty}\|\delta_R\|\;\le\;\frac{C_L\,(\epsilon+\epsilon_\kappa)}{1-\rho}.
\end{equation}
\end{corollary}

\begin{remark}[Interpretation] The relaxation perturbation is $O(h)$, the same order as the Lie-bracket
defect in Lemma \ref{lem:boundedRollout}, and vanishes at $\kappa=1$.
Relaxation therefore changes neither the order of the scheme nor the form of
the rollout recurrence. This is consistent with the weak dependence on
$\kappa$ observed in Figures \ref{fig:darcy_kappa} and \ref{fig:rbc_kappa}.
\end{remark}




\section{Benchmark Methods: M2PDE-AR (Decoupled Data), GenCP-AR (Decoupled Data), and FNO-AR-Joint (Coupled Data)}\label{app:benchmarks}

\subsection{M2PDE-AR: Block autoregressive extension of M2PDE}\label{app:benchmarks_m2pdear}

\subsubsection{Problem setup}

M2PDE \citep{zhang2025m2pde} models the solution associated with each decoupled field as a conditional diffusion model (DDPM \citet{ho2020ddpm}) and composes these models during reverse diffusion to obtain the coupled fields. In its original formulation, the decoupled field may contain the complete temporal trajectory. This becomes computationally prohibitive for the long-horizon spatio-temporal problems considered in this work. We therefore extend the M2PDE to long time horizon problems with M2PDE-AR. M2PDE-AR is a block autoregressive adaptation that preserves the M2PDE field composition procedure while restricting each diffusion model to a temporal block of \(W\) frames.

Let $\mathbf{y}^k_n:=y^k_{n+1:n+W}$ and $\mathbf{y}^{\neg k}_n:=y^{\neg k}_{n+1:n+W}$ denote temporal length \(W\) target and conditioning windows, respectively. The conditional models used by M2PDE-AR are:
\begin{equation}
    \label{eqn:m2pdear_1}
    p^{W, \textrm{AR}}_{\theta_k}(\mathbf{y}^k_n|\mathbf{y}^k_{n-W},\mathbf{y}^{\neg k}_n,\mathbf{s}),
\end{equation}
where $\mathbf{y}^k_{n-W}$ is the immediately preceding target block and $\mathbf{s}$ contains static conditioning information like ICs/BCs and source or forcing functions. Compared with $p^{W}_{\theta_k}(\mathbf{y}^k_n|\mathbf{y}^{\neg k}_n,\mathbf{s})$ used by ChronoSync, M2PDE-AR additionally conditions on the preceding block of the generated field. The complete future block is generated jointly.

\subsubsection{Training}

Training constructs the adjacent block pair $\{\mathbf{y}^k_{n-W},\mathbf{y}^k_n\}$ and uses the prescribed other fields over the future block. Only the target future block $\mathbf{y}^k_n$ is noised/denoised. For diffusion index $l$, 
\begin{equation}
    \label{eqn:m2pdear_2}
    \mathbf{x}^k_{n,l} = \sqrt{\bar{\alpha}_l}~\mathbf{y}^k_n+\sqrt{1-\bar{\alpha}_l}~\epsilon,~~~\textrm{with}~~\epsilon \sim \mathcal{N}(0,1),
\end{equation}
and the diffusion model is trained using the standard DDPM training objective \citep{ho2020ddpm}
\begin{equation}
    \label{eqn:m2pdear_3}
    \mathcal{L}_k = \mathbb{E}\Big[\|\epsilon-\epsilon_{\theta_k}(\mathbf{x}^k_{n,l}|\mathbf{y}^k_{n-W},\mathbf{y}^{\neg k}_n,\mathbf{s})\|_2^2\Big].
\end{equation}
The preceding target block and prescribed fields are clean conditioning variables. A stride $\delta$ could be used during training to control the temporal spacing between training iteration samples. Each training sample still always maps a block length $W$ along the temporal axis to its adjacent future block. So, $0<\delta < W$ produces overlapping training samples without changing the physical prediction horizon of a block. 

\subsubsection{Long-horizon M2PDE-AR composition}

Let $n_b=bW$ the block index with $b=0,\dots,B-1$ and $B$ is the number of blocks. The first block $\{\mathbf{y}^k_0\}_{k=1}^K$ is provided exactly. For subsequent blocks $b\geq1$, M2PDE-AR samples $\{\mathbf{y}^k_{n_b}\}_{k=1}^K$ using the original M2PDE compositional algorithm by \cite{zhang2025m2pde}. During this process, $\mathbf{y}^k_{n_b-1}$ is fixed as autoregressive history for field $k$. The unknown cross-fields $\mathbf{y}^{\neg k}_{n_b}$ are not explicitly prescribed but are progressively estimated by the other diffusion models during the same denoising process. 

Following M2PDE, each outer refinement $r$ maintains estimates of the clean future block fields. At reverse diffusion step $l$, the conditioning estimate for the other fields is blended as
\begin{equation}
    \label{eqn:m2pdear_4}
    \tilde{\mathbf{y}}^{\neg k,(r)}_{n_b,l}=\lambda_l~\hat{\mathbf{y}}^{\neg k,(r)}_{n_b} + (1-\lambda_l)~\hat{\mathbf{y}}^{\neg k,(r-1)}_{n_b},
\end{equation}
where $\lambda_l$ increases as denoising proceeds. Then, the $k^\textrm{th}$ conditional model performs one reverse update using
\begin{equation}
    \label{eqn:m2pdear_5}
    \epsilon_{\theta_k}(\mathbf{x}^{k,(r)}_{n_b,l}|\hat{\mathbf{y}}^k_{n_b-1},\tilde{\mathbf{y}}^{\neg k,(r)}_{n_b,l},\mathbf{s}).
\end{equation}
As in M2PDE, the physical fields are updated sequentially within each diffusion step and later fields use the newest available estimate of fields updated earlier in the same step. The original paper describes this sequential refinement and the outer-loop estimate blending as the core M2PDE inference procedure. After completion of the reverse process, the generated block becomes the history for the next temporal transition $\hat{\mathbf{y}}^{k}_{n_b} \to \mathbf{y}^{k}_{n_b}$ and this is used to generate the future block $\hat{\mathbf{y}}^{k}_{n_b+1}$ until the requested time horizon is reached. 

\subsubsection{M2PDE-AR composition algorithm}

The algorithm is presented in Algorithm \ref{alg:m2pde_ar}.

\begin{algorithm}[h]
\caption{M2PDE-AR long-horizon block composition}
\label{alg:m2pde_ar}
\begin{algorithmic}[1]
\Require Conditional models
$\{p_{\theta_k}^{W,\textrm{AR}}\}_{k=1}^K$,
provided first block $\{\mathbf y_0^k\}_{k=1}^K$, static conditioning $\mathbf{s}$,
block length $W$, total number of blocks $B$, outer iterations $R$, reverse diffusion steps $M$
\State $\widehat{\mathbf y}_0^k \gets \mathbf y_0^k$
for all $k$
\For{$b=1,\ldots,B-1$}
    \State Initialize noisy future-block states
    $\{\mathbf x_M^k\}_{k=1}^K$
    \For{$r=1,\ldots,R$}
        \State Store previous outer-loop field estimates
        \For{reverse diffusion step $\ell=M,\ldots,1$}
            \State Compute blending weight $\lambda_l$
            \For{$k=1,\ldots,K$}
                \State Form
                $\widetilde{\mathbf y}_{n_b,\ell}^{\neg k}$
                from current and previous outer-loop estimates using \eqref{eqn:m2pdear_4}
                \State Update $\mathbf x_{l}^k$ using
                $p_{\theta_k}^{W,\textrm{AR}}
                (\cdot\mid
                \widehat{\mathbf y}_{n_{b-1}}^k,
                \widetilde{\mathbf y}_{n_b,\ell}^{\neg k},
                \mathbf s)$
                \State Update the clean estimate
                $\widehat{\mathbf y}_{n_b}^k=\frac{x^k_{l}-\sqrt{1-\bar{\alpha}_l }\epsilon_{\theta_k}}{\sqrt{\bar{\alpha}_l }}$
            \EndFor
        \EndFor
    \EndFor
    \State Append $\{\widehat{\mathbf y}_{n_b}^k\}_{k=1}^K$
    to the rollout
\EndFor
\State \Return
$\{\widehat{\mathbf y}_{0:T}^k\}_{k=1}^K$
\end{algorithmic}
\end{algorithm}

\subsubsection{Relation to the original M2PDE}

M2PDE-AR does not alter the conditional energy composition principle of M2PDE \citep{zhang2025m2pde}. The adaptation is exclusively temporal in that: (1) each conditional diffusion model generates a $W$ frames block rather than the complete trajectory; (2) the previous target block is introduced as autoregressive conditioning; and (3) the M2PDE compositional reverse process is repeatedly applied to successive future blocks. These points permit M2PDE to operate on substantially longer trajectories that are considered in this work while retaining its original within block multiphysics/multi-field composition rule.

\subsection{GenCP-AR: Block autoregressive extension of GenCP}\label{app:benchmarks_gencpar}

\subsubsection{Problem setup}

GenCP formulates coupled multiphysics generation through flow matching of the conditional/decoupled models \citep{lipman2023flow,gao2026gencp}. Separately trained conditional velocity fields representing the conditional/decoupled physics problems are composed during inference using operator splitting in the joint product space of the physical fields \citep{gao2026gencp}. In the GenCP original formulation, the PDE time axis is treated as a monolithic block during the training of the conditional models and the inference time composition. Applying this original formulation directly to long-horizon coupled physics problems becomes computationally prohibitive and also could potentially jeopardize the compositional accuracy. We therefore introduce GenCP-AR, a block autoregressive adaptation of GenCP in which each conditional flow model generates a temporal block of $W$ frames and the generated blocks are recursively composed and propagated along the PDE time.

\subsubsection{Training}

We index temporal blocks of $W$ frames by $b$, so that $\mathbf{y}^k_b := y^k_{bW+1:(b+1)W}$ denotes block $b$ of field $k$ and $\mathbf{y}^k_{b-1}$ denotes its immediately preceding target block. For the conditional dataset associated with field $k$, the future $W$ frames are represented in the joint product space as $\mathbf{Y}^{(k)}_b := (\mathbf{y}^k_b,\bar{\mathbf{y}}^{\neg k}_b)$. Here $\mathbf{y}^k_b$ is the field evolved by the corresponding decoupled solver and $\bar{\mathbf{y}}^{\neg k}_b$ denotes the complementary field trajectory prescribed during that solve. GenCP constructs a flow in this product space starting from an independent Gaussian distribution. Specifically, we draw $\mathbf{Z}^{(k)}_b \sim \mathcal{N}(\mathbf{0},\mathbf{I})$ with the same dimensions as $\mathbf{Y}^{(k)}_b$. For the generative flow time $\tau \in[0,1]$, we define
\begin{equation}
    \label{eqn:gencpar1}
    \mathbf{X}^{(k)}_{b,\tau} = (1-\tau)\mathbf{Z}^{(k)}_b + \tau\mathbf{Y}^{(k)}_b.
\end{equation}
The corresponding flow velocity is
\begin{equation}
    \label{eqn:gencpar2}
    \mathbf{v}^{(k)}_b = \partial_\tau \mathbf{X}^{(k)}_{b,\tau} = \mathbf{Y}^{(k)}_b-\mathbf{Z}^{(k)}_b,
\end{equation}
and the component of $\mathbf{v}^{(k)}_b$ associated with field $k$ is
\begin{equation}
    \label{eqn:gencpar2b}
    \mathbf{v}^{k}_b := \mathbf{y}^k_b-\mathbf{z}^k_b.
\end{equation}
The conditional GenCP model for field $k$ receives the complete product space $\mathbf{X}^{(k)}_{b,\tau}$ and also the preceding target block $\mathbf{y}^k_{b-1}$ and static conditioning $\mathbf{s}$. The model predicts the velocity component associated with field $k$
\begin{equation}
    \label{eqn:gencpar3}
\widehat{\mathbf{v}}_{\theta_k}\big(\mathbf{X}^{(k)}_{b,\tau},\tau|\mathbf{y}^k_{b-1},\mathbf{s}\big) \approx \mathbf{v}^{k}_b.
\end{equation}
Hence, each model learns how one physical field evolves along the generative flow while observing the complete joint product space. The preceding target block is used as a clean autoregressive history.

Although the joint product space is interpolated from the Gaussian reference $\mathbf{Z}_b^{(k)}$ to decoupled state $\mathbf{Y}_b^{(k)}$ as in \eqref{eqn:gencpar1}, the $k^{\mathrm{th}}$ conditional model is supervised only on the velocity component associated with field $k$. Thus, the training objective is
\begin{equation}
    \label{eqn:gencpar4}
\mathcal{L}_k = \mathbb{E}\left[\Big\| \mathbf{v}^{k}_b-\widehat{\mathbf{v}}_{\theta_k}\left(\mathbf{X}^{(k)}_{b,\tau},\tau|\mathbf{y}^k_{b-1},\mathbf{s}\right)\Big\|^2_2\right].
\end{equation}
Therefore, the complementary fields participate in the common product space but are not prediction targets of the $k^{\mathrm{th}}$ model. Moreover, the preceding target block is a clean conditioning variable.

\subsubsection{Long-horizon GenCP-AR composition}

Let $b=0,\dots,B-1$ denote the temporal block index, where block $b$ spans frames $bW+1$ to $(b+1)W$. The first coupled block $\{\mathbf{y}^{k}_{0}\}_{k=1}^{K}$ is provided exactly. For each subsequent block $b \geq 1$, GenCP-AR initializes the joint product space from an independent Gaussian $\mathbf{X}_{b,0}=\mathbf{Z}_{b} \sim \mathcal{N}(\mathbf{0},\mathbf{I})$. The previously generated block $\widehat{\mathbf{y}}^k_{b-1}$ is used as autoregressive history for model $k$. We define the lifted joint product space vector field as
\begin{equation}
    \label{eqn:gencpar5}
    \widehat{\mathbf{V}}_{\theta_k}(\mathbf{X}_{b,\tau},\tau|\widehat{\mathbf{y}}^k_{b-1},\mathbf{s}) := \left(0,\dots,\widehat{\mathbf{v}}_{\theta_k}(\mathbf{X}_{b,\tau},\tau|\widehat{\mathbf{y}}^k_{b-1},\mathbf{s}),\dots,0\right),
\end{equation}
so that only the coordinate associated with field $k$ is advanced by this sub-flow.

For a flow step $\Delta\tau=1/M$, Lie-Trotter composition updates the field-wise conditional vector fields sequentially. For example, considering a two-field case, let $\mathbf{X}_{b,m}$ denote the joint product space at $\tau_m=m\Delta\tau$. The first field is updated as
\begin{equation}
    \label{eqn:gencpar6}
\mathbf{X}_{b,m+1/2}=\mathbf{X}_{b,m}+\Delta\tau~\widehat{\mathbf{V}}_{\theta_1}(\mathbf{X}_{b,m},\tau_m|\widehat{\mathbf{y}}^1_{b-1},\mathbf{s})
\end{equation}
followed by
\begin{equation}
    \label{eqn:gencpar7}
\mathbf{X}_{b,m+1}=\mathbf{X}_{b,m+1/2}+\Delta\tau~\widehat{\mathbf{V}}_{\theta_2}(\mathbf{X}_{b,m+1/2},\tau_m|\widehat{\mathbf{y}}^2_{b-1},\mathbf{s}).
\end{equation}
Note that the second conditional vector field acts on the state updated by the first field during the same flow step. This sequential update is performed for $m=0,\dots,M-1$, thereby advancing the joint product space from $\tau=0$ to $\tau=1$.

After the final flow step, the resulting state defines the next coupled temporal block
\begin{equation}
    \label{eqn:gencpar8}
\widehat{\mathbf{Y}}_{b} := \mathbf{X}_{b,1} =(\widehat{\mathbf{y}}^1_{b},\dots,\widehat{\mathbf{y}}^K_{b}).
\end{equation}
This generated block is appended to the PDE time rollout, and each component $\widehat{\mathbf{y}}^k_{b}$ becomes the autoregressive history used by the model $k$ to generate the next block.

\subsubsection{GenCP-AR composition algorithm}

The algorithm is presented in Algorithm \ref{alg:gencp_ar}.

\begin{algorithm}[h]
\caption{GenCP-AR long-horizon block composition}
\label{alg:gencp_ar}
\begin{algorithmic}[1]
\Require Conditional vector fields
$\{\widehat{\mathbf{v}}_{\theta_k}\}_{k=1}^{K}$,
provided first block
$\{\mathbf{y}_{0}^{k}\}_{k=1}^{K}$, static conditioning $\mathbf{s}$,
block length $W$,
number of flow steps $M$, total number of blocks $B$
\State
$\widehat{\mathbf{y}}_{0}^{k}\gets\mathbf{y}_{0}^{k}$
for all $k$
\State $\Delta\tau\gets 1/M$
\For{$b=1,\ldots,B-1$}
    \State Sample a new joint product space block
    $\mathbf{x}\sim\mathcal{N}(\mathbf{0},\mathbf{I})$
    \For{$m=0,\ldots,M-1$}
        \State $\tau_m\gets m\Delta\tau$
        \For{$k=1,\ldots,K$}
            \State Evaluate
            $\mathbf{v}^{k}\gets
            \widehat{\mathbf{v}}_{\theta_k}
            \left(
                \mathbf{x},
                \tau_m
                \mid
                \widehat{\mathbf{y}}_{b-1}^{k},
                \mathbf{s}
            \right)$
            \State Update only field $k$:
            $\mathbf{x}^{k}
            \gets
            \mathbf{x}^{k}
            +
            \Delta\tau\,\mathbf{v}^{k}$
        \EndFor
    \EndFor
    \State
    $\widehat{\mathbf{Y}}_{b}\gets\mathbf{x}$
    \State Append
    $\widehat{\mathbf{Y}}_{b}=(\widehat{\mathbf{y}}_{b}^{1},\dots,\widehat{\mathbf{y}}_{b}^{K})$
    to the rollout
\EndFor
\State \Return
$\{\widehat{\mathbf{y}}_{b}^{k}\}_{k=1,\,b=0}^{K,\,B-1}$
\end{algorithmic}
\vspace{0.2cm}
{\textbf{Note:} In \eqref{eqn:gencpar5}, since $\widehat{\mathbf{V}}_{\theta_k}$ is non-zero only in coordinate $k$, the update in \eqref{eqn:gencpar6} reduces to advancing $\mathbf{x}^k$ only. This algorithm the component-wise form.}
\end{algorithm}

\subsubsection{Relation to the original GenCP}

GenCP-AR preserves the conditional flow matching and operator splitting principles of GenCP \citep{gao2026gencp}. At the algorithmic level, the adaptation is temporal in that: (1) each conditional flow model operates on a block of PDE time frames rather than generating the complete long-horizon trajectory; (2) the immediately preceding target block is introduced as clean autoregressive conditioning; and (3) the original GenCP joint product space flow and field-wise operator splitting are restarted for each successive future block.

\subsection{FNO-AR-Joint oracle}\label{app:benchmarks_fnoarjoint}
 
FNO-AR-Joint is a deterministic autoregressive Fourier neural operator (FNO \cite{li2021fourier}) baseline trained directly on coupled trajectories. It follows the temporal bundling and pushforward training principles of \cite{brandstetter2022message}. Temporal bundling predicts a block of future frames in a single model evaluation. Pushforward training introduces autoregressively generated histories as conditioning to the model during its training. These techniques reduce distribution shift and error accumulation in autoregressive predictions.

Let $\mathbf{y}_t=(y^1_t,\dots,y^K_t)$ the coupled state at time frame $t$ and $F_h$ is the number of history frames. Given the most recent history $\mathbf{y}_{n-F_h:n}$ and static conditioning $\mathbf{s}$, FNO-AR-Joint predicts the future frames
\begin{equation}
    \label{eqn:fno_1}
    \hat{\mathbf{y}}_{n:n+F_h} = \mathcal{F}_\phi(\mathbf{y}_{n-F_h:n},\mathbf{s}).
\end{equation}
A single FNO-AR-Joint model predicts all the coupled fields jointly and is trained directly on coupled trajectories. In our implementation, the static conditioning fields $\mathbf{s}$ are repeated across the history window and supplied alongside the autoregressive state.

Training minimizes the loss
\begin{equation}
    \label{eqn:fno_2}
    \mathcal{L} = \|\mathcal{F}_\phi(\mathbf{y}_{n-F_h:n},\mathbf{s})-\mathbf{y}_{n:n+F_h}\|^2_2.
\end{equation}
Following the pushforward strategy of \cite{brandstetter2022message}, additional training samples are constructed in which the first predicted block is detached and inserted into the subsequent autoregressive history before predicting the next block. This treats autoregressive instability as a distribution shift between ground truth histories observed during training and model generated histories encountered during rollout.

At inference, the first $F_h$ coupled frames are provided exactly. The model predicts the next $F_h$ frames jointly, appends them to the trajectory, retains the most recent $F_h$ frames as the next history, and repeats.
\begin{equation}
    \label{eqn:fno_3}
    \mathbf{y}_{n-F_h:n} \to \hat{\mathbf{y}}_{n:n+F_h} \to \dots
\end{equation}
This deterministic block rollout is performed until the requested horizon is reached and the final block is truncated if needed.

\section{PDE Case Studies}\label{app:PDEs}

This appendix specifies the four coupled PDE systems used in the Experiments section, in order of increasing coupling complexity. For each system, we state the coupled equations, the conditional subproblems used to generate the decoupled training data, and the numerical solver.

\subsection{FitzHugh-Nagumo system}

We consider the one-dimensional FitzHugh-Nagumo reaction-diffusion system (\cite{klaasen1984stationary})
\begin{equation}
    \label{eqn:fhn1}
    \begin{aligned}
    \partial_t u &= D_u \partial_{xx}u + u-u^3-k-\alpha v \\
    \partial_t v &= D_v \partial_{xx}v + \beta u-v
\end{aligned}
\end{equation}
on the spatial domain $x\in[-1,1]$ and time domain $t \in (0,2]$. The two fields are bidirectionally and  linearly coupled: $v$ enters $\partial_t u$ through the term $\alpha v$, and $u$ enters $\partial_t v$ through the term $ \beta u$, with $\alpha$ and $\beta$ controlling the coupling strength between $u$ and $v$. This parameterization follows the FitzHugh-Nagumo setup in PDEBench (\cite{takamoto2022pdebench}), but restricted to one spatial dimension.

The coupled reference trajectories are obtained by integrating both equations simultaneously from initial states $(u_0,v_0)$. To construct the decoupled conditional datasets used to train M2PDE, M2PDE-AR, GenCP-AR, and ChronoSync, we additionally solve each equation while prescribing the trajectory of the other field. Specifically, the $u|v$ trajectories are generated by integrating
\begin{equation}
    \partial_t u = D_u\partial_{xx}u +u-u^3-k-\alpha v_{\textrm{pres}}(x,t)
\end{equation}
where $v_{\textrm{pres}}$ is fixed to the supplied conditioning trajectory. Similarly, the $v|u$ trajectories are generated from
\begin{equation}
    \partial_t v = D_v\partial_{xx}v +\beta u_{\textrm{pres}}(x,t)-v
\end{equation}
where $u_{\textrm{pres}}$ is fixed to the supplied conditioning trajectory. Each conditional trajectory evolves a single field in response to a prescribed physical field, whereas the coupled reference evolves the mutually interacting $(u,v)$ system. The initial state $(u_0,v_0)$ is generated randomly using a Gaussian random field (GRF) in one spatial dimension, and the prescribed fields $u_{\textrm{pres}}(x,t)$ and $v_{\textrm{pres}}(x,t)$ are sampled from a GRF over space and time.

The Laplacian is discretized using a second-order central difference with (periodic) circular padding: $\partial_{xx}f_i\approx(f_{i+1}-2f_i+f_{i-1})/\Delta x^2$. Time integration uses the classical fourth-order Runge-Kutta (RK4) method. When the output interval exceeds the stable explicit integration time step, each output interval is subdivided according to a CFL stability estimate. All reported trajectories contain $101$ output frames over a physical duration of $T=2.0$. The solver parameters are summarized in Table \ref{tab:fhn_parameters}.

\begin{table}[ht]
\centering
\caption{FitzHugh-Nagumo system solver parameters}
\label{tab:fhn_parameters}
\small
\begin{tabular}{lll}
\toprule
Parameter & Symbol & Value \\
\midrule
Spatial domain & $\Omega$ & $[-1,1]$ \\
Spatial resolution & $N_x$ & $128$ \\
Boundary condition & -- & Periodic \\
Output frames & $N_t$ & $101$ \\
Simulation duration & $T$ & $2.0$ \\
Diffusivity of $u$ & $D_u$ & $1\times10^{-3}$ \\
Diffusivity of $v$ & $D_v$ & $5\times10^{-3}$ \\
Reaction threshold & $k$ & $5\times10^{-3}$ \\
Coupling parameter & $\alpha$ & $1.0$ \\
Coupling parameter & $\beta$ & $1.0$ \\
Time integrator & -- & RK4 \\
Spatial discretization & -- & Second-order finite difference \\
CFL safety factor & -- & $0.4$ \\
\bottomrule
\end{tabular}
\end{table}

\subsection{Viscous Burgers system}

We consider a one-dimensional coupled viscous Burgers system consisting of a velocity-like field $v(x,t)$ and a transport scalar
$c(x,t)$
\begin{equation}
\label{eqn:burgers1}
    \begin{aligned}
    \partial_t v &= -\partial_x(v^2) + \nu \partial_{xx}v + \beta(c-c_{\mathrm{ref}}) \\
    \partial_t c &= -\partial_x(vc) + D\partial_{xx}c -\lambda c
\end{aligned}
\end{equation}
on the spatial domain $x\in [0,1]$ and time domain $t\in (0,0.0512]$. The velocity drives the scalar nonlinearly through the advective flux $\partial_x(vc)$, and the scalar feeds back into the velocity equation
through the forcing term $\beta(c-c_{\mathrm{ref}})$. The $v\rightarrow c$ transport is the dominant coupling direction, and we therefore report errors on $c$ in the main text. We set $\lambda=0$ and $c_{\mathrm{ref}}=0$ throughout.

The coupled reference trajectories are obtained by integrating both equations simultaneously from the initial state $(v_0,c_0)$. To construct the decoupled conditional datasets used to train M2PDE, M2PDE-AR, GenCP-AR, and ChronoSync, the $v|c$ trajectories are generated by integrating
\begin{equation}
    \partial_t v = -\partial_x(v^2) + \nu \partial_{xx}v + \beta(c_{\textrm{pres}}(x,t)-c_{\mathrm{ref}})
\end{equation}
where $c_{\textrm{pres}}$ is fixed to the supplied conditioning trajectory. Similarly, the $c|v$ trajectories are generated from
\begin{equation}
    \partial_t c = -\partial_x(v_{\textrm{pres}}(x,t)c) + D\partial_{xx}c -\lambda c
\end{equation}
where $v_{\textrm{pres}}$ is fixed to the supplied conditioning trajectory. As for FitzHugh-Nagumo, each conditional trajectory evolves a single field in response to a prescribed partner field, whereas the coupled reference evolves the mutually interacting $(v,c)$ system. The initial state $(v_0,c_0)$ is sampled from a GRF in one spatial dimension, and the prescribed fields $v_{\textrm{pres}}(x,t)$ and $c_{\textrm{pres}}(x,t)$ are sampled from a GRF over space and time.

The nonlinear advective terms are discretized using a conservative first-order upwind numerical flux, and the Laplacian using a second-order central difference;  periodic boundary conditions are imposed in both cases. In the coupled solve, each time step first advances $c$ using the current $(c_n,v_n)$ state and then advances $v$ using the updated $c_{n+1}$, i.e., $c_{n+1} = c_n+\Delta t~\mathcal F_c(c_n,v_n)$ followed by $v_{n+1} = v_n+\Delta t~\mathcal F_v(v_n,c_{n+1})$, where $\mathcal{F}_c$ and $\mathcal{F}_v$ denote the discretized right-hand sides of \eqref{eqn:burgers1}. The solver parameters are summarized in Table \ref{tab:burgers_parameters}.

\begin{table}[ht]
\centering
\caption{Viscous Burgers system solver parameters}
\label{tab:burgers_parameters}
\small
\begin{tabular}{lll}
\toprule
Parameter & Symbol & Value \\
\midrule
Spatial domain & $\Omega$ & $[0,1]$ \\
Spatial resolution & $N_x$ & $256$ \\
Boundary condition & -- & Periodic \\
Output frames & $N_t$ & $512$ \\
Time step & $\Delta t$ & $1\times10^{-4}$ \\
Simulation duration & $T$ & $5.12\times10^{-2}$ \\
Viscosity & $\nu$ & $1\times10^{-2}$ \\
Diffusivity & $D$ & $1\times10^{-2}$ \\
Decay & $\lambda$ & $0$ \\
Coupling strength & $\beta$ & $1$ \\
Reference concentration & $c_{\mathrm{ref}}$ & $0$ \\
\bottomrule
\end{tabular}
\end{table}

\subsection{Darcy transport system}

We consider a two-dimensional Darcy transport system on the rectangular domain
$\Omega=[0,2L]\times[0,L]$, with $L=150$, based on MultiPhysicsBench \citep{yang2025multiphysicsbench}. Let $c(\mathbf{x},t)$ denote the solute concentration, $p(\mathbf{x},t)$ the pressure, and $\rho(c)=\rho_0+\beta c$ the concentration-dependent fluid density. The Darcy transport system is defined by
\begin{equation}
    \label{eqn:darcy1}
    \begin{aligned}
    &\mathbf{u} = -\frac{\kappa}{\mu} \left[\nabla p-\rho(c)\mathbf{g} \right] \\
    &\nabla\cdot\left[\rho(c)\mathbf{u}\right]=0 \\
    &\partial_t(\theta_s c)+\mathbf{u}\cdot\nabla c-\nabla\cdot \left(
        \theta_s \tau D_L \nabla c \right)=S_c(\mathbf{x})
    \end{aligned}
\end{equation}
where $\kappa$ is the permeability, $\mu$ the dynamic viscosity, $\mathbf{g}$ the gravitational acceleration vector, $\theta_s$ the porosity, $\tau D_L$ the effective
dispersion coefficient, and $S_c(\mathbf{x})$ the concentration source. We define the pressure anomaly relative to the reference hydrostatic pressure as $q:=p+\rho_0 g y$. The concentration $c$ controls the density-driven buoyancy forcing, $q$ represents the pressure response required by the mass-continuity constraint, and the velocity $\mathbf{u}$ is recovered deterministically from $(q,c)$ through Darcy's law. Hence, $q$ and $c$ constitute a sufficient pair of coupled fields, and M2PDE-AR, GenCP-AR, and ChronoSync compose the pressure anomaly and concentration fields ($q\leftrightarrow c$).

The coupled trajectories are obtained by solving \eqref{eqn:darcy1} directly. They are used to train only the coupled-data oracles, ERDM-Joint and FNO-AR-Joint, and to evaluate all methods.

Following \cite{zhang2025m2pde} and \cite{gao2026gencp}, the decoupled conditional datasets used to train M2PDE-AR, GenCP-AR, and ChronoSync are constructed via windowed pre-iteration. We start from a prescribed concentration field $c_{\mathrm{pres}}(\mathbf{x},t)$ sampled from a GRF and partition the simulation horizon into pre-iteration windows of 16 frames (distinct from the model window length $W$ ). Within the first window, we solve the first two equations of \eqref{eqn:darcy1} for $(q, \mathbf{u})$ given $c_{\mathrm{pres}}(\mathbf{x},t)$, yielding $q|c$ in that window. Using the obtained $q|c$, we then solve the third equation of \eqref{eqn:darcy1} for $c$, yielding $c|q$. This procedure is repeated window by window until the end of the simulation. When moving to a new window, the prescribed concentration is linearly blended with the concentration from the previous window to ensure temporal continuity. This windowing limits long-horizon drift, keeping the conditional trajectories closer to the support of physically admissible solutions while remaining decoupled from the coupled dynamics.

The concentration source is a Gaussian
\begin{equation}
    S_c(x,y)
    =
    \frac{A}{T}
    \exp
    \left[
        -\frac{(x-x_0)^2}{2s_x^2}
        -\frac{(y-y_0)^2}{2s_y^2}
    \right]
\end{equation}
with amplitude $A$, center $(x_0, y_0)$, widths $(s_x, s_y)$ and simulation duration $T$. We impose $c=0$ on $y=0$ and $c=c_s$ on $ y=L$ for $x\in[L,2L]$. The governing equations are solved using the Multiphysics Object Oriented Simulation Environment (MOOSE)\citep{harbour2025moose} with first-order Lagrange finite elements for $q$ and $c$ on a structured $64\times64$ quadrilateral mesh. Temporal integration uses the second-order backward differentiation (BDF2). The solver parameters are summarized in Table \ref{tab:darcy_parameters}.

\begin{table}[ht]
\centering
\caption{Darcy transport system solver parameters}
\label{tab:darcy_parameters}
\small
\begin{tabular}{lll}
\toprule
Parameter & Symbol & Value \\
\midrule
Spatial domain & $\Omega$ & $[0,300]\times[0,150]$ \\
Spatial resolution & $(N_x,N_y)$ & $(64,64)$ \\
Output frames & $N_t$ & $300$ \\
Simulation duration & $T$ & $6.31152\times10^{8}\,\mathrm{s}$ (20 years) \\
Output time interval & $\Delta t$ & $2.110876\times10^{6}\,\mathrm{s}$ \\
Reference density & $\rho_0$ & $1000$ \\
Density-concentration coefficient & $\beta$ & $200$ \\
Porosity & $\theta_s$ & $0.1$ \\
Effective dispersion & $\tau D_L$ & $3.56\times10^{-6}$ \\
Dynamic viscosity & $\mu$ & $1\times10^{-3}$ \\
Permeability & $\kappa$ & $4.845\times10^{-13}$ \\
Gravitational acceleration & $g$ & $9.81$ \\
Boundary concentration & $c_s$ & $1.0$ \\
Source amplitude & $A$ & $0.10$ \\
Gaussian center & $(x_0,y_0)$ & $(150,75)$ \\
Gaussian widths & $(s_x,s_y)$ & $(22.5,45)$ \\
\bottomrule
\end{tabular}
\end{table}

\subsection{Rayleigh-B\'enard convection system}

We consider two-dimensional Rayleigh-B\'enard convection under the Boussinesq approximation on the rectangular domain $\Omega =[0,L_x]\times[0,L_y]$. Let $\mathbf{u}=(u_x,u_y)$ denote the velocity field, $p$ the pressure, and $T$ the temperature. In the non-dimensional form, the governing equations are \citep{drazin2004hydrodynamic,kontolati2024latentNO}
\begin{equation}
    \label{eqn:rbc1}
    \begin{aligned}
    \partial_t \mathbf{u} +(\mathbf{u}\cdot\nabla)\mathbf{u} &= -\nabla p +\sqrt{\frac{\mathrm{Pr}}{\mathrm{Ra}}}\nabla^2\mathbf{u}
    +(T-T_{\mathrm{lin}})\mathbf{e}_y\\
    \nabla\cdot\mathbf{u} &= 0\\
    \partial_t T+\mathbf{u}\cdot\nabla T &=
    \frac{1}{\sqrt{\mathrm{Ra}\mathrm{Pr}}}\nabla^2T
    \end{aligned}
\end{equation}
where $\mathrm{Ra}$ and $\mathrm{Pr}$ denote the Rayleigh and Prandtl numbers, respectively, $\mathbf{e}_y$ is the vertical unit vector, and
\begin{equation}
    T_{\mathrm{lin}}(y)
    =
    T_{\mathrm{hot}}
    +
    (T_{\mathrm{cold}}-T_{\mathrm{hot}})\frac{y}{L_y}
\end{equation}
is the conductive temperature profile. 

We impose periodic boundary conditions in the horizontal direction and no-slip velocity boundary conditions at $y=0$ and $y=L_y$. The temperature is fixed to $T_{\mathrm{hot}}=1$ at the lower wall and $T_{\mathrm{cold}}=0$ at the upper wall. The velocity and temperature fields are bidirectionally coupled: temperature fluctuations generate buoyancy in the momentum equation, and the resulting velocity field advects temperature.

The coupled reference trajectories are obtained by solving all three equations in \eqref{eqn:rbc1} simultaneously. The coupled
trajectories are generated separately and are not used to construct the conditional training data. To construct the decoupled conditional datasets, we solve two physical subproblems. For $\mathbf{u}|T$, a temperature trajectory $T_{\mathrm{pres}}(\mathbf{x},t)$ is prescribed, and the forced incompressible momentum and continuity equations are solved for $\mathbf{u}$. Conversely, for $T|\mathbf{u}$, a velocity trajectory $\mathbf{u}_{\mathrm{pres}}(\mathbf{x},t)$ is prescribed and the advection-diffusion equation is solved for $T$.

As in the Darcy transport case, the conditional trajectories are constructed using windowed pre-iteration, with pre-iteration windows of $16$ frames and a one-frame overlap between consecutive windows. For each realization, $T_{\mathrm{pres}}(\mathbf{x},t)$ is sampled from a GRF that satisfies the boundary conditions. Within the first window, we solve the forced incompressible momentum and continuity equations for $\mathbf{u}$ given $T_{\mathrm{pres}}(\mathbf{x},t)$, yielding $\mathbf{u}|T$ in that window. Using the obtained $\mathbf{u}$, we then solve the advection-diffusion equation in \eqref{eqn:rbc1} for $T$, yielding $T|\mathbf{u}$. This procedure is repeated for each window until the end of the simulation time. When moving to a new window, the prescribed temperature is linearly blended with the temperature from the previous window to ensure temporal continuity.

The governing equations are solved using Dedalus 3 \citep{burns2020dedalus}. The horizontal direction is represented using a real Fourier basis and the vertical direction using a Chebyshev basis, with a $3/2$ de-aliasing factor. The no-slip and fixed-temperature wall boundary conditions are imposed using the Dedalus tau formulation. We use the $64\times64$ spatial discretization for our experiments in this work. The solver parameters are presented in Table \ref{tab:rbc_parameters}.

\begin{table}[ht]
\centering
\caption{Rayleigh-B\'enard convection solver parameters}
\label{tab:rbc_parameters}
\small
\begin{tabular}{lll}
\toprule
Parameter & Symbol & Value \\
\midrule
Spatial domain & $\Omega$ & $[0,4]\times[0,1]$ \\
Spatial resolution & $(N_x,N_z)$ & $(64,64)$ \\
Output frames & $N_t$ & $300$ \\
Simulation duration & $T$ & $21.0$ \\
Solver time step & $\Delta t_{\mathrm{sol}}$ & $1\times10^{-3}$ \\
Rayleigh number & $\mathrm{Ra}$ & $1\times10^{6}$ \\
Prandtl number & $\mathrm{Pr}$ & $1.0$ \\
Kinematic viscosity & $\nu$ & $1\times10^{-3}$ \\
Thermal diffusivity & $\kappa_T$ & $1\times10^{-3}$ \\
Bottom temperature & $T_{\mathrm{hot}}$ & $1.0$ \\
Top temperature & $T_{\mathrm{cold}}$ & $0.0$ \\
Horizontal boundary & -- & Periodic \\
Vertical velocity boundary & -- & No-slip \\
Vertical temperature boundary & -- & Dirichlet \\
Spatial discretization & -- & Fourier-Chebyshev spectral \\
De-aliasing factor & -- & $3/2$\\
\bottomrule
\end{tabular}
\end{table}

\section{Data Generation}


Table \ref{tab:datasets} summarizes the number of conditional and coupled trajectories used for training and testing in each case study. For every case study, the decoupled-data methods and the coupled-data oracles are trained on the same number of trajectories, and all methods are evaluated on the same held-out coupled test trajectories. For the two-dimensional Darcy transport and Rayleigh-B\'enard convection systems, Table \ref{tab:dataCost} additionally reports the wall-clock cost of generating one coupled trajectory and each of the two corresponding conditional trajectories.

\begin{table}[ht]
\centering
\caption{
Number of trajectories used for training and testing. The conditional training trajectories are generated independently of the coupled dynamics (Appendix~\ref{app:PDEs} whereas the coupled trajectories are used only to train the coupled-data oracles and to evaluate all methods.
}
\label{tab:datasets}
\small
\setlength{\tabcolsep}{5pt}
\renewcommand{\arraystretch}{1.1}
\begin{tabular}{lccc}
\toprule
& \multicolumn{2}{c}{Training trajectories} & Test \\
\cmidrule(lr){2-3}
Case study
& Conditional
& Coupled
& Coupled \\
\midrule
FitzHugh-Nagumo
& 10,000 & 10,000 & 50 \\

Viscous Burgers
& 10,000 & 10,000 & 50 \\

Darcy transport
& \Centerstack{4,800 \\ (1 pre-iteration)} & 4,800 & 24 \\

Rayleigh-B\'enard
& \Centerstack{4,329 \\ (1 pre-iteration)} & 4,329 & \textcolor{black}{16 (stress test)$^*$} \\
\bottomrule
\end{tabular}
\vspace{2pt}
\parbox{\textwidth}{\footnotesize
\textcolor{black}{$*$: We ranked the test trajectories by the relative error of their conditional (decoupled) trajectories against the coupled reference and kept the 16 with the largest error. The selection uses only the input data and never the output of any method, so it raises the difficulty for every method alike, ChronoSync included. Performance on randomly selected test trajectories are reported in Table \ref{tab:rbc_random_samples}.}
}
\end{table}

\begin{table}[ht]
\centering
\caption{Wall-clock time (in seconds) to generate one trajectory for the two-dimensional case studies. The two conditional columns correspond to the two conditional subproblems of each system.}
\label{tab:dataCost}
\small
\setlength{\tabcolsep}{6pt}
\renewcommand{\arraystretch}{1.1}
\begin{tabular}{lccc}
\toprule
Case study
& Coupled
& Conditional 1
& Conditional 2 \\
\midrule
Darcy transport
& 130.070
& 24.977 ($c|q$)
& 21.013 ($q|c$) \\

Rayleigh-B\'enard
& 102.206
& 56.732 ($T|\mathbf{u}$)
& 76.297 ($\mathbf{u}|T$) \\
\bottomrule
\end{tabular}
\end{table}

\section{Backbone Architectures}\label{app:architectures}

Across all benchmark methods, we use high-capacity backbones chosen to provide broadly comparable model complexity and representational power while preserving the architectural structure of each method. Since the underlying model families differ, we do not enforce exact parameter matching; instead, we align the overall width, depth, multiscale capacity, and spatio-temporal modeling capability where possible. Throughout, $\mathrm{enc}_i$ and $\mathrm{dec}_i$ denote the $i$-th encoder and decoder stages from high to low resolution, and $\mathrm{mid}$ denotes the bottleneck.

\subsection{ChronoSync, M2PDE, M2PDE-AR, and ERDM-Joint}\label{app:arch1}

ChronoSync, M2PDE, M2PDE-AR, and ERDM-Joint share the same spatio-temporal U-Net backbone family, with the input and output channels adapted to each case study. The backbone consists of three encoder stages, a bottleneck, and three mirrored decoder stages with skip connections. Residual blocks use GroupNorm, SiLU activations, $3\times3$ convolutions, and FiLM modulation\citep{perez2018film}, which conditions the feature maps on the diffusion-time embedding. Spatial resolution is reduced only along the physical spatial dimensions, while the PDE time dimension is preserved throughout the encoder-decoder hierarchy. Thus, downsampling operates along $X$ for the one-dimensional spatial systems and along $(X,Y)$ for the two-dimensional spatial systems.

For the one-dimensional FitzHugh-Nagumo and Burgers systems, we use a base width of 128 channels with stage multipliers $(1,2,4,8)$. The encoder contains $(4,4,4)$ residual blocks across its three stages, the bottleneck contains two residual blocks, and the decoder mirrors the encoder with $(4,4,4)$ blocks. We use a dropout of $0.05$. Dense spatial attention \citep{vaswani2017attention} is used at all attention stages, with 4 heads of dimension 64 and a maximum token budget of $32,768$.

For the two-dimensional Darcy and Rayleigh-B\'enard convection systems, we use a base width of 64 channels and the same stage multipliers $(1,2,4,8)$. The encoder contains $(3,3,6)$ residual blocks, the bottleneck contains six residual blocks, and the decoder contains $(6,3,3)$ residual blocks from low to high resolution. We use a dropout rate of $0.05$ throughout the network. At the high-resolution stages $\{\mathrm{enc}_1,\mathrm{enc_2},\mathrm{dec_2},\mathrm{dec_1}\}$, spatial interactions are modeled using Transolver-style slice attention~\cite{wu2024transolver} with 128 learned slices of dimension 64. Dense spatial self-attention is used at $\{\mathrm{enc_3},\mathrm{mid},\mathrm{dec_3}\}$, again with 4 heads of dimension 64 and a maximum token budget of $32,768$.

Temporal self-attention is applied along the PDE time dimension at fixed spatial locations at $\{\mathrm{enc_3},\mathrm{mid},\mathrm{dec_3}\}$ with a maximum token budget of $8,388,608$. ChronoSync and ERDM-Joint use causal temporal attention, so that a feature at a given PDE time step attends only to the same or preceding time steps. M2PDE and M2PDE-AR use bidirectional temporal attention, which attends across the complete temporal block. The U-Net configurations are summarized in Table \ref{tab:unet_backbones}.

\begin{table}[ht]
\centering
\caption{U-Net backbone configurations used for ChronoSync, M2PDE, M2PDE-AR, and ERDM-Joint on all the case studies.}
\label{tab:unet_backbones}
\small
\begin{tabular}{lcc}
\toprule
\textbf{Configuration} &
\textbf{FHN/Burgers} &
\textbf{Darcy/RBC} \\
\midrule
Base channels & 128 & 64 \\
Stage multipliers & $(1,2,4,8)$ & $(1,2,4,8)$ \\
Feature widths & $(128,256,512,1024)$ & $(64,128,256,512)$ \\
Encoder blocks & $(4,4,4)$ & $(3,3,6)$ \\
Bottleneck blocks & 2 & 6 \\
Decoder blocks & $(4,4,4)$ & $(6,3,3)$ \\
Dropout & $0.05$ & $0.05$ \\
Attention heads & 4 & 4 \\
Attention head dim. & 64 & 64 \\
Transolver stages & None & $\mathrm{enc_1}$, $\mathrm{enc_2}$, $\mathrm{dec_2}$, $\mathrm{dec_1}$ \\
Number of slices & -- & 128 \\
Slice dimension & -- & 64 \\
Dense spatial attention & All stages & $\mathrm{enc_3}$, $\mathrm{mid}$, $\mathrm{dec_3}$ \\
Dense spatial token limit & $32,768$ & $32,768$ \\
Temporal attention stages & $\mathrm{enc_3}$, $\mathrm{mid}$, $\mathrm{dec_3}$ & $\mathrm{enc_3}$, $\mathrm{mid}$, $\mathrm{dec_3}$ \\
Temporal token limit & $8,388,608$ & $8,388,608$ \\
\bottomrule
\end{tabular}
\end{table}

\subsection{GenCP-AR}

Following the original GenCP, GenCP-AR uses a Convolutional Neural Operator (CNO) backbone for each conditional flow model \citep{raonic2023convolutional}. The backbone follows an operator U-Net structure with a lifting layer, 4 encoder and decoder levels, skip connections between matching resolutions, residual blocks at each resolution, a deeper residual bottleneck, and a final projection layer. The flow time $\tau$ is encoded using a sinusoidal embedding of dimension 128 and injected throughout the CNO using FiLM modulation. We use one residual block per encoder resolution and 6 residual blocks at the bottleneck, and the input and output channels are adapted to each case study.

For the one-dimensional FitzHugh-Nagumo and Burgers systems, we use 4 CNO levels with channel multiplier 32, giving feature
widths $(16,32,64,128,256)$. Dense spatial attention is used at $\{\mathrm{enc}_1,\mathrm{enc}_2,\mathrm{enc}_3,
\mathrm{mid},\mathrm{dec}_3,\mathrm{dec}_2,
\mathrm{dec}_1\}$, and dense temporal attention at $\{\mathrm{enc}_3,\mathrm{mid},\mathrm{dec}_3\}$.
Both attention mechanisms use 4 heads with head dimension 32, with spatial and temporal token limits $32,768$ and $8,388,608$ respectively. Temporal attention is causal along the PDE time dimension, and no Transolver-style spatial attention is used for these systems.

For the two-dimensional Darcy and Rayleigh-B\'enard convection systems, we use the same 4-level CNO hierarchy with channel multiplier 64, giving feature widths $(32,64,128,256,512)$. At the high-resolution stages $\{\mathrm{enc}_1,\mathrm{enc}_2,\mathrm{dec}_2, \mathrm{dec}_1\}$, spatial attention is replaced by Transolver-style slice attention with 64 learned slices of dimension 32; dense spatial and temporal attention are applied at $\{\mathrm{enc}_3,\mathrm{mid},\mathrm{dec}_3\}$. All attention modules use 4 heads of dimension 32, with the same token limits as above. The CNO configurations are summarized in Table \ref{tab:gencp_cno_backbone}.

\begin{table}[ht]
\centering
\caption{CNO backbone configurations used by GenCP-AR.}
\label{tab:gencp_cno_backbone}
\small
\begin{tabular}{lcc}
\toprule
\textbf{Configuration} &
\textbf{FHN/Burgers} &
\textbf{Darcy/RBC} \\
\midrule
CNO levels & 4 & 4 \\
Channel multiplier & 32 & 64 \\
Feature widths & $(16,32,64,128,256)$ &
$(32,64,128,256,512)$ \\
Residual blocks per level & 1 & 1 \\
Bottleneck residual blocks & 6 & 6 \\
Transolver stages & None & $\mathrm{enc_1}$, $\mathrm{enc_2}$, $\mathrm{dec_2}$, $\mathrm{dec_1}$ \\
Attention heads & 4 & 4 \\
Attention head dim. & 32 & 32 \\
Number of slices & -- & 64 \\
Slice dimension & -- & 32 \\
Dense spatial attention & All stages & $\mathrm{enc_3}$, $\mathrm{mid}$, $\mathrm{dec_3}$ \\
Dense spatial token limit & $32,768$ & $32,768$ \\
Temporal attention stages & $\mathrm{enc_3}$, $\mathrm{mid}$, $\mathrm{dec_3}$ & $\mathrm{enc_3}$, $\mathrm{mid}$, $\mathrm{dec_3}$ \\
Temporal token limit & $8,388,608$ & $8,388,608$ \\
\bottomrule
\end{tabular}
\end{table}

\subsection{FNO-AR-Joint}\label{app:}

FNO-AR-Joint is the deterministic autoregressive Fourier neural operator described in Appendix~\ref{app:benchmarks_fnoarjoint}, trained directly on coupled trajectories with temporal bundling and pushforward training~\citep{brandstetter2022message}. At each autoregressive step, the model receives the preceding $F_{\mathrm{h}}$ PDE time frames of all the physical fields and jointly predicts the next $F_{\mathrm{h}}$ frames, which are appended to the rollout and used as history for the next autoregressive step. For each case study, $F_{\mathrm{h}}$ equals the window length $W$ used by the other methods. The FNO backbone differs between the one- and two-dimensional systems, as described below.

For FitzHugh-Nagumo and Burgers, we use a one-dimensional FNO over the spatial dimension. The autoregressive history of all fields is flattened into the channel dimension and concatenated with the normalized spatial coordinate. The lifted representation is processed by 4 Fourier layers and projected to jointly predict all physical fields over the next $F_{\mathrm{h}}$ frames.

For Darcy and Rayleigh-B\'enard convection, we use a two-dimensional FNO augmented with a temporal encoder. The autoregressive field histories and case-specific conditioning variables are first encoded along PDE time by a lightweight temporal Conv1D network. The resulting temporal features are flattened into channels, concatenated with normalized spatial coordinates, and processed by 4 two-dimensional Fourier blocks, each combining global spectral mixing with local and pointwise spatial operations. The final projection jointly predicts all physical fields over the next $F_{\mathrm{h}}$ frames. The FNO architecture configurations are summarized in Table \ref{tab:fno_ar_backbone}.

\begin{table}[ht]
\centering
\caption{FNO-AR-Joint backbone configurations.}
\label{tab:fno_ar_backbone}
\small
\begin{tabular}{lcc}
\toprule
\textbf{Configuration} &
\textbf{FHN/Burgers} &
\textbf{Darcy/RBC} \\
\midrule
Spatial operator & FNO1D & FNO2D \\
Latent FNO width & 128 & 128 \\
Fourier layers & 4 & 4 \\
Retained modes & 16 & $16\times16$ \\
Coordinate channels & $x$ & $(x,y)$ \\
Explicit temporal encoder & No & Yes \\
Temporal encoder width & -- & 32 \\
Temporal encoder layers & -- & 2 \\
Temporal kernel size & -- & 3 \\
Temporal MLP ratio & -- & 2 \\
FNO local convolution & -- & $3\times3$ \\
FNO channel MLP ratio & -- & 4 \\
FNO dropout & -- & 0.05 \\
Output projection expansion & $4\times$ & $4\times$ \\
\bottomrule
\end{tabular}
\end{table}

\section{Training and Inference Settings}\label{app:training_inference}

\subsection{Training settings}

Table \ref{tab:training_settings} reports the training settings for ChronoSync and all baselines. For a given case study, all methods use the same temporal window length $W$ and the same number of training trajectories (Table~\ref{tab:datasets}). ChronoSync and ERDM-Joint share the ERDM training procedure of Section~\ref{sec:erdms}. ChronoSync trains one conditional ERDM per field on the decoupled data, whereas ERDM-Joint trains a single ERDM on the coupled data.

\begin{table*}[ht]
\centering
\caption{
Training settings for all methods. When a setting differs across case studies, values are reported in the order
FitzHugh-Nagumo / Burgers / Darcy / Rayleigh-B\'enard; a single value indicates that the same setting is used for all case studies. The effective batch size includes data-parallel workers and gradient accumulation.
}
\label{tab:training_settings}

\small
\setlength{\tabcolsep}{3.5pt}
\renewcommand{\arraystretch}{1.15}

\begin{tabularx}{\textwidth}{
@{}
>{\raggedright\arraybackslash}p{0.18\textwidth}
>{\centering\arraybackslash}X
>{\centering\arraybackslash}X
>{\centering\arraybackslash}X
>{\centering\arraybackslash}X
@{}
}
\toprule
\textbf{Training setting}
&
\textbf{ChronoSync/ERDM-Joint}
&
\textbf{M2PDE/M2PDE-AR}
&
\textbf{GenCP-AR}
&
\textbf{FNO-AR-Joint}
\\
\midrule

Optimizer
& AdamW & AdamW & AdamW & AdamW \\

Learning rate
& $1\times10^{-4}$ & $1\times10^{-4}$ & $2\times10^{-4}$ & $1\times10^{-3}$ \\

Weight decay
& $1\times10^{-4}$ & $1\times10^{-4}$ & \Centerstack[c]{Default\\GenCP} & $1\times10^{-4}$ \\

Effective batch size
& 32 & 32 & 32/32/16/16 & 32 \\

Precision
& bf16-mixed & bf16-mixed & bf16-mixed & bf16-mixed \\

LR schedule
& Cosine & Cosine & Cosine & Cosine \\

\midrule

Temporal window/history
& 16/50/10/55
& \Centerstack[c]{16/50/10/55\\(only M2PDE-AR)}
& 16/50/10/55
& 16/50/10/55 \\

Prediction block size
& 16/50/10/55
& \Centerstack[c]{16/50/10/55\\(only M2PDE-AR)}
& 16/50/10/55
& 16/50/10/55 \\

\midrule

Diffusion/flow steps
& Continuous $\tau^*$ & 1000 DDPM & 10 flow & -- \\

Pushforward probability
& -- & -- & -- & 0.5 \\

\bottomrule
\end{tabularx}

\vspace{2pt}
\parbox{\textwidth}{\footnotesize
*For ChronoSync and ERDM-Joint, diffusion time is sampled as $\tau \sim \mathbb{U}[0,1)$ during training (Section~\ref{sec:erdms}), and noise-schedule settings follow \cite{cachay2025elucidated}: 
$\sigma_{\min}=0.002$, $\sigma_{\max}=80$, $\rho=-10$, $\sigma_{\mathrm{data}}=1$, $P_{\mathrm{mean}}=0.5$, and $P_{\mathrm{std}}=1.2$}
\end{table*}

\subsection{Inference settings}

Inference settings used for the reported results are summarized in Table \ref{tab:inference_settings}. Unless otherwise stated, rolling methods use the same temporal window at training and inference. The first $W$ frames are provided as initial context, after which predictions are generated autoregressively over the remaining PDE time horizon.

\begin{table*}[ht]
\centering
\caption{
Inference settings used for ChronoSync and the benchmark methods. When values vary across case studies, they are reported in the order FitzHugh-Nagumo / Burgers / Darcy / Rayleigh-B\'enard.
}
\label{tab:inference_settings}

\small
\setlength{\tabcolsep}{3.5pt}
\renewcommand{\arraystretch}{1.15}

\begin{tabularx}{\textwidth}{
@{}
>{\raggedright\arraybackslash}p{0.18\textwidth}
>{\centering\arraybackslash}X
>{\centering\arraybackslash}X
>{\centering\arraybackslash}X
>{\centering\arraybackslash}X
@{}
}
\toprule
\textbf{Inference setting}
&
\textbf{ChronoSync/ERDM-Joint}
&
\textbf{M2PDE/M2PDE-AR}
&
\textbf{GenCP-AR}
&
\textbf{FNO-AR-Joint}
\\
\midrule

Sampler
& Heun
& DDPM
& Flow solver
& Deterministic
\\

Sampling steps
& 32
& 1000
& 10
& --
\\

Window length $W$
& 16/50/10/55
& \Centerstack[c]{16/50/10/55\\for M2PDE-AR}
& 16/50/10/55
& 16/50/10/55
\\


Provided initial context
& $W$
& \Centerstack[c]{$W$\\for M2PDE-AR}
& $W$
& $W$
\\

$\kappa$
& 0.25
& --
& --
& --
\\

Bootstrap rollouts $n_{\mathrm{boot}}^{\mathrm{roll}}$
& 1
& --
& --
& --
\\


\bottomrule
\end{tabularx}
\end{table*}

\section{Inference cost}
\label{app:inference_cost}

Table \ref{tab:rbc_inference_cost} presents the wall clock time and peak GPU memory required to generate 55 frames for a batch of 5 Rayleigh-B\'enard trajectories. All methods run at $W = 55$ on one GPU. ChronoSync, M2PDE-AR, and ERDM-Joint share the same U-Net backbone (Appendix \ref{app:arch1}). As such, their peak memory is similar. Reducing the number of Heun steps from 32 to 5 makes ChronoSync about $7\times$ faster at comparable accuracy. GenCP-AR is the fastest method but requires about $3\times$ more memory and has higher errors.

\begin{table}[ht]
\centering
\caption{\textcolor{black}{Inference cost on Rayleigh-B\'enard convection ($W = 55$, batch of 5 trajectories, 55 committed frames) and change in relative $\ell_2$ error with respect to ChronoSync with 32 Heun steps (Table \ref{tab:main_rell2}). Positive values indicate higher error and negative values indicate lower error.}}
\label{tab:rbc_inference_cost}
\footnotesize
\setlength{\tabcolsep}{3pt}
\renewcommand{\arraystretch}{1.15}

\begin{tabular}{@{}llcccccc@{}}
\toprule
& & &
\multicolumn{2}{c}{Wall-clock (s)} &
&
\multicolumn{2}{c}{$\Delta$ rel.\ $\ell_2$ error (\%)}
\\
\cmidrule(lr){4-5}
\cmidrule(lr){7-8}
Training data
& Method
& Steps
& Total
& Per frame
& Peak memory (GiB)
& $T$
& $(u_x,u_y)$
\\
\midrule

\multirow{4}{*}{Decoupled}
& M2PDE-AR$^*$
& 1000
& 862.26
& 15.68
& 9.82
& $+155.4$
& $+249.3$
\\

& GenCP-AR$^*$
& 10
& 41.67
& 0.75
& 34.13
& $+118.9$
& $+205.5$
\\

& \textbf{ChronoSync (Ours)}
& 32
& 2989.78
& 54.35
& 10.64
& $0.0$
& $0.0$
\\

& \textbf{ChronoSync (Ours)}
& 5
& 428.9
& 7.79
& 10.64
& $-4.05$
& $+5.5$
\\

\midrule

Coupled
& ERDM-Joint
& 32
& 749.9
& 13.63
& 9.90
& $+71.6$
& $+107.37$
\\

\bottomrule
\end{tabular}

\vspace{3pt}

\parbox{\linewidth}{\footnotesize
Steps denotes Heun steps (ChronoSync, ERDM-Joint), DDPM steps (M2PDE-AR), or flow steps (GenCP-AR). Accuracy changes are computed from the 16 sample stress-test set errors in Table \ref{tab:main_rell2}. FNO-AR-Joint, a deterministic operator with one forward pass per block, is not included.\\
$*$: Autoregressive extensions of M2PDE and GenCP to handle long time horizons.
}
\end{table}

\section{Additional Results}

This appendix complements the Experiments section with qualitative comparisons for all four case studies, rollout errors over PDE time the for one-dimensional systems, the field-wise conditional-to-oracle gap recovered by each method, and additional details on the out-of-distribution time-extrapolation test for Rayleigh-B\'enard convection. Throughout, M2PDE-AR, GenCP-AR, and ChronoSync are trained only on the decoupled conditional trajectories, whereas ERDM-Joint and FNO-AR-Joint are coupled-data oracles trained directly on coupled trajectories.

\subsection{Spatio-temporal plots}

\begin{figure}[ht]
    \centering
    \includegraphics[width=\textwidth]
    {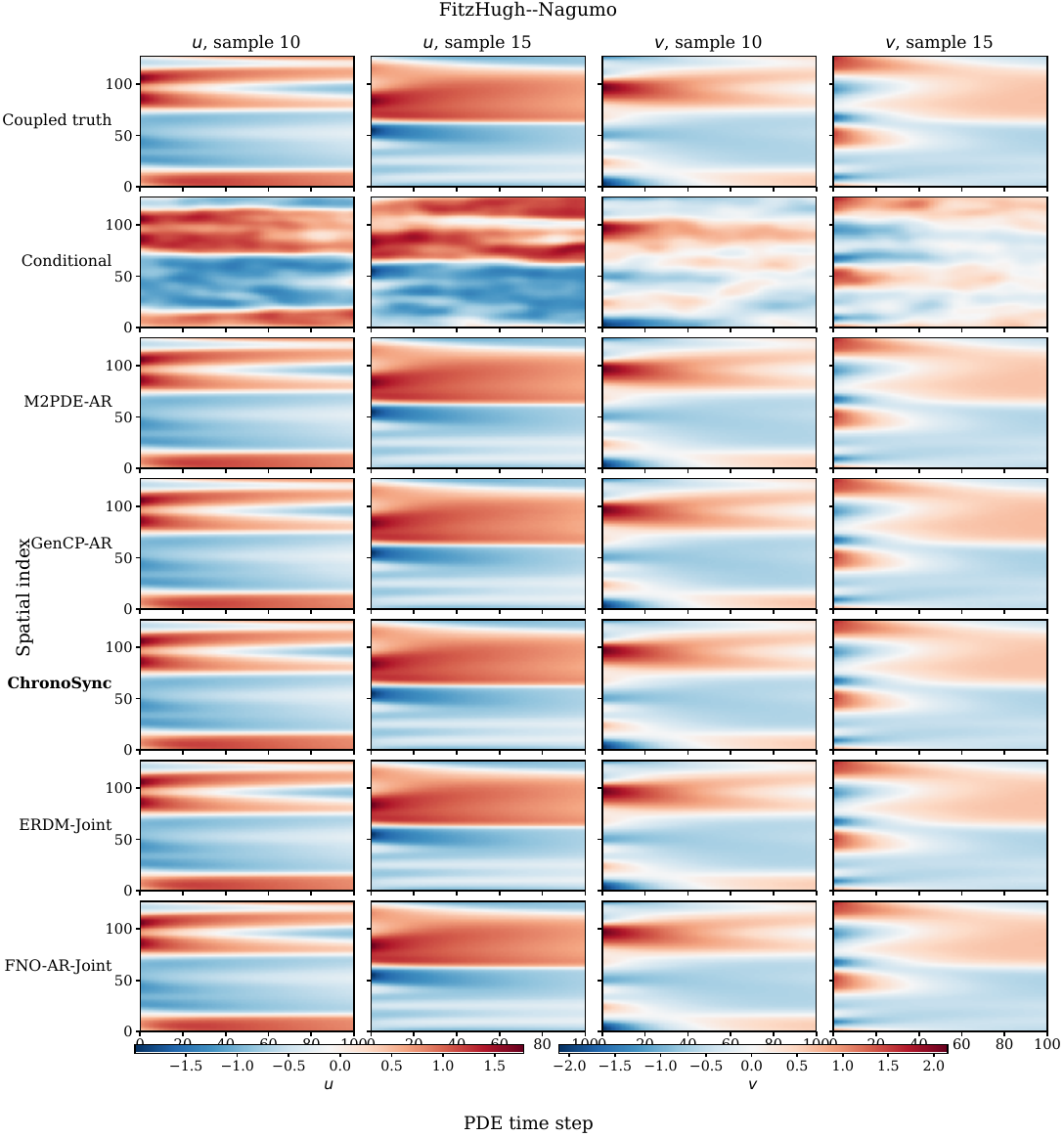}
    \caption{
    Spatio-temporal comparison for the FitzHugh-Nagumo system on two representative test samples. Rows show the coupled reference, conditional trajectories, M2PDE-AR, GenCP-AR, ChronoSync, ERDM-Joint, and FNO-AR-Joint. Columns show the two state variables $u$ and $v$.
    }
    \label{fig:fhn_spatiotemporal}
\end{figure}

\begin{figure}[ht]
    \centering
    \includegraphics[width=\textwidth]
    {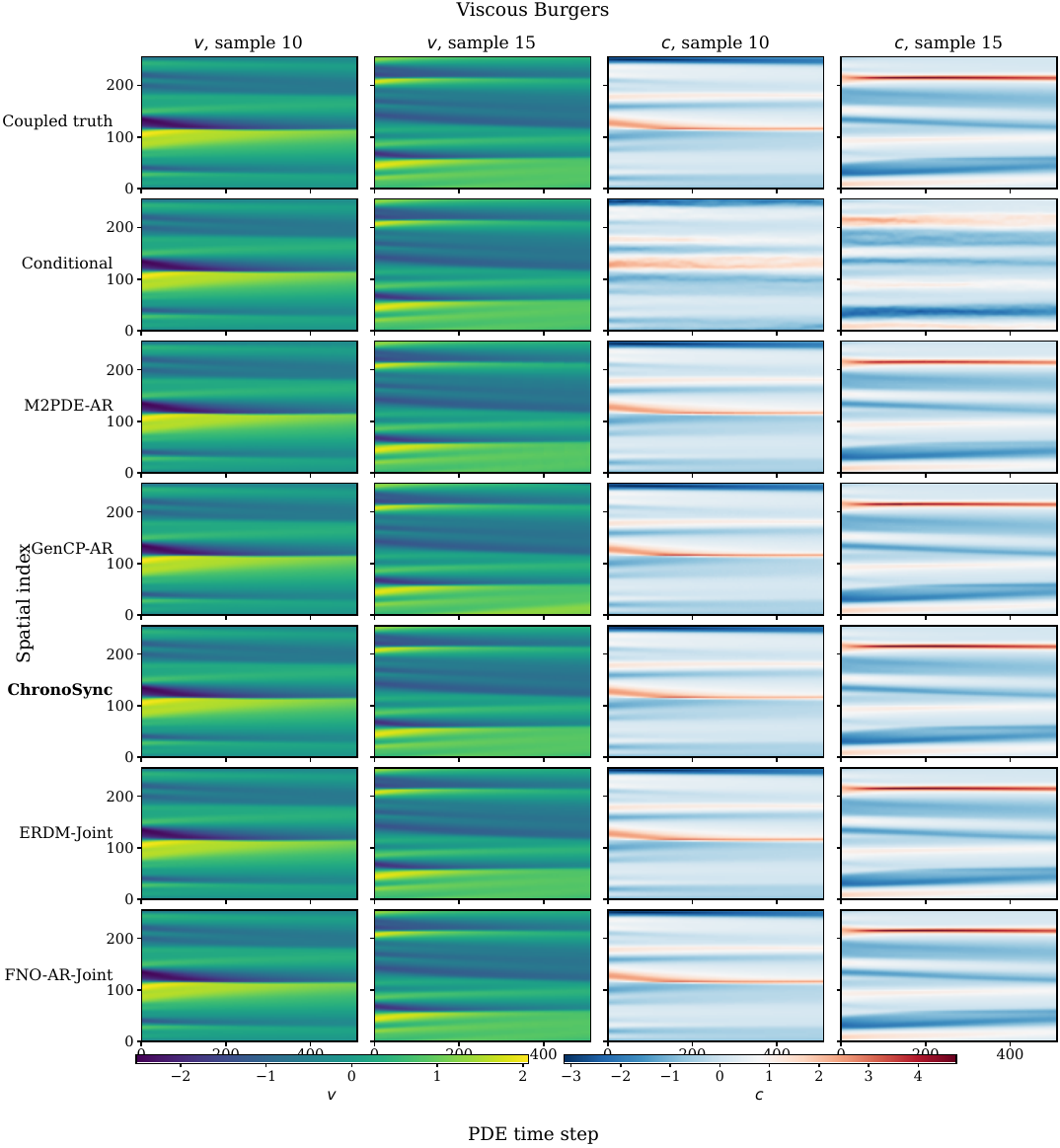}
    \caption{
    Spatio-temporal comparison for the viscous Burgers system on two representative test samples. Rows show the coupled reference, conditional trajectories, M2PDE-AR, GenCP-AR, ChronoSync, ERDM-Joint, and FNO-AR-Joint. Columns show the velocity field $v$ and concentration field
    $c$.
    }
    \label{fig:burgers_spatiotemporal}
\end{figure}

Figures \ref{fig:fhn_spatiotemporal} and \ref{fig:burgers_spatiotemporal}
compare representative spatio-temporal trajectories of two test samples for the FitzHugh-Nagumo and Burgers systems, respectively, across the decoupled data methods and coupled-data oracles, with the coupled reference shown for comparison.

\begin{figure}[t]
    \centering
    \includegraphics[width=\textwidth]
    {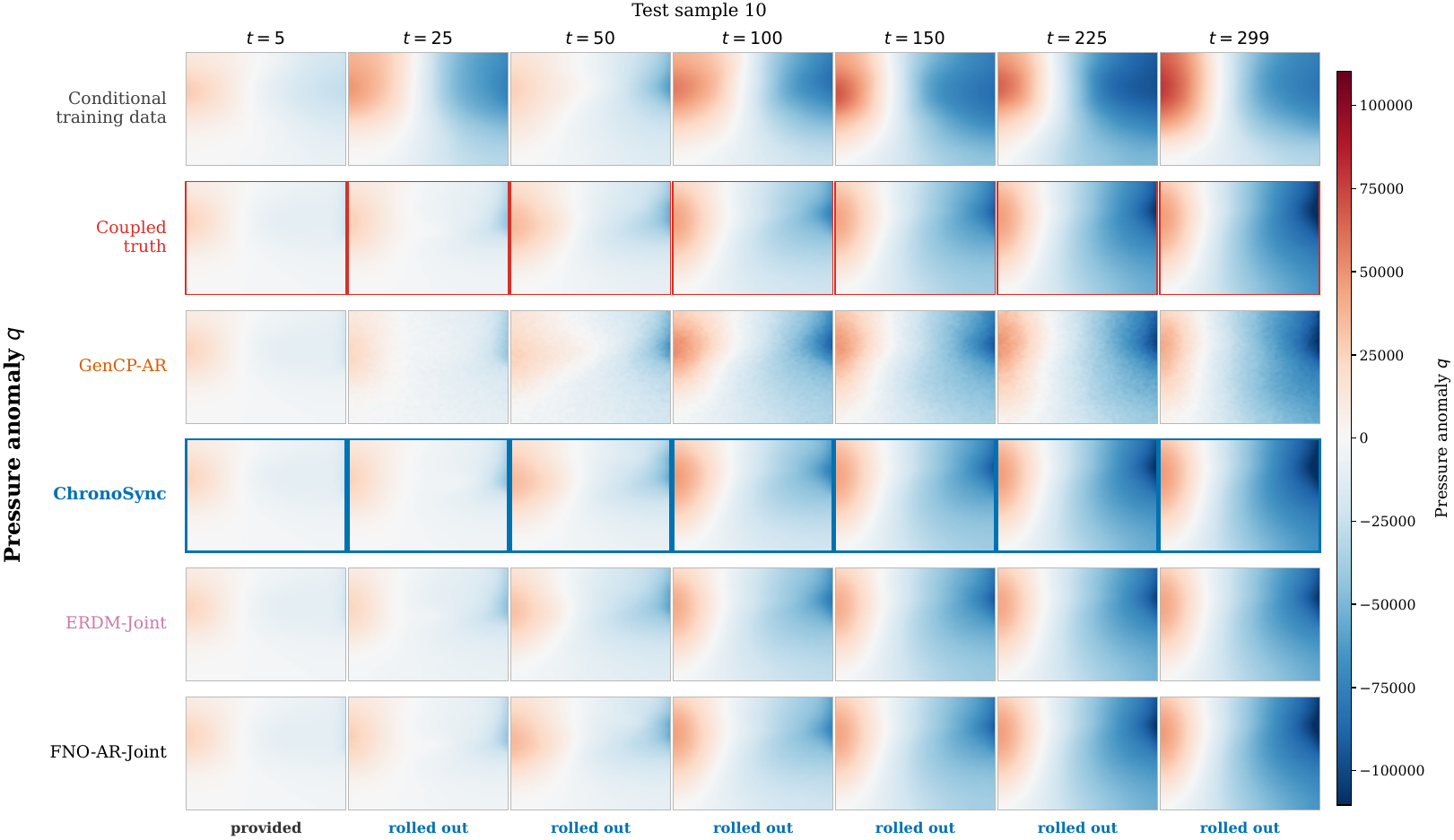}
    \caption{Darcy transport system, test sample 10: pressure anomaly $q$ at selected PDE times.}
    \label{fig:darcy_sample0_q}
\end{figure}

\begin{figure}[t]
    \centering
    \includegraphics[width=\textwidth]
    {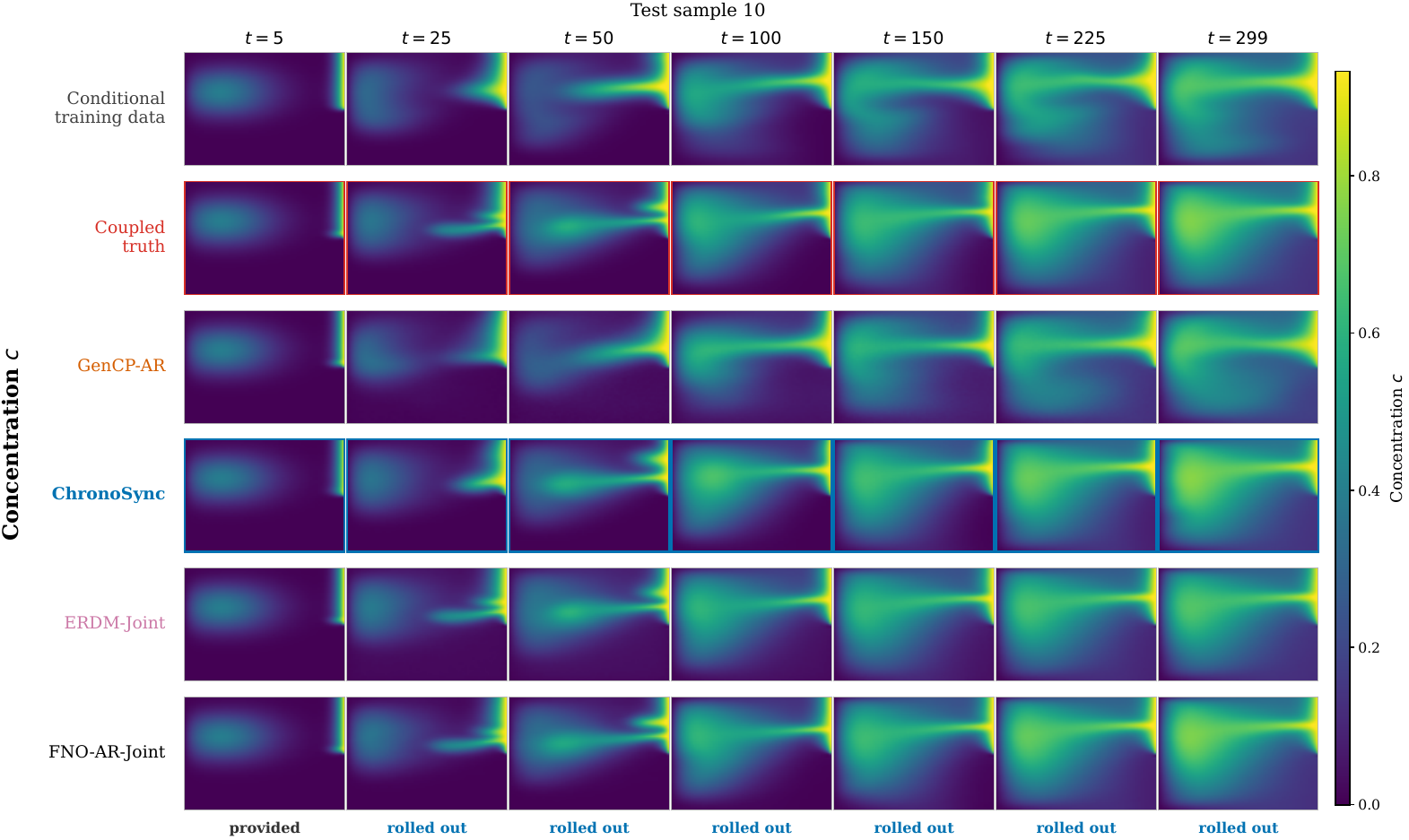}
    \caption{
    Darcy transport system, test sample 10: concentration $c$ at selected
    PDE times.}
    \label{fig:darcy_sample0_c}
\end{figure}

\begin{figure}[t]
    \centering
    \includegraphics[width=\textwidth]
    {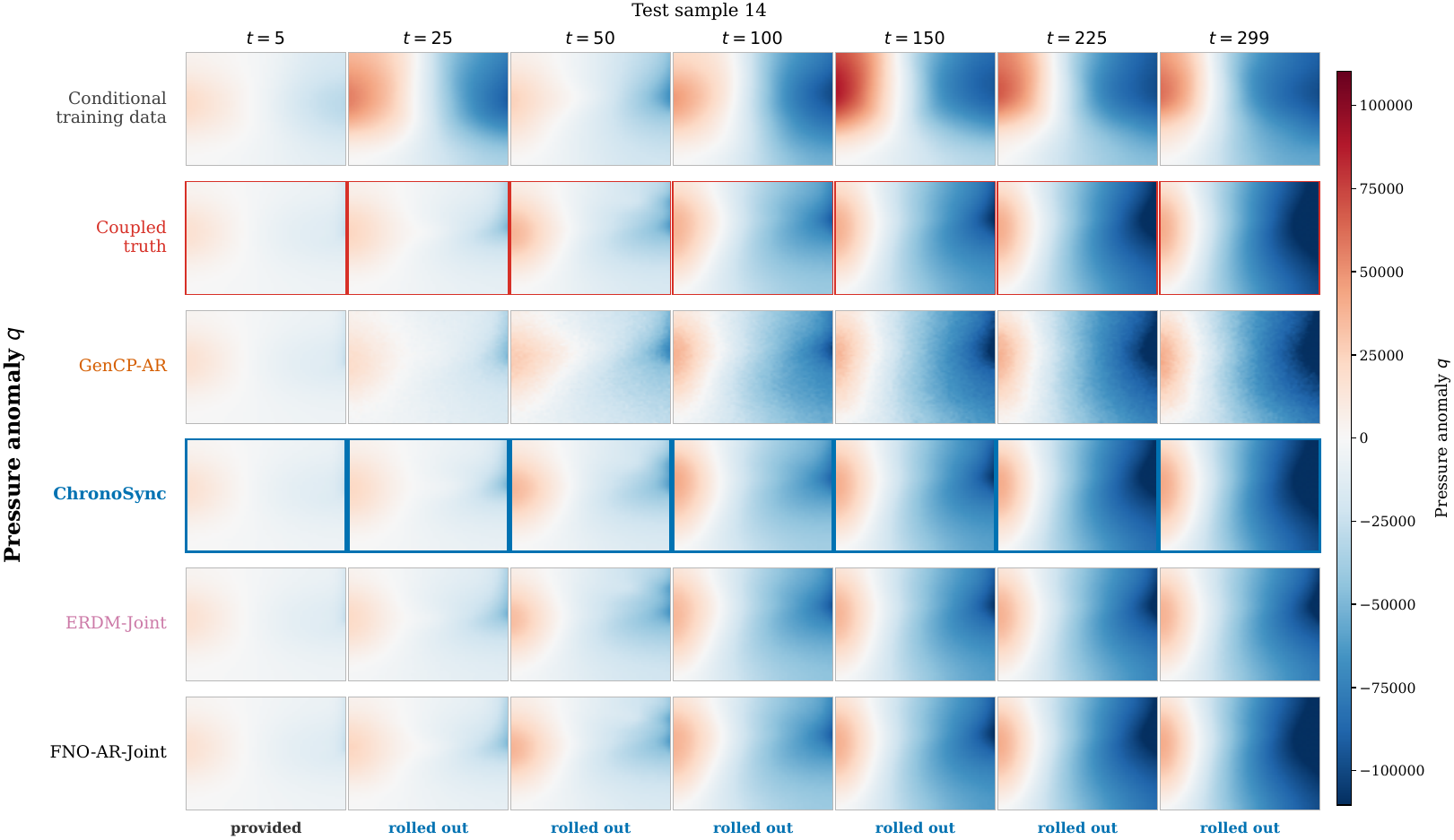}
    \caption{
    Darcy transport system, test sample 14: pressure anomaly $q$ at selected PDE times.}
    \label{fig:darcy_sample1_q}
\end{figure}

\begin{figure}[t]
    \centering
    \includegraphics[width=\textwidth]
    {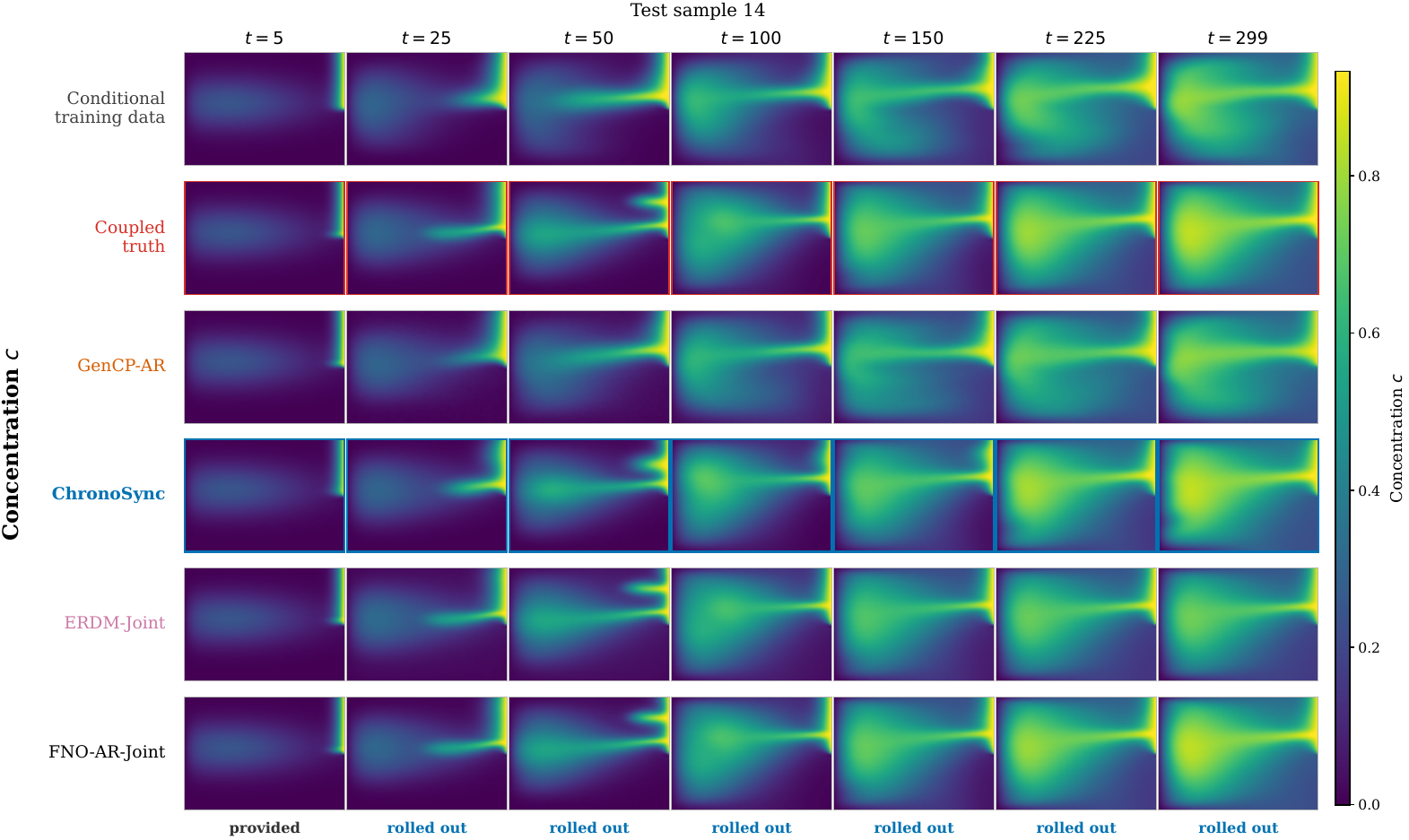}
    \caption{
    Darcy transport system, test sample 14: concentration $c$ at selected
    PDE times.}
    \label{fig:darcy_sample1_c}
\end{figure}

\begin{figure}[ht]
    \centering
    \includegraphics[width=\textwidth]
    {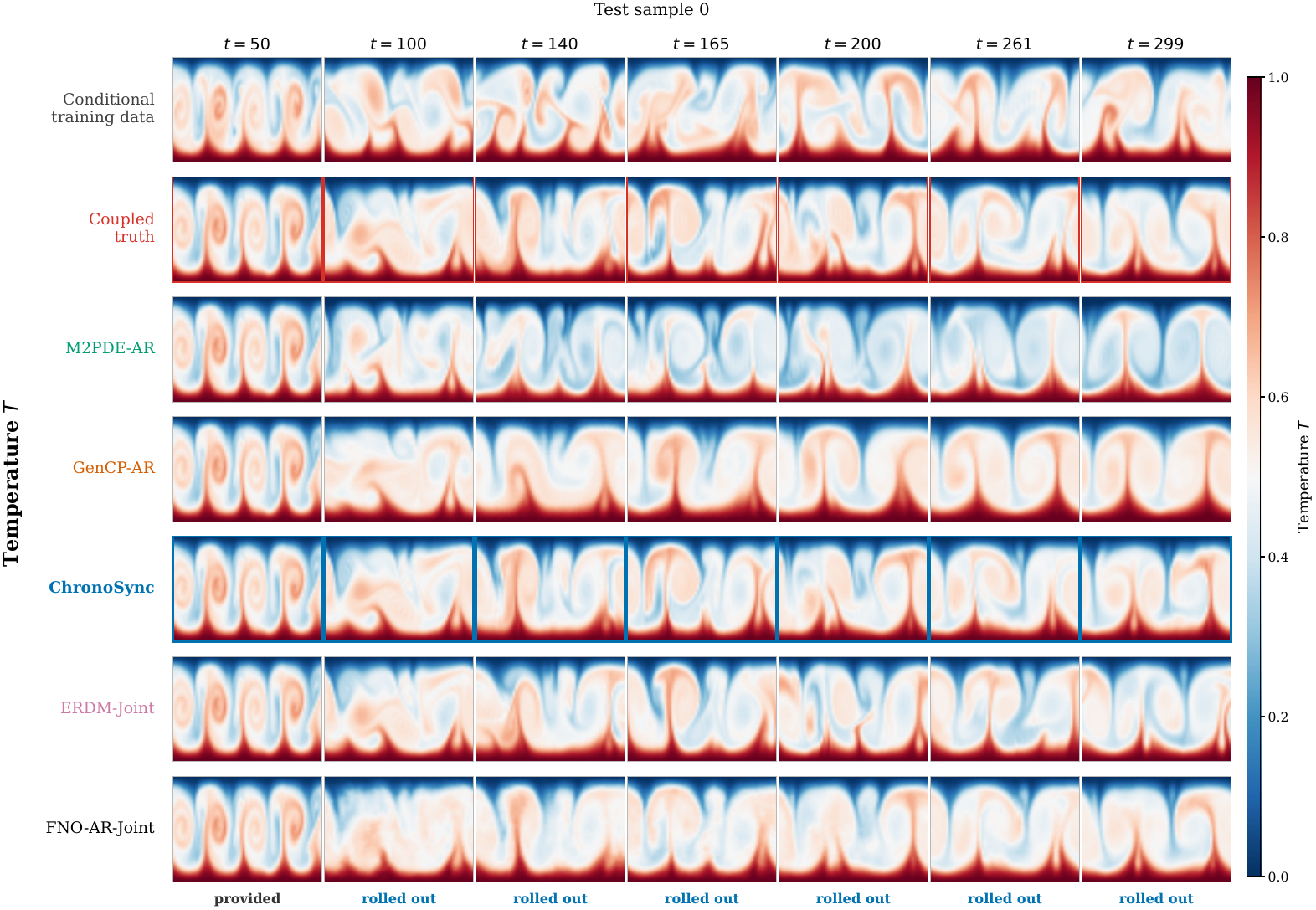}
    \caption{
    Rayleigh-B\'enard convection, test sample 0: temperature $T$ at selected PDE times.}
    \label{fig:rbc_sample0_T}
\end{figure}

\begin{figure}[ht]
    \centering
    \includegraphics[width=\textwidth]
    {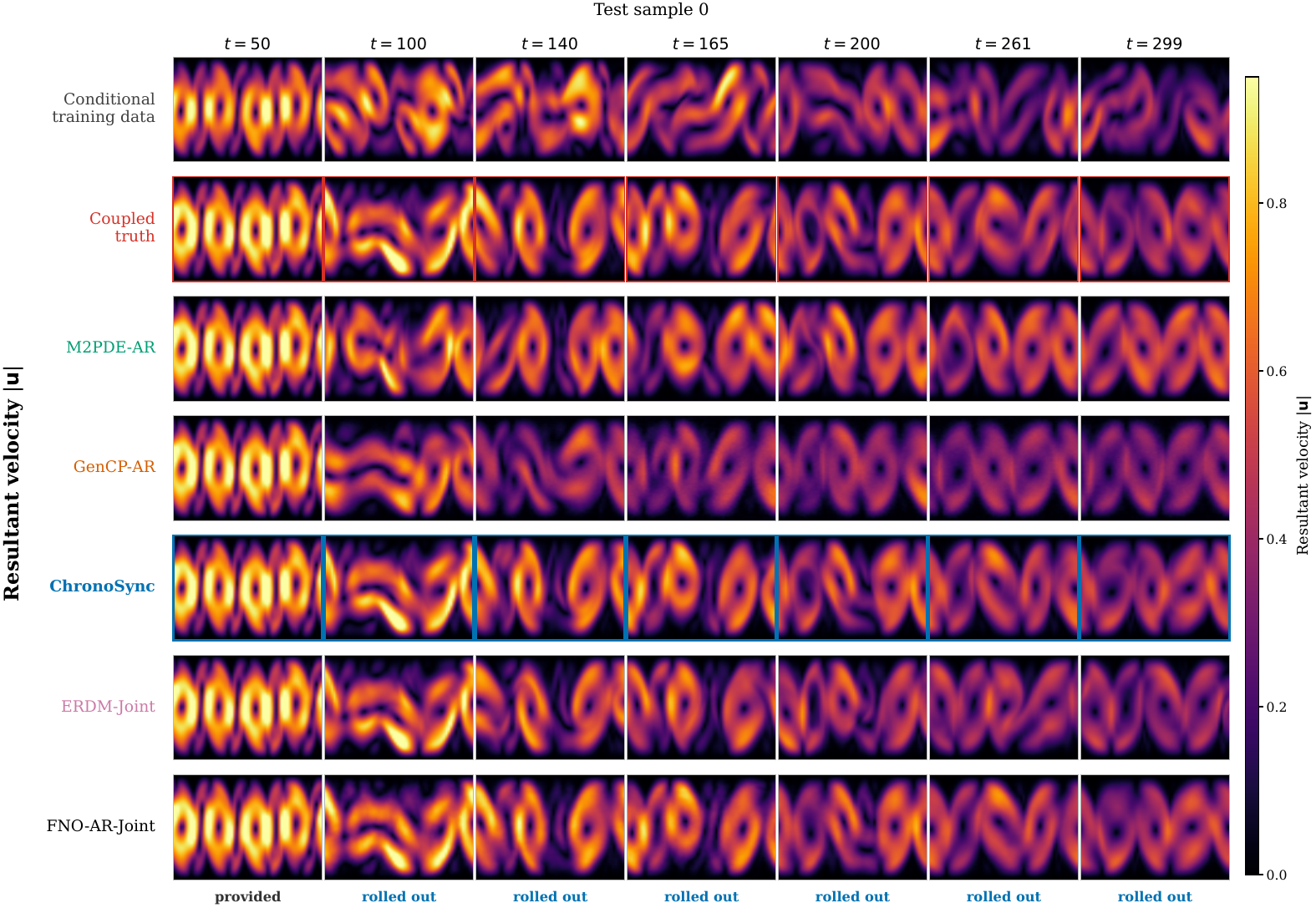}
    \caption{
    Rayleigh-B\'enard convection, test sample 0: resultant velocity magnitude $|\mathbf{u}|$ at selected PDE times.
    }
    \label{fig:rbc_sample0_u}
\end{figure}

\begin{figure}[ht]
    \centering
    \includegraphics[width=\textwidth]
    {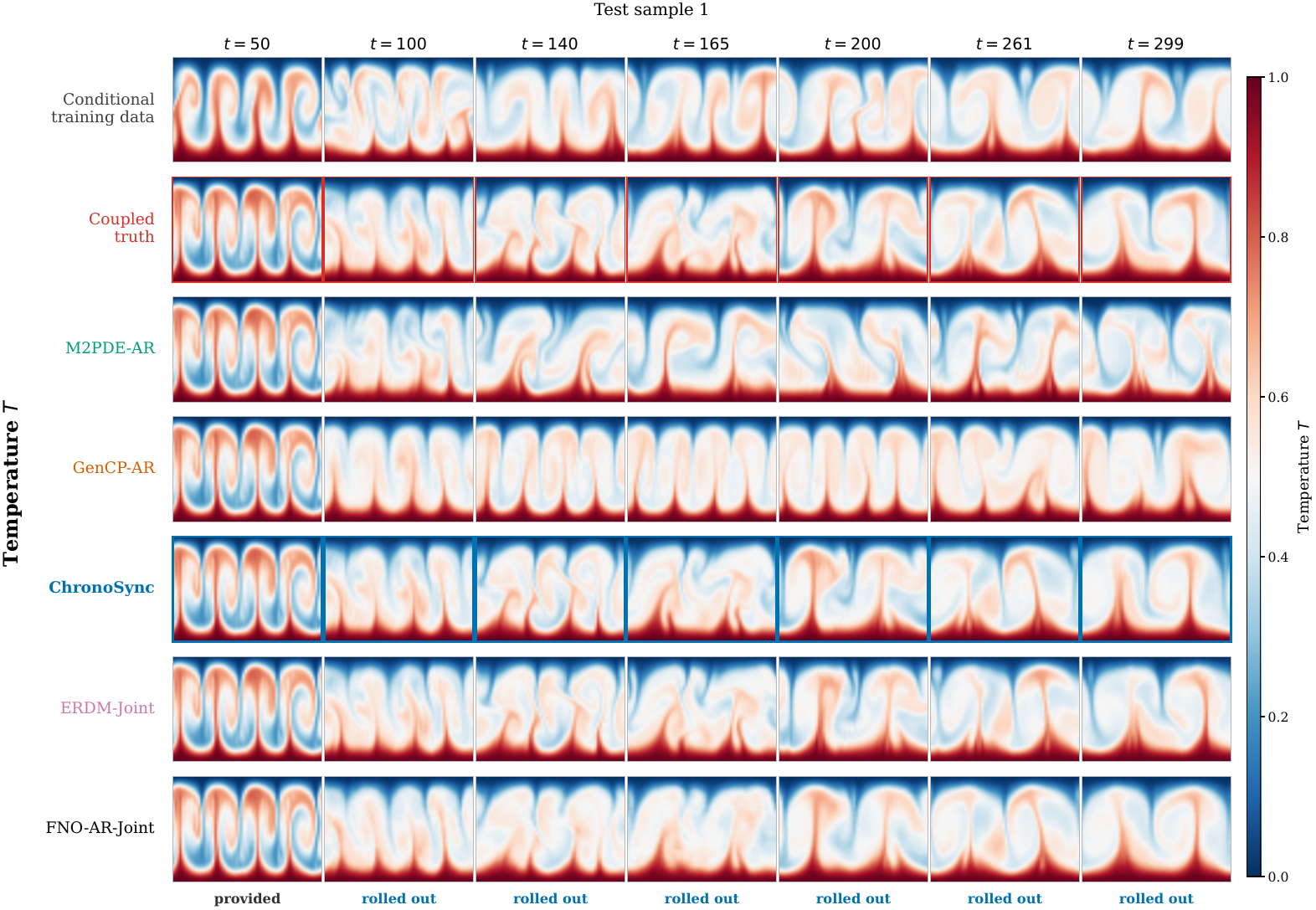}
    \caption{
    Rayleigh-B\'enard convection, test sample 1: temperature $T$ at selected PDE times.
    }
    \label{fig:rbc_sample1_T}
\end{figure}

\begin{figure}[ht]
    \centering
    \includegraphics[width=\textwidth]
    {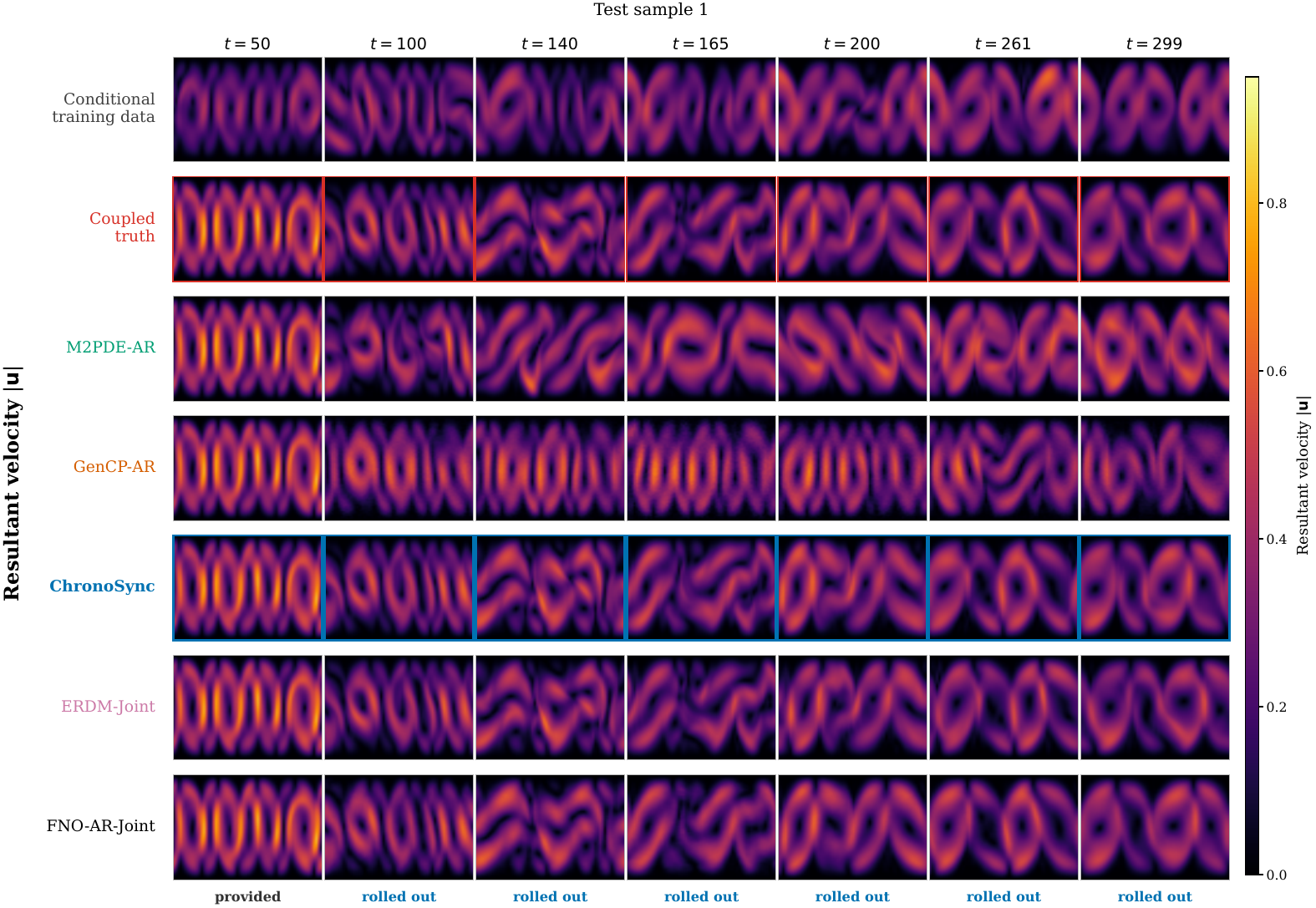}
    \caption{
    Rayleigh-B\'enard convection, test sample 1: resultant velocity magnitude $|\mathbf{u}|$ at selected PDE times.
    }
    \label{fig:rbc_sample1_u}
\end{figure}

Figures \ref{fig:darcy_sample0_q}, \ref{fig:darcy_sample0_c}, \ref{fig:darcy_sample1_q}, and \ref{fig:darcy_sample1_c} show spatial snapshots of the pressure anomaly $q$ and concentration $c$ at selected PDE times for two representative Darcy test samples. Figures \ref{fig:rbc_sample0_T}, \ref{fig:rbc_sample0_u}, \ref{fig:rbc_sample1_T}, and \ref{fig:rbc_sample1_u} show spatial snapshots of the temperature $T$ and the resultant velocity magnitude $|\mathbf{u}|$ at selected PDE times for two representative Rayleigh-B\'enard convection test samples. Each figure compares the coupled reference, conditional trajectories, decoupled-data methods (including ChronoSync) and coupled-data oracles.

\subsection{Rollout errors over PDE time: FitzHugh-Nagumo and Burgers}

\begin{figure}[ht]
    \centering
    \includegraphics[width=\linewidth]{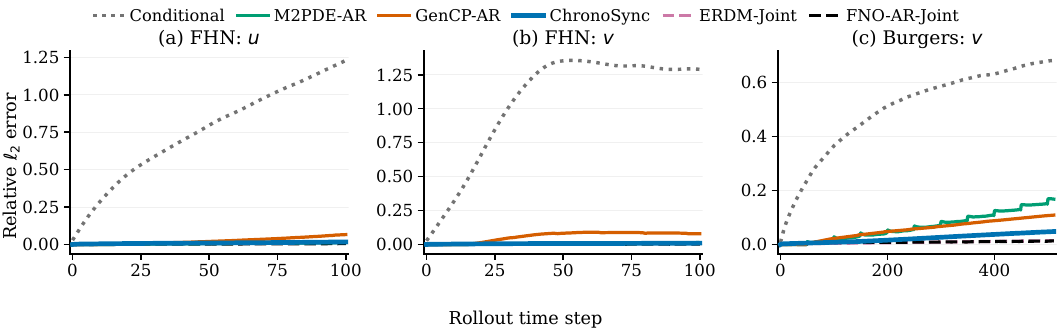}
    \caption{\textbf{Long-horizon rollout errors for FitzHugh-Nagumo and Burgers systems.} Relative $\ell_2$ error against the coupled reference as a function of PDE time for (a) FitzHugh-Nagumo $u$, (b) FitzHugh-Nagumo $v$, and (c) Burgers $c$. ChronoSync, M2PDE-AR, and GenCP-AR are trained only on decoupled conditional trajectories, whose errors are also shown, whereas ERDM-Joint and FNO-AR-Joint are trained directly on coupled trajectories.}
    \label{fig:timeErrFHNBurg}
\end{figure}

Figure \ref{fig:timeErrFHNBurg} reports the relative $\ell_2$ error as a function of PDE time for FitzHugh-Nagumo and Burgers, complementing the Darcy and Rayleigh-B\'enard rollout errors in Figure~\ref{fig:timeErr}

\subsection{Conditional-to-oracle gap recovered}

Table~\ref{tab:fieldwise_gap_recovered} reports, for each field, the percentage of the error gap between the conditional trajectories and FNO-AR-Joint that each method recovers, computed from the relative $\ell_2$ errors in Table~\ref{tab:main_rell2}. Averaged over all seven fields, ChronoSync recovers over $90\%$ of this gap.

\begin{table*}[ht]
\centering
\caption{Percentage of the conditional-to-coupled error gap recovered for each physical field (higher is better). Conditional trajectories define $0\%$, while FNO-AR-Joint defines $100\%$. Values are not clipped; negative values indicate performance worse than the conditional trajectories, and values above $100\%$ indicate performance exceeding FNO-AR-Joint. Bold denotes the best method trained without coupled trajectories, and italic indicates the second best.}
\label{tab:fieldwise_gap_recovered}

\footnotesize
\setlength{\tabcolsep}{2.8pt}
\renewcommand{\arraystretch}{1.15}

\begin{tabularx}{\textwidth}{
@{}
l
>{\raggedright\arraybackslash}X
ccccccc
@{}
}
\toprule

& &
\multicolumn{7}{c}{\textit{Increasing complexity} $\longrightarrow$}
\\[5pt]

& &
\multicolumn{2}{c}{FitzHugh-Nagumo}
& \multicolumn{1}{c}{Burgers}
& \multicolumn{2}{c}{Darcy transport}
& \multicolumn{2}{c}{Rayleigh-B\'enard}
\\

\cmidrule(lr){3-4}
\cmidrule(lr){5-5}
\cmidrule(lr){6-7}
\cmidrule(lr){8-9}

Training data
& Method
& $u$
& $v$
& $c$
& $c$
& $q$
& $T$
& $(u_x,u_y)$
\\
\midrule

\multirow{5}{*}{Decoupled}
& Conditional trajectories
& 0.0
& 0.0
& 0.0
& 0.0
& 0.0
& 0.0
& 0.0
\\

& M2PDE
& 98.6
& 99.2
& 75.2
& OOM$^\dagger$
& OOM$^\dagger$
& OOM$^\dagger$
& OOM$^\dagger$
\\

& M2PDE-AR$^*$
& $\mathbf{99.4}$
& $\mathit{99.6}$
& 81.4
& --
& --
& 18.8
& 26.1
\\

& GenCP-AR$^*$
& 96.7
& 94.3
& $\mathit{88.1}$
& $\mathit{4.7}$
& $\mathit{63.8}$
& $\mathit{35.8}$
& $\mathit{37.4}$
\\

& \textbf{ChronoSync (Ours)}
& $\mathit{99.1}$
& $\mathbf{99.7}$
& $\mathbf{96.5}$
& $\mathbf{70.8}$
& $\mathbf{94.7}$
& $\mathbf{91.9}$
& $\mathbf{90.5}$
\\

\midrule

\multirow{2}{*}{Coupled}
& ERDM-Joint
& 99.4
& 99.5
& 100.0
& 48.0
& 69.4
& 57.8
& 62.8
\\

& FNO-AR-Joint
& 100.0
& 100.0
& 100.0
& 100.0
& 100.0
& 100.0
& 100.0
\\

\bottomrule
\end{tabularx}

\vspace{3pt}

\parbox{\textwidth}{\footnotesize
For method $m$, field $f$, the recovered gap is $G_{m,f}=100 \frac{e_{\textrm{cond},f}-e_{m,f}}{e_{\textrm{cond},f}-e_{\textrm{FNO\text{-AR-}Joint},f}}$, where $e$ denotes the relative $\ell_2$ error.\\
$*$: Autoregressive extensions of M2PDE and GenCP to handle long time horizons.\\
$\dagger$: Out of GPU memory when processing all 300 time frames jointly. \\
$-$: M2PDE-AR diverges on Darcy transport (errors exceed those of the conditional trajectories).
}
\end{table*}

\subsection{OOD testing for time extrapolation: Rayleigh-B\'enard convection}

\begin{figure}[ht]
    \centering
    \includegraphics[width=\linewidth]{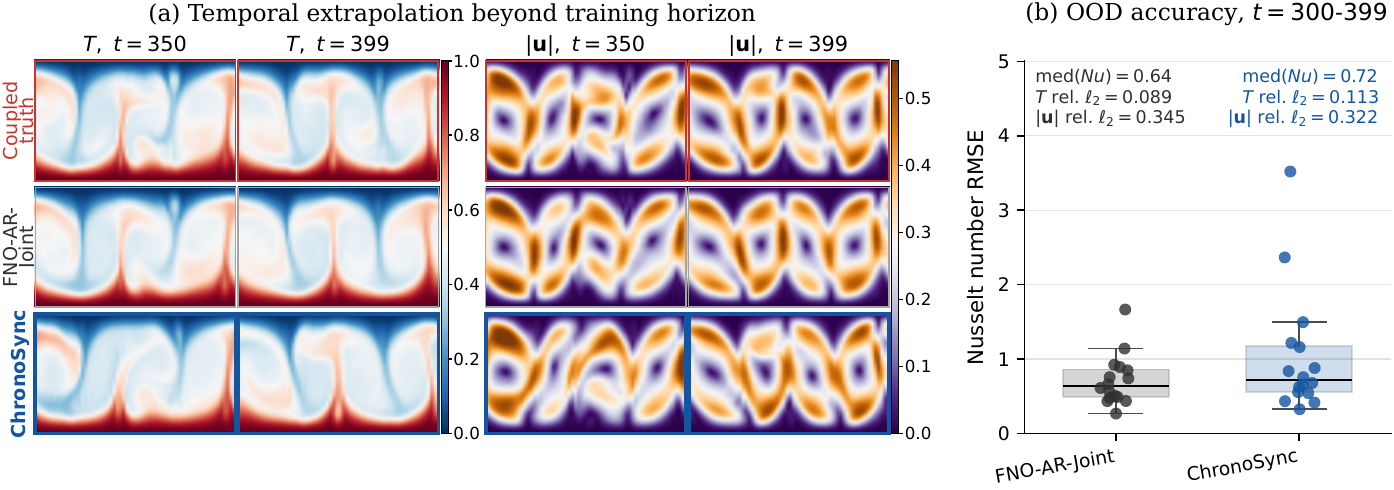}
    \caption{\textbf{Temporal extrapolation beyond the Rayleigh–B\'enard training horizon.} (a) Coupled reference, FNO-AR-Joint, and ChronoSync predictions of temperature T and resultant velocity $|\mathbf{u}|$ at $t = 350$ and $t = 399$, beyond the 300 frames training horizon. (b) Out-of-distribution accuracy over $t\in[300,399]$, reported as Nusselt-number RMSE and relative $\ell_2$ errors for temperature and velocities. ChronoSync remains close to the coupled data FNO-AR-Joint oracle despite being trained only on decoupled conditional trajectories.}
    \label{fig:time_extrapolation}
\end{figure}

We provide additional details on the time- extrapolation summarized in Section~\ref{subsec:ood}, which examines whether the recovered coupled dynamics remain coherent beyond the PDE time range seen during training. For Rayleigh-B\'enard convection, we extend inference from the 300-frame training horizon to $t=399$ and compare ChronoSync with FNO-AR-Joint, the strongest coupled-data oracle. As shown in Figure \ref{fig:time_extrapolation}(a), ChronoSync preserves the temperature plume and velocity structures beyond the training horizon. Over $t\in[300,399]$, FNO-AR-Joint obtains temperature and velocity relative $\ell_2$ errors of 0.089 and 0.345, respectively, whereas ChronoSync obtains 0.113 and 0.322. As shown in Figure \ref{fig:time_extrapolation}(b), the corresponding median Nusselt number RMSE with respect to the coupled reference is 0.64 for FNO-AR-Joint and 0.72 for ChronoSync. ChronoSync therefore remains close to the model trained directly on coupled data during temporal extrapolation, despite never observing coupled Rayleigh–B\'enard trajectories during training.  

\subsection{Rayleigh--B\'enard results on randomly selected test trajectories}
\label{app:rbc_random}

The Rayleigh--B\'enard results in the main paper use a 16 trajectory stress test set. We ranked the test trajectories by the relative error of their conditional (decoupled) trajectories against the coupled reference and kept the 16 with the largest error. The selection uses only the input data and never the output of any method, so it raises the difficulty for every method alike, ChronoSync included. To confirm that our conclusions do not depend on this selection, Table \ref{tab:rbc_random_samples} repeats the evaluation on 20 trajectories drawn at random. ChronoSync again achieves the lowest error among all methods trained without coupled trajectories, recovering $93.4\%$ ($T$) and $81.6\%$ (velocity) of the conditional-to-coupled gap, compared with $91.9\%$ and $90.5\%$ on the stress test set.

\begin{table}[ht]
\centering
\caption{\textcolor{black}{Rayleigh--B\'enard results on 20 random test trajectories. Left: relative $\ell_2$ error over all 300 frames (lower is better). Right: percentage of the conditional-to-coupled error gap recovered (higher is better), with conditional trajectories at $0\%$ and FNO-AR-Joint at $100\%$. Bold denotes the best method trained without coupled trajectories.}}
\label{tab:rbc_random_samples}

\footnotesize
\setlength{\tabcolsep}{4pt}
\renewcommand{\arraystretch}{1.15}

\begin{tabular}{@{}llcccc@{}}
\toprule
& &
\multicolumn{2}{c}{Relative $\ell_2$ error $\downarrow$}
& \multicolumn{2}{c}{Gap recovered (\%) $\uparrow$}
\\
\cmidrule(lr){3-4}
\cmidrule(lr){5-6}
Training data
& Method
& $T$
& $(u_x,u_y)$
& $T$
& $(u_x,u_y)$
\\
\midrule

\multirow{3}{*}{Decoupled}
& Conditional trajectories
& 0.172
& 0.604
& 0.0
& 0.0
\\

& GenCP-AR$^*$
& 0.158
& 0.674
& 11.38
& $-13.8$
\\

& \textbf{ChronoSync (Ours)}
& $\mathbf{0.057}$
& $\mathbf{0.192}$
& $\mathbf{93.4}$
& $\mathbf{81.6}$
\\

\midrule

\multirow{2}{*}{Coupled}
& ERDM-Joint
& 0.108
& 0.386
& 52.03
& 43.1
\\

& FNO-AR-Joint
& 0.049
& 0.099
& 100.0
& 100.0
\\

\bottomrule
\end{tabular}

\vspace{3pt}

\parbox{\linewidth}{\footnotesize
For method $m$, field $f$, the Gap recovered is $G_{m,f}=100 \frac{e_{\textrm{cond},f}-e_{m,f}}{e_{\textrm{cond},f}-e_{\textrm{FNO\text{-AR-}Joint},f}}$, where $e$ denotes the relative $\ell_2$ error.\\
$*$: Autoregressive extension of GenCP to handle long time horizons.
}
\end{table}

\section{Ablations for ChronoSync (window length, \texorpdfstring{$\kappa$}{kappa}, \texorpdfstring{$n_{\mathrm{boot}}^{\mathrm{roll}}$}{n\_boot\^{}roll}, Heun steps, and cross-update frequency)}\label{app:ablations}

We examine the sensitivity of ChronoSync to the relaxation parameter $\kappa$, the rolling-window length $W$, and the number of bootstrap rollouts $n_{\mathrm{boot}}^{\mathrm{roll}}$.

\subsection{FitzHugh-Nagumo}

\begin{figure}[ht]
    \centering
    \includegraphics[width=0.48\textwidth]{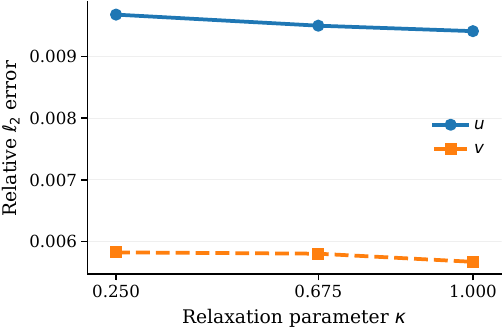}
    \caption{
    Sensitivity of ChronoSync to the relaxation parameter $\kappa$ for the FitzHugh-Nagumo system.
    }
    \label{fig:fhn_kappa}
\end{figure}

\begin{figure}[ht]
    \centering
    \includegraphics[width=0.48\textwidth]{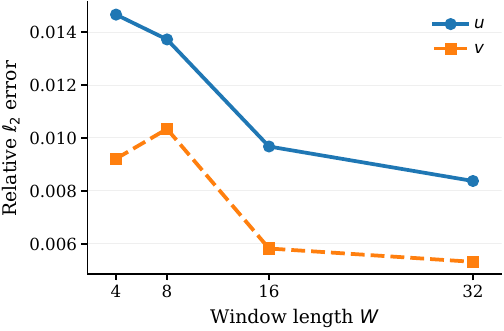}
    \caption{
    Sensitivity of ChronoSync to the rolling window length $W$ for the FitzHugh-Nagumo system.}
    \label{fig:fhn_window}
\end{figure}

\begin{figure}[ht]
    \centering
    \includegraphics[width=0.48\textwidth]{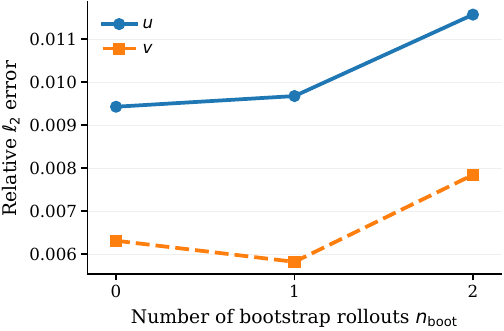}
    \caption{
    Sensitivity of ChronoSync to the number of bootstrap rollouts $n_{\mathrm{boot}}^{\mathrm{roll}}$ for the FitzHugh-Nagumo system.}
    \label{fig:fhn_nboot}
\end{figure}

Figures \ref{fig:fhn_kappa}, \ref{fig:fhn_window}, and \ref{fig:fhn_nboot} show the resulting relative $\ell_2$ errors for both state variables.

\subsection{Viscous Burgers}

\begin{figure}[ht]
    \centering
    \includegraphics[width=0.48\textwidth]{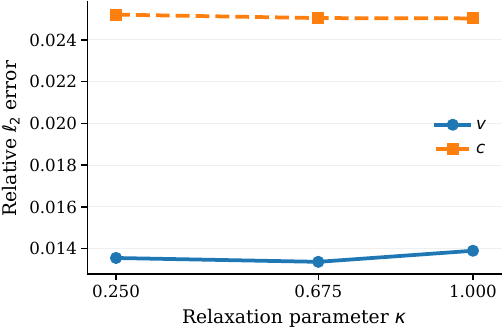}
    \caption{
    Sensitivity of ChronoSync to the relaxation parameter $\kappa$ for the Burgers system.}
    \label{fig:burgers_kappa}
\end{figure}

\begin{figure}[ht]
    \centering
    \includegraphics[width=0.48\textwidth]{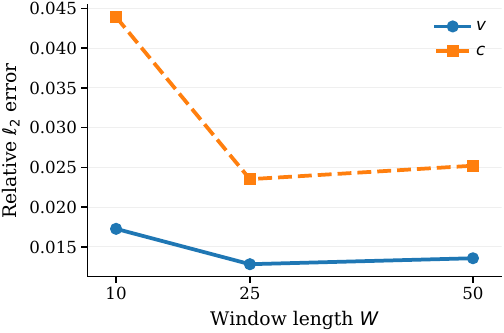}
    \caption{
    Sensitivity of ChronoSync to the rolling window length $W$ for the Burgers system.
    }
    \label{fig:burgers_window}
\end{figure}

\begin{figure}[ht]
    \centering
    \includegraphics[width=0.48\textwidth]{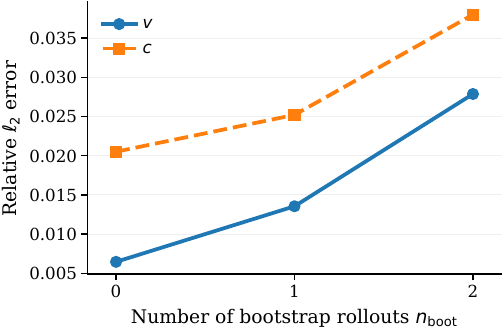}
    \caption{
    Sensitivity of ChronoSync to the number of bootstrap rollouts $n_{\mathrm{boot}}^{\mathrm{roll}}$ for the Burgers system.
    }
    \label{fig:burgers_nboot}
\end{figure}

Figures \ref{fig:burgers_kappa}, \ref{fig:burgers_window}, and \ref{fig:burgers_nboot} show the resulting relative $\ell_2$ errors for both state variables.

\subsection{Darcy transport}\label{app:darcy_ablation}

\begin{figure}[t]
    \centering
    \includegraphics[width=1\textwidth]
    {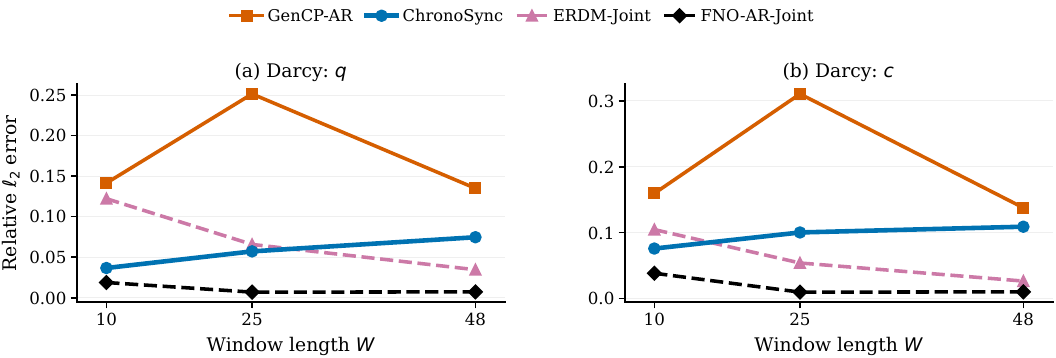}
    \caption{
    Sensitivity to temporal window length $W$ for Darcy transport.
    Relative $\ell_2$ errors are shown for (a) pressure anomaly $q$ and
    (b) concentration $c$.
    }
    \label{fig:darcy_window_ablation}
\end{figure}

Darcy transport exhibits stronger sensitivity to the temporal window length $W$. Figure \ref{fig:darcy_window_ablation} shows the relative $\ell_2$ errors for $q$ and $c$ across $W\in\{10,25,48\}$. ChronoSync performs best at the shorter window $W=10$, whereas the coupled-data oracles generally benefit from larger windows. This highlights that the preferred temporal locality is method dependent.

\begin{figure}[ht]
    \centering
    \includegraphics[width=0.48\textwidth]{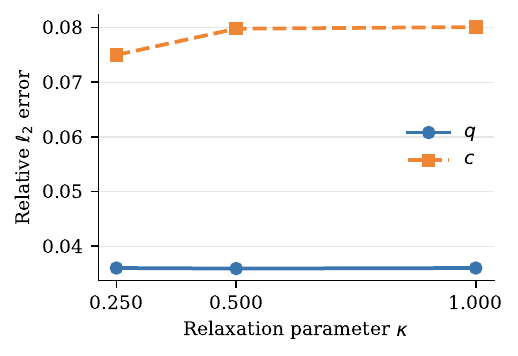}
    \caption{
    \textcolor{black}{Sensitivity of ChronoSync to the relaxation parameter $\kappa$ for the Darcy system.}}
    \label{fig:darcy_kappa}
\end{figure}

\begin{figure}[ht]
    \centering
    \includegraphics[width=0.48\textwidth]{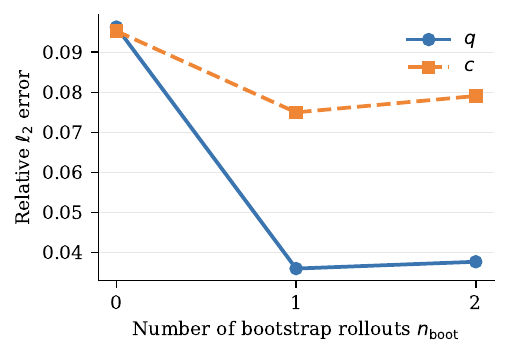}
    \caption{
    \textcolor{black}{Sensitivity of ChronoSync to the number of bootstrap rollouts $n_{\mathrm{boot}}^{\mathrm{roll}}$ for the Darcy system.
    }}
    \label{fig:darcy_nboot}
\end{figure}

Figures \ref{fig:darcy_kappa} and \ref{fig:darcy_nboot} show the resulting relative $\ell_2$ errors for both state variables with varying $\kappa$ and $n_{\mathrm{boot}}^{\mathrm{roll}}$.

\subsection{Rayleigh--B\'enard convection}
\label{app:rbc_ablation}

\begin{figure}[t]
    \centering
    \includegraphics[width=1\textwidth]
{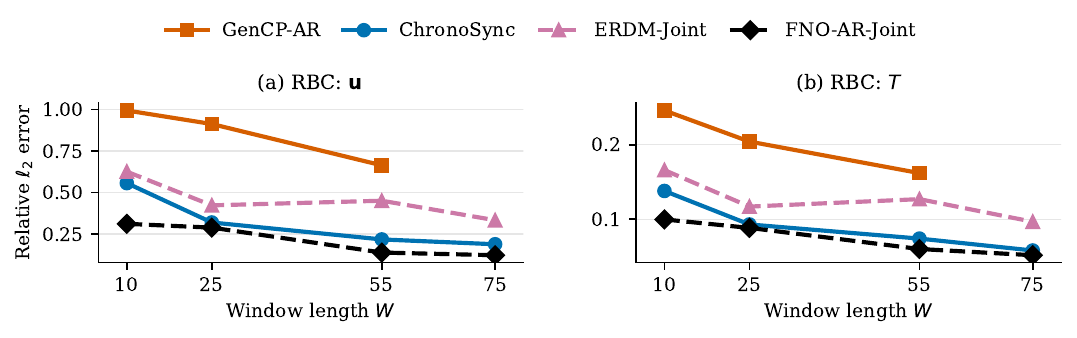}
    \caption{
    \textcolor{black}{Sensitivity of ChronoSync, GenCP-AR, ERDM-Joint, and FNO-AR-joint to the rolling window length $W$ for
    Rayleigh-B\'enard convection system. Relative $\ell_2$ errors are shown for
    (a) combined velocity $\mathbf{u}$ and (b) temperature $T$.}
    }
    \label{fig:rbc_window_ablation}
\end{figure}

We examine the sensitivity of ChronoSync, GenCP-AR, ERDM-Joint, and FNO-AR-joint to the rolling window length $W$ for the Rayleigh-B\'enard convection system. Figure \ref{fig:rbc_window_ablation} reports the
relative $\ell_2$ errors for velocity and temperature over
different window lengths.

\begin{figure}[ht]
    \centering
    \includegraphics[width=0.48\textwidth]{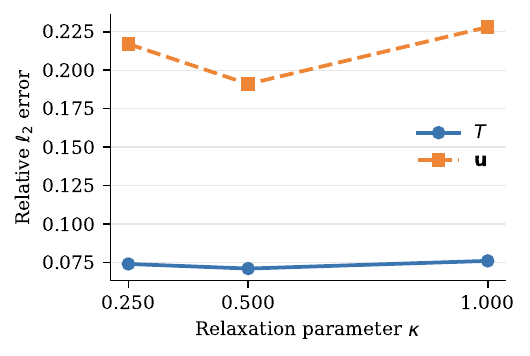}
    \caption{
    \textcolor{black}{Sensitivity of ChronoSync to the relaxation parameter $\kappa$ for the Rayleigh-B\'enard convection system.}}
    \label{fig:rbc_kappa}
\end{figure}

\begin{figure}[ht]
    \centering
    \includegraphics[width=0.48\textwidth]{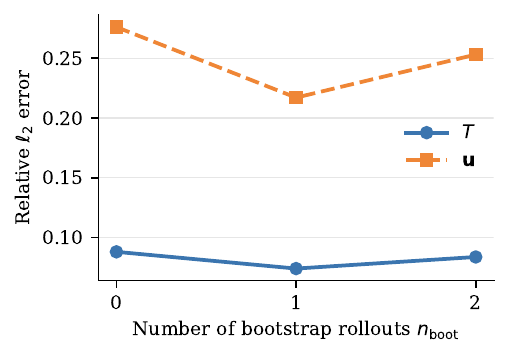}
    \caption{
    \textcolor{black}{Sensitivity of ChronoSync to the number of bootstrap rollouts $n_{\mathrm{boot}}^{\mathrm{roll}}$ for the Rayleigh-B\'enard convection system.
    }}
    \label{fig:rbc_nboot}
\end{figure}

Figures \ref{fig:rbc_kappa} and \ref{fig:rbc_nboot} show the resulting relative $\ell_2$ errors for both state variables with varying $\kappa$ and $n_{\mathrm{boot}}^{\mathrm{roll}}$.

\subsection{Heun steps and cross-field exchange frequency}
\label{app:heun_exchange}

Table~\ref{tab:heun_steps} compares ChronoSync with 32 and 5 Heun steps per rollout on Darcy transport and Rayleigh-B\'enard convection, with all other settings unchanged ($\kappa = 0.25$, $n_{\mathrm{boot}}^{\mathrm{roll}} = 1$). Reducing the number of steps changes the relative errors by at most $6.7\%$, while reducing inference time by about $7\times$ (Table~\ref{tab:rbc_inference_cost}).

\begin{table}[ht]
\centering
\caption{\textcolor{black}{ChronoSync relative $\ell_2$ error with 32 and 5 Heun steps per rollout ($\kappa = 0.25$, $n_{\mathrm{boot}}^{\mathrm{roll}} = 1$). Negative changes indicate lower error.}}
\label{tab:heun_steps}

\footnotesize
\setlength{\tabcolsep}{4pt}
\renewcommand{\arraystretch}{1.15}

\begin{tabular}{@{}lcccc@{}}
\toprule
& \multicolumn{2}{c}{Darcy transport}
& \multicolumn{2}{c}{Rayleigh-B\'enard}
\\
\cmidrule(lr){2-3}
\cmidrule(lr){4-5}
Heun steps & $c$ & $q$ & $T$ & $(u_x,u_y)$ \\
\midrule
32 (Table \ref{tab:main_rell2}) & 0.075 & 0.036 & 0.074 & 0.217 \\
5            & 0.080 & 0.038 & 0.071 & 0.229 \\
\midrule
Change (\%)  & $+6.67$ & $+5.5$ & $-4.05$ & $+5.5$ \\
\bottomrule
\end{tabular}
\end{table}

Table \ref{tab:exchange_frequency} presents how often the conditional models must exchange cross-field estimates. ChronoSync exchanges them at every Heun step. Alternatively, we exchange them only once per window. Both schedules use the same conditional ERDMs, 5 Heun steps, and the same number of network evaluations per committed frame. Exchanging once per window increases the error on every field. The increase is modest on Darcy transport, whose window is short ($W = 10$) and large on Rayleigh-B\'enard convection ($W = 55$), where the errors grow by $65\%$ ($T$) and $48\%$ (velocity). Even exchanging once per window, the composition remains more accurate than GenCP-AR (Table \ref{tab:main_rell2}).

\begin{table}[ht]
\centering
\caption{\textcolor{black}{Effect of cross-field exchange frequency (5 Heun steps, $\kappa = 0.25$, $n_{\mathrm{boot}}^{\mathrm{roll}} = 1$; $W = 10$ for Darcy transport and $W = 55$ for Rayleigh-B\'enard). Both schedules use the same conditional ERDMs and the same number of network evaluations per committed frame. Relative $\ell_2$ error (lower is better).}}
\label{tab:exchange_frequency}

\footnotesize
\setlength{\tabcolsep}{4pt}
\renewcommand{\arraystretch}{1.15}

\begin{tabular}{@{}lcccc@{}}
\toprule
& \multicolumn{2}{c}{Darcy transport}
& \multicolumn{2}{c}{Rayleigh-B\'enard}
\\
\cmidrule(lr){2-3}
\cmidrule(lr){4-5}
Cross-field exchange & $c$ & $q$ & $T$ & $(u_x,u_y)$ \\
\midrule
Every Heun step (ChronoSync) & $\mathbf{0.080}$ & $\mathbf{0.038}$ & $\mathbf{0.071}$ & $\mathbf{0.229}$ \\
Once per window              & 0.087 & 0.048 & 0.117 & 0.339 \\
\midrule
Change (\%)                  & $+8.75$ & $+26.3$ & $+64.7$ & $+48.03$ \\
\bottomrule
\end{tabular}
\end{table}

\section{Measured Propagation of Splitting Defects}\label{app:empTheory}
We measure the propagation of splitting defects by perturbing a nominal ChronoSync rollout and tracking the response. Note that this analysis is with respect to the ChronoSync map $\Psi_r^{\text{CS}}$ which serves as a proxy for the reference map $\Psi_r$ in Section \ref{sec:splitting_erdms}. The terminal noise frame is the same between the nominal and perturbed rollouts so that the map $\Psi_r^{\text{CS}}$ is deterministic and is influenced by the injected perturbation only. 

\textbf{Perturbation injection direction} At injection rollout $r_0$, the splitting defect direction is estimated through step doubling. Starting from the nominal state at rollout $r_0-1$ ($\mathbf{x}_{r_0-1}$), we repeat the rollout with $4S$ Heun steps instead of $S$ steps, using the same terminal noise frame. The difference between the two final rolling states, comprising both the denoised
first frame and the partially denoised later frames in the window, gives $\hat\eta_{r_0-1}$. Its norm is $\epsilon_{r_0}$. Since the splitting defect itself is $\mathcal{O}(h)$ (Lemma \ref{lem:boundedRollout} in Appendix \ref{sec:regimes}) and the Heun discretization error is $\mathcal{O}(h^2)$, the difference is dominated by the splitting defect to the leading order. We then inject $\delta = s\,\hat\eta_{r_0-1}$, scaled so that $\|\delta\| = 2\times10^{-3}\|\mathbf{x}_{r_0-1}\|$ to ensure linear regime adherence. The perturbation therefore points along the
defect that ChronoSync produces at $r_0$, rather than along a random direction.  

\textbf{Response} We roll the nominal and perturbed states forward with the same noise and record the committed frame response to the introduced perturbation, $c_{r_0}(\ell) = \| y^{\delta}_{r_0+\ell} - y_{r_0+\ell} \|/\|\delta\|$ where $\ell=r-r_0$. To the first order, $c_{r_0}(\ell) = \|P_1\,\Phi^{\text{CS}}(r_0+\ell, r_0)\,\delta\|/\|\delta\|$, where
$\Phi^{\text{CS}}(r_0+\ell, r_0)$ is the rollout propagator and $P_1$ selects the committed frame. Therefore, $c_{r_0}(\ell)$ is the gain/loss along the defect direction and it satisfies $c_{r_0}(\ell) \leq \prod_{q=r_0+1}^{r_0+\ell} L_q$ (sub-multiplicativity). As such, it is a measured proxy for the sensitivity weight in the second term of \eqref{eqn:math8}. $c_{r_0}(\ell)\,\epsilon_{r_0}$ is the corresponding summand.

\textbf{Normalization} For $\ell < W-1$, part of the perturbation still occupies frames within the first window that have not been committed yet. As such, this first window response, before committing entirely, represents the window shift. At $\ell = W-1$, the last frame of the originally perturbed window is committed. After this, the response is carried by the rollout dynamics. As such, we present $c_{r_0}(\ell)/c_{r_0}(W-1)$ which equals 1 at the moment the injected perturbation leaves the first window and exceeds/falls below 1 due to amplification/contraction. 

Figure \ref{fig:measured_propagator_darcy_rbc} shows the normalized response for three injection rollouts for the two systems: Darcy and Rayleigh--B\'enard. Both systems are in the mixed regime of Corollary \ref{corr:regime5Main}. For Darcy, the defect is amplified while the finger-like plume develops and peaks near $r \approx 65$, where the $q$ and $c$ errors also peak (Figure \ref{fig:timeErr}). It then contracts and ends at $7$-$21\%$ of its starting value for injections at $r_0 \leq 54$. For Rayleigh-B\'enard, the defect is amplified as the convection develops and then contracts after $r \approx 220$. Later injections remain near neutral over their shorter remaining horizon. In both systems, the switch from amplification to contraction occurs at the same absolute rollout regardless of the injection point $r_0$. As such, individual rollouts can have $L_r > 1$, still the defect does not grow out of bound. Whereas the overlain relative $\ell_2$ errors in Figure \ref{fig:measured_propagator_darcy_rbc} require the true coupled solutions, the perturbation responses $c_{r_0}(\ell)/c_{r_0}(W-1)$ do not and tend to follow the trends of these relative $\ell_2$ errors.

\textbf{Empirical fit of $\hat{\rho}$ (Corollary \ref{corr:regime5Main})} Table~\ref{tab:propagatorFits} quantifies the amplification/contraction trends observed in Figure \ref{fig:measured_propagator_darcy_rbc}. For each injection rollout $r_0$, $\hat\rho$ is fitted using a log-linear ordinary least squares fit of $c_{r_0}(\ell)$ over $\ell \geq W-1$. For Rayleigh-B\'enard, $\hat\rho$ is fitted separately over $r \leq 220$ and $r > 220$, where $220$ is the rollout index at which the response of every early injection approximately peaks. These quantities are measured using 4 test trajectories. For Darcy transport, early injections contract at $\hat\rho = 0.992$-$0.993$ per rollout. Whereas, later injections are close to neutral ($\hat\rho = 1.009$) over their shorter remaining horizon. For Rayleigh-B\'enard convection, the defect grows at $\hat\rho = 1.011$-$1.020$ till
$r \approx 220$ and then contracts at $\hat\rho = 0.997$-$0.998$ afterwards or approximately stays neutral (1.003). Despite this amplification, its total effect remains small compared to Darcy. The committed frame response at the first window boundary ($c_{r_0}(W-1)$) is two orders of magnitude lower than that of Darcy. Moreover, the accumulated amplification $\Sigma c$ is approximately ten times smaller.

\begin{table}[ht]
\centering
\caption{\textcolor{black}{Fitted $\hat{\rho}$ (Corollary \ref{corr:regime5Main}) from the measured splitting defect responses
in Figure \ref{fig:measured_propagator_darcy_rbc}.}}
\label{tab:propagatorFits}
\footnotesize
\setlength{\tabcolsep}{4pt}
\renewcommand{\arraystretch}{1.15}

\begin{tabular}{@{}llcccc@{}}
\toprule
& & &
\multicolumn{2}{c}{$\hat\rho$ (per rollout)} &
\\
\cmidrule(lr){4-5}
System & $r_0$ & $c_{r_0}(W\!-\!1)$ & $r \le 220$ & $r > 220$ & $\Sigma c$ \\
\midrule
\multirow{3}{*}{\shortstack[l]{Darcy\\transport\\($W = 10$)}}
& 5   & $3.1\times10^{-2}$ & \multicolumn{2}{c}{0.993} & 4.20 \\
& 54  & $2.9\times10^{-2}$ & \multicolumn{2}{c}{0.992} & 0.92 \\
& 144 & $1.5\times10^{-2}$ & \multicolumn{2}{c}{1.009} & 1.05 \\
\midrule
\multirow{3}{*}{\shortstack[l]{Rayleigh--\\B\'enard\\($W = 55$)}}
& 5   & $3.5\times10^{-4}$ & 1.011 & 0.997 & 0.392 \\
& 54  & $1.7\times10^{-4}$ & 1.013 & 0.998 & 0.099 \\
& 144 & $1.4\times10^{-4}$ & 1.020 & 1.003 & 0.023 \\
\bottomrule
\end{tabular}
\end{table}

\end{document}